%% file: main_v11.tex
\documentclass[11pt]{article}
\usepackage[margin=1in]{geometry}
\usepackage[T1]{fontenc}
\usepackage{lmodern}
\usepackage{microtype}
\usepackage{amsmath,amssymb}
\usepackage{booktabs}
\usepackage{array}
\usepackage{graphicx}
\usepackage[table]{xcolor}
\usepackage{tikz}
\usepackage{caption}
\usepackage{multicol}
\makeatletter\IfFileExists{placeins.sty}{\usepackage{placeins}}{\newcommand{\FloatBarrier}{\par\begingroup\let\@elt\relax\edef\@tempa{\@botlist\@deferlist\@dbldeferlist}\def\@tempb{}\ifx\@tempa\@tempb\endgroup\else\endgroup\clearpage\fi}}\makeatother 
\usetikzlibrary{positioning,arrows.meta,fit,calc}
\usepackage[numbers,sort&compress]{natbib}
\usepackage[colorlinks=true,linkcolor=blue!50!black,citecolor=blue!50!black,urlcolor=blue!50!black]{hyperref}

\input{generated/facts.tex}

\input{generated/facts_v3.tex}

\input{generated/facts_v33.tex}


\input{generated/facts_v36.tex}

\input{generated/facts_v5.tex}

\input{generated/facts_v5_auc.tex}

\input{generated/facts_v79_fourway.tex}

\input{generated/facts_v83.tex}

\input{generated/facts_v11_contam.tex}
\input{generated/tablestyle.tex}

\newcommand{\fpvh}{FPV-Hands}
\newcommand{\clr}{CLR}
\input{sections/metrics_v68}

\title{\fpvh{}: Lens-Aware, Temporally Smooth\\3D Hand Tracking for Egocentric Video\\[0.4em]\large Technical Report}
\author{%
  Shubhanshu Khatana$^{*}$ \quad
  Senthil Palanisamy$^{*}$ \quad
  Satpal Singh Rathore$^{*}$ \\
  Pratyush Kumar Patnaik$^{*}$ \quad
  Nishant Chandna$^{*}$ \quad
  Abhishek Anand$^{*}$ \\[1ex]
  FPV Labs \\[1ex]
  {\small $^{*}$All authors contributed equally.}%
}
\date{December 2026}

\begin{document}
\maketitle

\begin{abstract}
Robot policies are increasingly pretrained on egocentric human video, with action labels taken from a 3D hand pose estimator. In such video the hands are often occluded, leave and re-enter the view, and are recorded through wide-angle or fisheye lenses, which most estimators accept only after reprojection to a pinhole image that cuts off the edge of the view. We present \fpvh{}, a video-based 3D hand pose estimator for head-mounted pinhole and fisheye cameras, and release its weights and inference code. \fpvh{} reads features from a video world model and gives every image token its viewing direction through the calibrated lens, so fisheye video is used as recorded. It predicts whether each hand is visible, occluded or out of the frame, places the hand in 3D by solving a small linear system for the wrist position along the lens rays, and is trained against ground-truth hand motion. We compare it with eight publicly released methods on nine annotated benchmarks. Its acceleration error, which measures smoothness against the ground truth, is the lowest or tied for the lowest on all nine, and its root-aligned joint error (RA-MPJPE) is the lowest outright on two benchmarks, by 2.4 and 4.8\,mm, and tied for the lowest under a paired test on three more. Robot-learning pipelines filter hand trajectories before training, so we also measure correct-label recall, the share of annotated hands whose estimate passes a published quality filter and is accurate: pooled over five validation benchmarks, \fpvh{} yields the most correct labels under each of the ten filters we reproduce (\ntMintFOurs\% of annotated hands at a 20\,mm error threshold under our primary filter, against \ntMintFEgohandv\% for the next method), and the fewest wrong or false labels among those the filter keeps (\ctOursTot\% against \ctEgoTot\%). Finally, on unannotated video from industrial workplaces it has the lowest wrist jitter of the nine methods (\jtOurs{} against \jtAce\,m/s$^3$ for the next), and on a harder benchmark of \fwViews{} one-minute workplace clips from \fwSources{} sources, picked for conditions such as gloves, tool occlusion, bystanders' hands and blur, it makes the fewest large wrist steps of the four methods we ran there.
\end{abstract}

\section{Introduction}
\label{sec:intro}

\begin{figure}[t]
\centering
\includegraphics[width=\linewidth]{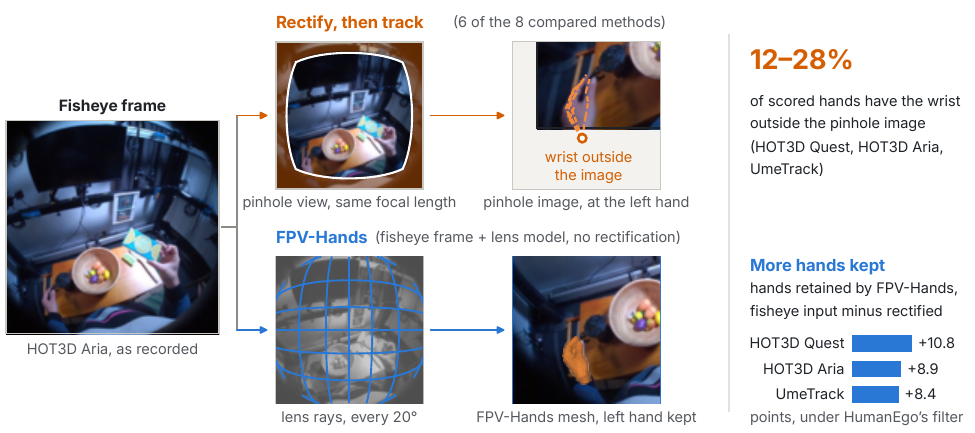}
\caption{\textbf{Reading the lens instead of rectifying it.} Top: most compared methods read a pinhole reprojection of the fisheye frame, which cuts off its edge (tinted); here the left hand's wrist (ground truth, dashed) falls outside the image. Bottom: \fpvh{} reads the fisheye frame as recorded, together with the ray of every pixel through the lens (blue curves of equal ray angle, which would be straight lines for a pinhole lens), and keeps the hand. Right: how often this happens on the three fisheye benchmarks, and how many more hands \fpvh{} keeps than when it reads the rectified image itself (Table~\ref{tab:lens}). Frame: HOT3D Aria.}
\label{fig:lens-hero}
\end{figure}

Robot manipulation policies, including vision-language-action models, are increasingly pretrained on egocentric human video~\cite{li2025vitra,kareer2025humantorobot,zheng2026egoscale,dyna2026dyna2}. A 3D hand pose estimator turns each recording into hand trajectories, and these become the action labels. Li et al.~\cite{li2026cotraining} co-trained robot policies on robot demonstrations and human video whose 3D hands were triangulated from several cameras. Labelling the same video with HaWoR, a single-camera estimator we also compare against, lowered mean real-robot success over six tasks from 41.5\% to 24.7\%.

In egocentric video, hands are often hidden by the objects they hold and by each other~\cite{fan2023arctic,fan2024hands23,liu2026ace}, and they leave and re-enter the view as the wearer works. Headsets use wide-angle or fisheye lenses to keep the hands in frame, but most released methods, six of the eight we compare, accept such video only after rectification to a pinhole image, which cuts off the edge of the view and with it the coverage that egocentric data collection relies on (Figure~\ref{fig:lens-hero}). Fast hands blur~\cite{oh2023blurhand}, and the camera moves with the head, so hand and camera motion mix in the image~\cite{zhang2025hawor,yu2025dynhamr}. Accurate 3D ground truth needs motion capture or several calibrated cameras~\cite{banerjee2025hot3d,fan2023arctic,han2022umetrack}, so annotated benchmarks are mostly lab captures and video from real work has no 3D labels. For robot learning, frame-to-frame noise in the hand estimate also matters, because actions are computed from hand motion.

Hand pose methods are usually compared on the error of the hands they detect, which, like a detector's precision, ignores the hands they miss. How many of the hands in a video end up as usable labels, the recall, is rarely measured, yet it decides how much training data a recording yields. A tracker that loses hands at the edge of a fisheye view, or that produces tracks a quality filter later discards, throws away supervision that was in the video all along. We therefore measure both sides: how many annotated hands become correct labels after a published quality filter, and how many of the labels the filter keeps are wrong or false.

\fpvh{} is built for this setting. It reads the camera's lens as it is, so the whole fisheye view reaches the network; it separates hands that are hidden from hands that have left the view; and it is supervised on how the hand moves, not only where it is. The paper makes four contributions:
\begin{itemize}
\setlength\itemsep{0pt}
\item \fpvh{}, a lens-aware video hand tracker built on a video world model, with released weights and inference code (Section~\ref{sec:method}).
\item A comparison with eight released methods on nine annotated benchmarks, read through a paired test that separates reliable differences from chance (Section~\ref{sec:measure}). \fpvh{} has the lowest or tied-lowest acceleration error on all nine benchmarks and the lowest or tied-lowest RA-MPJPE on five.
\item Correct-label recall (\clr{}), which counts how many hands become correct training labels after a published quality filter, and label contamination, the share of kept labels that are wrong or false; together they cover recall and precision. Pooled over the five validation benchmarks, \fpvh{} yields the most correct labels under each of the ten filters we reproduce, and the fewest wrong or false labels under the two filters where we measure them.
\item Measurements on in-the-wild video from real workplaces, which has no 3D labels but carries the conditions a deployed tracker meets (gloves, tools, bystanders, blur, poor light). There \fpvh{} has the lowest wrist jitter and the fewest large wrist steps.
\end{itemize}
Section~\ref{sec:recipe} reports which design choices mattered most.

\section{Related work}
\label{sec:related}

\paragraph{3D hand pose estimation.}
Per-image methods such as HaMeR~\cite{pavlakos2024hamer}, WiLoR~\cite{potamias2025wilor} and Hamba~\cite{dong2024hamba} regress a MANO hand model~\cite{romero2017mano} from each frame independently. Egocentric video methods share information across frames. HaWoR~\cite{zhang2025hawor} adds simultaneous localization and mapping (SLAM) and a motion infiller. ACE-Ego-Hand~\cite{liu2026ace} and ViDiHand~\cite{wang2026vidihand} read hand motion from video diffusion models; \fpvh{} also reads a frozen video generation model, a different one, and adds lens rays, three presence states and its own placement (Section~\ref{sec:method}). V-JEPA Hand~\cite{li2026vjepahand} and MINT~\cite{zhu2026mint} recover hand and camera motion jointly. EgoForce~\cite{millerdurai2026egoforce} takes fisheye or pinhole images per frame, EgoHand-v1~\cite{chen2026egohand} smooths per-frame meshes over time, and RLHND~\cite{moon2026rlhnd} adds contact and force. Commercial systems, among them Grounded Superintelligence's Grounded API~\cite{ali2026robocap}, Encord-REACH~\cite{encord2026reach} and Midcentury's MC-EgoHands~\cite{midcentury2026mcegohands}, report hand-tracking accuracy in their own evaluations. None has released tracker code or weights at the time of writing, so we do not compare with them. Video methods are commonly evaluated with acceleration error, introduced for human bodies by HMMR~\cite{kanazawa2019hmmr} and VIBE~\cite{kocabas2020vibe}; we report it for hands.

\paragraph{Hand trajectories as robot training data.}
Pipelines that learn manipulation from egocentric video label hands with an existing estimator and then filter the trajectories~\cite{li2025vitra,zheng2026egoscale,wang2026humanego,li2026cotraining,zhu2026mint,lepert2025phantom,lepert2025masquerade,kareer2024egomimic,tao2025dexwild,li2026openaoe,wu2026lingbot}. Comparisons of estimators find that cleaner labels transfer better~\cite{wang2026humanego,li2026cotraining,moon2026rlhnd}. Jitter, occlusion and left--right confusion are well-documented failures of these estimators~\cite{zhang2025hawor,potamias2025wilor,casiez2012oneeuro,fan2024hands23,liu2026ace,bambach2015egohands,pavlakos2024hamer,fan2023arctic,yu2025dynhamr,oh2023blurhand,ohkawa2023assemblyhands}; our in-the-wild measures and correct-label conditions test for them.

\input{sections/v11_method}
\input{sections/v11_training}

\section{Evaluation protocol}
\label{sec:measure}
\label{sec:usability}
\label{sec:setup}

\paragraph{Datasets.} The data (Table~\ref{tab:datasets}) fall into three groups.
\begin{itemize}
\setlength\itemsep{0pt}
\item \emph{Validation benchmarks} (five): HOT3D~\cite{banerjee2025hot3d} Quest, HOT3D Aria and UmeTrack~\cite{han2022umetrack}, recorded with fisheye headsets, and H2O~\cite{kwon2021h2o} and OakInk2~\cite{zhan2024oakink2}, recorded with pinhole cameras. None of their scored recordings is in the training data of \fpvh{}. As in a validation set, results on them were used to compare training runs of \fpvh{} and to choose settings; for example, the presence threshold that \fpvh{} uses with quality filters (below) was chosen on three of them and on Ego-Exo4D.
\item \emph{Held-out benchmarks} (two): a second HOT3D Aria participant and one ARCTIC~\cite{fan2023arctic} participant. They were never used to choose a model or a setting. Other participants of both datasets are in the training data of \fpvh{}, and several other methods report training on these datasets (Appendix Table~\ref{tab:inputs}).
\item \emph{Sparse or headset-annotated benchmarks} (two): Ego-Exo4D~\cite{grauman2024egoexo4d}, annotated on at most every third frame and consulted during development, and EgoDex~\cite{hoque2025egodex}, whose ground truth comes from the headset's own hand tracking. They enter the joint and acceleration errors only, because the quality filters introduced below test runs of consecutive frames and neither benchmark has trustworthy labels on every frame (Appendix~\ref{app:main-extra}).
\end{itemize}
Settings are chosen on the validation benchmarks rather than on the training sources because scores on a training source also reflect how well the network has fit that source's people and cameras, and would not show how a change transfers to new ones. The choices made this way are the training-recipe decisions of Appendix~\ref{app:recipe} and the detection threshold, applied to every benchmark alike, with nothing tuned per benchmark; some evaluation choices, such as the paired test's margins and the second quality filter, were also fixed after first results (Appendix~\ref{app:protocol}). All of these could favour \fpvh{} on the validation benchmarks, so we report the held-out benchmarks separately. There \fpvh{} keeps the lowest acceleration error on both, while ACE-Ego-Hand is ahead in RA-MPJPE (slightly on ARCTIC; on HOT3D Aria \fpvh{} is tied fourth), in camera-space MPJPE and in correct-label recall (Appendix Tables~\ref{tab:camera-all} and~\ref{tab:matrix}).

Unannotated video from five industrial workplaces, recorded with head-mounted stereo fisheye cameras, shows how the methods behave on real work. One frame per second from these workplaces and from eight public recordings at other workplaces is annotated automatically for whether the wearer's hands are in view (Appendix~\ref{app:itw}).

\begin{table}[t]
\centering
\tabwide
\input{generated/tt_tab_v10_datasets_main.tex}
\caption{\textbf{Datasets and how each is used.}}
\tabnote{$^a$3D labels on at most one frame in three, so acceleration is computed at the annotation spacing and quality filters cannot be run. $^b$Labels from the headset's own hand tracking. $^c$Labelled for hand presence only.}
\label{tab:datasets}
\end{table}

\paragraph{Compared methods.} Each method runs from its authors' released code and weights on the same frames, without retraining, and is scored on its own output with whatever smoothing it applies; we add none.
\begin{multicols}{2}
\begin{enumerate}
\setlength\itemsep{0pt}
\item EgoHand-v1~\cite{chen2026egohand} (NVIDIA): per frame + smoothing, fisheye + lens model, WiLoR's boxes
\item ACE-Ego-Hand~\cite{liu2026ace}: video, rectified, no detector
\item HaWoR~\cite{zhang2025hawor}: video, rectified
\item EgoForce~\cite{millerdurai2026egoforce}: per frame, fisheye + lens model
\item MINT~\cite{zhu2026mint}: video, rectified
\item WiLoR~\cite{potamias2025wilor}: per image, rectified
\item HaMeR~\cite{pavlakos2024hamer}: per image, rectified, WiLoR's boxes
\item Hamba~\cite{dong2024hamba}: per image, rectified, WiLoR's boxes
\end{enumerate}
\end{multicols}
\vspace{-0.5\baselineskip}
Methods built for pinhole cameras receive each fisheye frame reprojected onto a pinhole image with the same focal length. That image cannot hold the fisheye periphery, and on the three fisheye validation benchmarks \afOutShareMin\% to \afOutShareMax\% of scored hands have the wrist outside it. Ego-Exo4D is rectified the same way. Given the lens model, \fpvh{} reads the whole fisheye image instead, including hands near its edge that the pinhole image loses (supplement).

WiLoR, HaMeR and Hamba estimate each hand in a square crop with its own virtual camera. We map their outputs from the crop camera to the full camera, and rotate the hand's orientation for crops away from the image centre where their released code leaves this out (Appendix~\ref{app:crop}).

\paragraph{Metrics.} We report four errors, each in millimetres and each averaged over hands and joints. MPJPE is the mean per-joint position error, the 3D distance between estimated and true joints; the variants differ in how the estimate is aligned to the ground truth first.
\begin{itemize}
\setlength\itemsep{0pt}
\item \emph{Root-aligned MPJPE} (RA-MPJPE) is the joint error after aligning the wrists. It measures how the hand and fingers are posed around the wrist, wherever the hand is placed, and is our main pose metric.
\item \emph{Procrustes-aligned MPJPE} (PA-MPJPE) not only aligns the hand to the ground truth but also rotates and scales it, so it measures finger articulation alone.
\item \emph{Camera-space MPJPE}, the strictest, applies no alignment: it asks whether the 3D joints line up directly, so it also counts where the hand is placed and how far from the camera.
\item \emph{Acceleration error} compares the frame-to-frame acceleration of each joint with the true one, in mm/frame$^2$; it penalizes both jitter and frozen tracks.
\end{itemize}
A method that skips difficult hands lowers its mean error, so each method is scored only on the hands that it and three reference methods, \fpvh{}, ACE-Ego-Hand and WiLoR, all detect; a hand \fpvh{} misses is scored for no method, and misses are charged in correct-label recall below. Formulas are in Appendix~\ref{app:protocol}.

\paragraph{Comparing methods.} All scores are computed on the full benchmark. A benchmark, however, is only a sample of the videos a method may meet in practice, and the average score does not show how a lead came about, especially when the sample is small. A method that is 1\,mm better on nearly every recording and one that is 20\,mm better on a single recording out of 20 have the same average lead, but only the first is likely to keep it on new videos. Before calling one method better, we therefore ask two questions about the gap between their scores: is it reliable, and is it large enough to matter?

\emph{Is it reliable?} We test whether the gap depends on a few recordings. Both methods run on the same recordings, so we first compute the difference in error on each one, which cancels out how hard that recording is. We then apply a paired bootstrap: we draw a new set of recordings from the benchmark at random, with replacement, and compute the mean difference on that set. Repeating this 10{,}000 times shows how much the gap changes with the choice of recordings, and the middle 95\% of these values forms a confidence interval. If it excludes zero, the same method stays ahead in nearly all of the resampled sets, and we call the difference reliable. We resample whole recordings, not frames, because frames from the same recording are not independent.

\emph{Is it large enough to matter?} A reliable difference can still be too small to be useful, so we also require it to exceed a margin: 10\% for errors, 1 percentage point for rates and 0.3\,mm for camera-space MPJPE, an absolute margin because its values vary by tens of millimetres across benchmarks; the margins were set after the first results (Appendix~\ref{app:protocol}). Each comparison then has one of three outcomes:
\begin{itemize}
\setlength\itemsep{0pt}
\item \emph{Better}: the difference is reliable and exceeds the margin.
\item \emph{Slightly better}: the difference is reliable but within the margin.
\item \emph{Level}: the difference is not reliable. This does not show that the methods are equal, only that the data cannot separate them.
\end{itemize}
The rank of \fpvh{} on a benchmark is one plus the number of methods better or slightly better than it. It is marked ``='', \emph{tied}, when some method is level with it or behind it only within the margin; we call \fpvh{} lowest outright only when it is better than every other method. Every standing in this paper uses this test (details in Appendix~\ref{app:protocol}).

\paragraph{Quality filters and correct labels.}
\label{sec:clr}
Pose error is measured only on detected hands. Like a detector's precision, it does not show how many hands in a video become usable training labels, and a complete account also needs recall. Robot-learning pipelines filter trajectories before training, keeping only those that pass simple quality checks, and we reproduce the filters of ten published pipelines that state numeric thresholds computable from estimator outputs~\cite{zhu2026mint,wang2026humanego,li2026cotraining,tao2025dexwild,lepert2025phantom,kareer2024egomimic,li2026openaoe,wu2026lingbot,lepert2025masquerade,li2025vitra}. We call these \emph{quality filters}. MINT's filter is the primary one. MINT the estimator cannot be scored under its own filter on the annotated benchmarks: it processes a video in separate 31-frame windows, so each of its tracks ends after about one second, and the filter keeps only tracks that last at least 2\,s, which removes all of them. The second filter, HumanEgo's, applies to all nine methods (rules in Appendix~\ref{app:main-extra}). The rules check presence, gaps, segment length and jumps between frames; none uses the true position of the hand, so a smooth track in the wrong place passes. An estimate of an annotated hand is a \emph{correct label} if the filter retains it, it lies on the correct hand in the image, its RA-MPJPE is at most $\tau$, and it is neither frozen while the real hand moves nor swapped with the other hand. \clr{} is the number of correct labels divided by the number of annotated hand instances, so a missed or discarded hand counts against the method. \clr{} factors as the retention rate times \emph{label precision}, the share of retained estimates that are correct labels (Figure~\ref{fig:filterbars}); we report its mean over $\tau$ from 5 to 40\,mm, $\overline{\text{\clr{}}}$ (formulas in Appendix~\ref{app:main-extra}). Breakdowns by benchmark and filter use $\tau = 20$\,mm.

\paragraph{\fpvh{} at evaluation.} A hand counts as detected when its presence probability (Section~\ref{sec:m-presence}) exceeds 0.5. Measures that run a quality filter use a stricter threshold of 0.859 for \fpvh{}, chosen on scored benchmarks and fixed before correct-label recall was computed (Appendix~\ref{app:protocol}); every hand it removes counts as a miss. At 0.5, its \clr{} at 20\,mm rises by at most \thGainMax{} points and its false hands per 100 hand-absent instances on the validation benchmarks from \thFhHLo{} to \thFhHHi{} (supplement).
Its training data include other participants or splits of HOT3D (Quest and Aria), H2O, OakInk2 and ARCTIC, and Ego-Exo4D recordings other than the scored ones; on these datasets every participant, split or recording we score was held out of training. No scored recording of any benchmark was used in training, nor any recording of UmeTrack, EgoDex or the five industrial workplaces.

\section{Results}
\label{sec:results}

\subsection{Pose accuracy and acceleration error}
\label{sec:res-std}

\begin{figure}[t]
\centering
\includegraphics{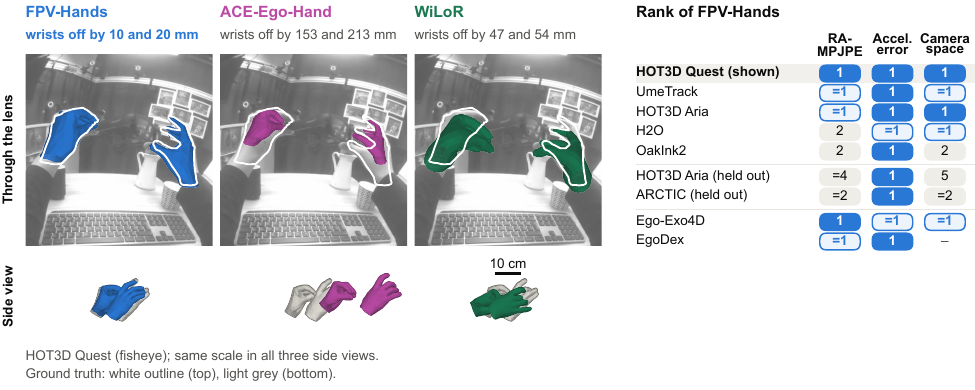}
\caption{\textbf{Where \fpvh{} ranks among the nine methods, and hand placement on one frame.} Left: one HOT3D Quest frame through the lens (top) and from the side (bottom), the baselines reading our rectified image; right: rank of \fpvh{} per benchmark and metric under the paired test (Section~\ref{sec:measure}), where =1 is tied for the lowest, a slightly better method counts as better and -- means no rank.}
\label{fig:hero}
\end{figure}

\begin{table}[t]
\centering
\tabwider
\input{generated/tt_tab_v10_acc.tex}
\caption{\textbf{RA-MPJPE (mm) $\downarrow$} on hands detected by the scored method and the three reference methods.}
\vspace{3pt}
{\footnotesize\setlength{\tabcolsep}{3pt}
\begin{tabular}{@{}l>{\raggedright\arraybackslash}p{0.42\linewidth}@{\hspace{10pt}}l>{\raggedright\arraybackslash}p{0.42\linewidth}@{}}
\textbf{Bold} & lowest value in the row & $^\circ$ & trained on this dataset (\fpvh{}: other participants only) \\
Rank & 1 + methods better or slightly better (paired test) & $^\ddagger$ & \mUmetrackJoints{} joints shared with MANO \\
= & tied: a method level, or behind within the margin & -- & MINT trained on EgoDex \\
\end{tabular}}
\tabnote{HaMeR and Hamba: rotated outputs. ACE-Ego-Hand on HOT3D Quest: full-size input. Other conventions: Appendix~\ref{app:conventions}.}
\label{tab:acc}
\vspace{10pt}
\tabwider
\input{generated/tt_tab_v10_accel.tex}
\caption{\textbf{Acceleration error (mm/frame$^2$ at 30\,Hz) $\downarrow$.} Other methods are paired with \fpvh{} on the frames both detect.}
\tabnote{Bold and rank as in Table~\ref{tab:acc}. $^\ddagger$\mUmetrackJoints{} joints. $^\circ$As in Table~\ref{tab:acc}. $^a$Every third frame, not comparable in magnitude. ACE-Ego-Hand on HOT3D Quest: input 480 pixels wide. WiLoR: released outputs, without the rotation. MINT trained on EgoDex.}
\label{tab:accel}
\end{table}

\paragraph{RA-MPJPE.} \fpvh{} is better than at least four of the other eight methods on every benchmark, and better than six or more on seven of them (Table~\ref{tab:acc}, Figure~\ref{fig:hero}). It is lowest outright on HOT3D Quest and Ego-Exo4D and tied for the lowest on UmeTrack, HOT3D Aria and EgoDex. ACE-Ego-Hand is ahead on the other four, by under 1\,mm on H2O and held-out ARCTIC and by 2.4\,mm on OakInk2. The weakest result is on the held-out HOT3D Aria participant, where ACE-Ego-Hand, HaWoR and EgoForce are ahead and \fpvh{} is fourth. This participant's hands are larger than average, and with the canonical hand size of Section~\ref{sec:train} their wrist-relative joints come out slightly too short, which explains part of the gap.

Appendix Figure~\ref{fig:qual-bench} shows frames where \fpvh{} places the hand clearly better than every method shown; such hands make up under 0.5\% of hands on every benchmark and are not typical, and ACE-Ego-Hand's miss there matches its depth offset on the fisheye headsets over whole recordings (Appendix Table~\ref{tab:camera}).

\paragraph{Acceleration error.} \fpvh{} has the lowest acceleration error on seven of the nine benchmarks, better than all eight other methods on each, and tied for the lowest on the other two: with ACE-Ego-Hand on H2O and with four methods on Ego-Exo4D, which is annotated on every third frame (Table~\ref{tab:accel}, Figure~\ref{fig:hero}).

\paragraph{Finger articulation and placement.} Finger articulation carries the grasp: how the fingers close around an object and release it. In PA-MPJPE, which removes orientation and scale and so isolates finger articulation, \fpvh{} is lowest or tied for the lowest on five benchmarks (HOT3D Quest, UmeTrack, H2O, Ego-Exo4D and EgoDex). On H2O this differs from RA-MPJPE, where ACE-Ego-Hand is slightly better: ACE-Ego-Hand orients the hand around its wrist slightly better there, while \fpvh{} recovers what the fingers are doing at least as well. On held-out ARCTIC WiLoR is slightly better in PA-MPJPE (Appendix Table~\ref{tab:acc-pa}). On OakInk2 and both HOT3D Aria participants the articulation of \fpvh{} is within 0.8 to 1.1\,mm of the best method. In camera-space MPJPE, which also counts where the hand is placed, \fpvh{} is first or level with the best on five of the eight ranked benchmarks and lower than all eight other methods on HOT3D Quest and HOT3D Aria (Appendix Table~\ref{tab:camera-all}).

\subsection{Correct labels after quality filtering}
\label{sec:res-clr}
\label{sec:res-tracker}
\label{sec:res-blind}
\label{sec:res-usable}
\label{sec:res-headset}
\label{sec:res-placement}
\label{sec:res-failures}

\begin{figure}[t]
\centering
\includegraphics{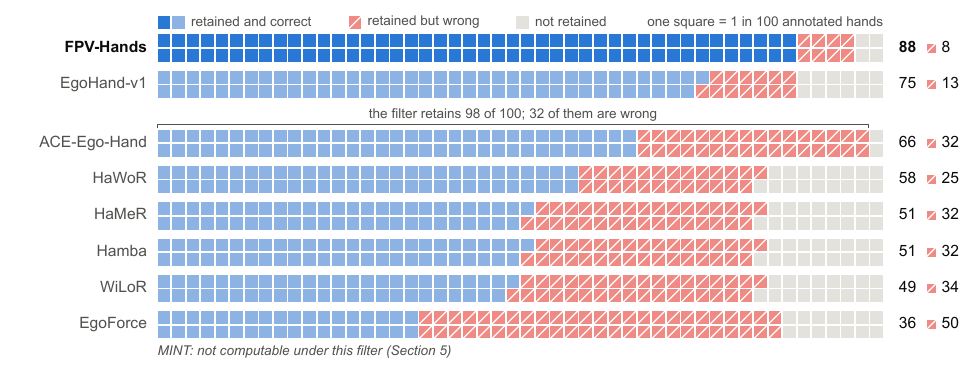}
\caption{\textbf{Hands retained by MINT's quality filter, correct and wrong.} One square is 1 of every 100 annotated hands on the five validation benchmarks, judged at $\tau = 20$\,mm (Section~\ref{sec:clr}); numbers: correct / wrong. WiLoR, HaMeR and Hamba: our crop-camera conversion and rotation (Appendix~\ref{app:conventions}).}
\label{fig:filterbars}
\end{figure}

\looseness=-1 MINT's quality filter retains nearly every estimate, including wrong ones; retention is equally high on industrial video (Table~\ref{tab:itw}). For every method, over four fifths of annotated hands still carry a label after it, while label precision ranges from \mfShareMax\% for \fpvh{} down to \mfShareMin\% for \mfShareMinName{} (Figure~\ref{fig:filterbars}).

\looseness=-1 Averaged over the threshold $\tau$, \fpvh{} has the highest \clr{} on the validation benchmarks, \aucOurs{}\%, against \aucEgohandv{}\% for EgoHand-v1, the next method, and it is highest under each of the ten filters at 20\,mm (Appendix~\ref{app:usable}). Its lead is largest on the three fisheye headsets, and part of it comes from reading the lens: on the rectified image instead, the same model retains \fxRetU{} to \fxRetQ{} points fewer hands (Section~\ref{sec:res-lens}). ACE-Ego-Hand is level on H2O and higher on OakInk2 and on both held-out benchmarks, but the lowest per-benchmark \clr{} of \fpvh{} is still higher than that of every other method (Appendix Table~\ref{tab:matrix}).

\paragraph{Label contamination.} \clr{} counts the hands that become correct labels; a pipeline also cares about the labels it keeps that should not be there. Of the labels a filter keeps, a \emph{wrong label} is the estimate of an annotated hand that is not a correct label, and a \emph{false label} is a hand reported where none is in the image (Table~\ref{tab:contam}). Under MINT's filter \ctOursTot\% of the labels \fpvh{} keeps are wrong or false, against \ctEgoTot\% for EgoHand-v1 and up to \ctMaxTot\% for the other methods. On the three benchmarks with frames where a hand is known to be out of view, false labels are rare for every method except ACE-Ego-Hand, whose released code reports a hand on nearly every frame; on workplace video \fpvh{} still reports hands where none is present (Appendix~\ref{app:itw}).

\begin{table}[t]
\centering
\small
\input{generated/tt_tab_v11_contam.tex}
\caption{\textbf{Recall and contamination of the labels a filter keeps,} five validation benchmarks pooled, $\tau = 20$\,mm (\%). \clr{}: correct labels per annotated hand. Wrong, False: share of kept labels that are wrong or that mark a hand where none is in the image; Total = Wrong + False.}
\tabnote{False labels are counted on frames where the hand is known to be out of view (HOT3D Quest, HOT3D Aria and OakInk2). --: MINT cannot be scored under MINT's filter (Section~\ref{sec:clr}). ACE-Ego-Hand on HOT3D Quest: full-size run, as in Figure~\ref{fig:filterbars}; Figure~\ref{fig:filters} uses width 480. Total is computed before rounding.}
\label{tab:contam}
\end{table}

\subsection{Reading the lens}
\label{sec:res-lens}
Rectified input has a cost that can be measured at inference: we run the same model on the rectified pinhole image that the pinhole methods receive, instead of the fisheye frame and its lens model (Table~\ref{tab:lens}). This measures what the rectified view loses for a model trained on native input. Retention under HumanEgo's filter falls on all three fisheye benchmarks, by \fxRetQ{}, \fxRetA{} and \fxRetU{} points. On HOT3D Quest and HOT3D Aria this is mostly coverage, as the rectified view holds only \fxKeptQ\% and \fxKeptA\% of the scored hands and only \fxInLossQ{} and \fxInLossA{} of the lost points are hands inside it; on UmeTrack \fxInLossU{} of the \fxRetU{} points are hands inside the view, which the model also tracks worse when rectified. Camera-space MPJPE rises on all three, most on HOT3D Aria, from \fxCamNA{} to \fxCamRA\,mm, while RA-MPJPE changes little. Reading the lens therefore buys coverage and placement; the hand's articulation comes from the rest of the network.

\begin{table}[t]
\centering
\small
\begin{tabular}{@{}lrrrr@{}}
\toprule
 & \shortstack{Hands inside\\rectified view (\%)} & \shortstack{Retention lost\\(points) $\downarrow$} & \shortstack{RA-MPJPE (mm)\\lens / rectified} & \shortstack{Camera-space (mm)\\lens / rectified} \\
\midrule
HOT3D Quest & \fxKeptQ & \fxRetQ & \fxRaNQ{} / \fxRaRQ & \fxCamNQ{} / \fxCamRQ \\
HOT3D Aria & \fxKeptA & \fxRetA & \fxRaNA{} / \fxRaRA & \fxCamNA{} / \fxCamRA \\
UmeTrack & \fxKeptU & \fxRetU & \fxRaNU{} / \fxRaRU & \fxCamNU{} / \fxCamRU \\
\bottomrule
\end{tabular}
\caption{\textbf{The same model with and without the lens.} \fpvh{} on the fisheye frame with its lens model (lens) and on the rectified pinhole image the pinhole methods receive (rectified). Retention: under HumanEgo's filter, on the scored hands. Details in the supplement.}
\label{tab:lens}
\end{table}

\subsection{In-the-wild industrial video}
\label{sec:res-itw}

The industrial recordings have no 3D ground truth, so we measure how each method's trajectories behave over time, with five measures:
\begin{itemize}
\setlength\itemsep{0pt}
\item \emph{Wrist jitter} is the mean magnitude of the wrist's jerk; it turns into action noise.
\item A \emph{wrist jump}, a frame-to-frame step over \jumpCm\,cm, can be a tracking error or a fast real movement, so the count is an upper bound on such errors.
\item A \emph{track break}, a hand lost and re-detected within 5 frames, splits one movement in two.
\item A \emph{left/right swap} assigns one hand's motion to the other hand.
\item A \emph{near-still step}, a wrist step under 1\,mm, can be a resting hand or a frozen track.
\end{itemize}
These recordings were delivered already rectified to pinhole video, with no raw fisheye frames, so all nine methods read the same rectified video from the headset's left camera. For jitter and jumps each baseline's depth is scaled to the headset's stereo depth and \fpvh{} is used unscaled (Appendix~\ref{app:stereo}).

\begin{table}[t]
\centering
\tabnat\setlength{\tabcolsep}{3.5pt}
\input{generated/tt_tab_v5_itw.tex}
\caption{\textbf{Industrial video.} Wrist jitter with 95\% intervals over recordings, event rates, and the share of hand slots (left and right, two per frame) that each filter retains.}
\tabnote{\textbf{Bold}: lowest. Near-still and retained shares have no better direction. $^a$Runs on WiLoR's detector, so its track breaks, swaps and HumanEgo retention are close to WiLoR's.}
\label{tab:itw}
\end{table}

\fpvh{} has the lowest wrist jitter of the nine methods (Table~\ref{tab:itw}), at \jtOurs\,m/s$^3$. ACE-Ego-Hand is second at \jtAce\,m/s$^3$, and the other seven methods are several times higher. On the three fisheye validation benchmarks, the wrist jitter of \fpvh{} is the closest of any method to the ground truth's; on H2O and OakInk2 its jitter is below the ground truth's and EgoHand-v1 and ACE-Ego-Hand are closer to it, where capture noise in the ground truth and over-smoothing cannot be told apart (Appendix Table~\ref{tab:jerk}). On industrial video, without any smoothing added by us, \fpvh{} also makes the fewest wrist jumps and track breaks and, like ACE-Ego-Hand and MINT, no left/right swaps.

\fpvh{} and EgoHand-v1 have the most near-still steps. A near-still step can mean a frozen track, which would be a fault, or a hand at rest, which is correct. Industrial video cannot tell the two apart, so we checked on the annotated benchmarks, where the true wrist motion is known: in only \restMoveOurs{} of the near-still steps of \fpvh{} does the true wrist move more than 5\,mm, so they are almost always hands that are indeed stationary. Together with its low acceleration error, which penalizes frozen tracks, this indicates that \fpvh{} is smooth rather than frozen. Its remaining errors on industrial video include a hand briefly misplaced after fast head motion, finger pose that degrades while a tool hides the fingers, and a bystander's hand attributed to the wearer (examples in the supplement).

\paragraph{A larger workplace set.} On \fwViews{} harder one-minute clips (\fwHours{} hours) from \fwSources{} sources, \fpvh{} makes the fewest large wrist steps of the four methods we ran there, in every source (Appendix~\ref{app:itw}, with hard frames in Figure~\ref{fig:fail-m}).

\FloatBarrier
\input{sections/v11_recipe}
\input{sections/v11_release}

\section{Limitations}
\label{sec:limits}
The main limitations of \fpvh{} and of this evaluation are:

\begin{itemize}
\setlength\itemsep{0pt}\setlength\topsep{0pt}
\item It can place the hand too near or too far, most on the held-out participants, because it outputs hands at an average size (Section~\ref{sec:train}; Appendix Tables~\ref{tab:camera} and~\ref{tab:camera-all}), and its finger articulation is not the best on every benchmark (Appendix Table~\ref{tab:acc-pa}).
\item Like ACE-Ego-Hand and WiLoR, it reports hands on some frames where none is present (Appendix~\ref{app:itw}).
\item Pinhole methods see only our rectified view (bounded for ACE-Ego-Hand in Appendix~\ref{app:acefov}). The industrial recordings were delivered already rectified, and on the larger workplace set \fpvh{} also read rectified video, so the workplace results do not yet test its fisheye input.
\item We train no robot policy: we measure label quality, not downstream policy performance.
\end{itemize}

\section{Conclusion}
\label{sec:conclusion}
Egocentric video is becoming a main source of training data for robot manipulation, and the hand tracker is the step that turns that video into actions. This paper argues that the tracker should be built for egocentric video, not adapted to it. Three properties of such video matter. The lens is part of the signal: reading fisheye frames as recorded keeps the hands at the edge of the view that rectification throws away. Presence is not binary: a hand hidden by a tool is still working, while a hand that has left the view should produce no label. And motion is the label: robot actions are computed from how the hand moves, so smoothness should be supervised and measured against ground truth, not only added by a filter afterwards. A frozen video world model, read through a small adapter, already carries much of what is needed.

For the egocentric community, these results suggest three follow-ups. Benchmarks and capture rigs could report and release calibrated lens models, so that methods can be compared on native fisheye input rather than on a rectified crop. Pipelines that train robots on human video could measure how many correct labels survive their quality filters, as \clr{} does, since a filter that checks only continuity passes a smooth track in the wrong place. And the link between label errors and real-robot success, which we do not measure, is the experiment that would test which label errors matter.

\looseness=-1 The largest gain may be in data. A tracker that reads the lens keeps hands that rectification cuts off, and a tracker that yields more correct labels after filtering turns more of every recording into training data. Calibrated lens models already come with headsets such as Aria and Quest and with datasets such as HOT3D, yet most released trackers need rectified input, which throws the edge of the view away. Keeping the raw fisheye frames and reading them directly recovers supervision that is already recorded.

Within this evaluation, \fpvh{} has the lowest or tied-lowest acceleration error on all nine annotated benchmarks, and the lowest or tied-lowest RA-MPJPE on five. Pooled over the validation benchmarks, it yields the most correct labels under each of the ten quality filters we reproduce. On industrial workplace video, it has the lowest wrist jitter of the nine methods we compare, and on a larger workplace set it makes the fewest large wrist steps of the four methods we ran there. Its next steps are world-frame evaluation and better depth, finger articulation and rejection of hands that are out of view.

\renewcommand{\bibfont}{\small}
\bibliographystyle{plainnat}
\bibliography{refs_fixed,refs_v9,refs_v10}

\appendix
\input{sections/v9_config}
\input{sections/v11_recipe_app}
\input{sections/v11_mix_app}
\setlength{\intextsep}{5pt plus 2pt minus 2pt}\setlength{\floatsep}{5pt plus 2pt minus 2pt}\setlength{\textfloatsep}{6pt plus 2pt minus 2pt} 

\section{Quality filters, correct labels and further pose tables}
\label{app:main-extra}

\paragraph{Quality filters.} Each of the ten filters (Section~\ref{sec:clr}) retains or drops a hand in a frame:
\begin{enumerate}
\setlength\itemsep{0pt}
\item \textbf{MINT}~\cite{zhu2026mint} retains stretches of at least 2\,s with a hand present, drops jumps above 0.15\,m or 45$^\circ$ per frame and speed outliers, and fills gaps of up to 30 frames. This primary filter is called MINT's quality filter below, to distinguish it from MINT the estimator.
\item \textbf{HumanEgo}~\cite{wang2026humanego} drops detection runs shorter than 30 frames as likely false detections and fills gaps of up to 10 frames.
\item \textbf{TriHands} (Li et al.~\cite{li2026cotraining}) fills gaps of up to 12 frames and leaves longer gaps empty.
\item \textbf{DexWild}~\cite{tao2025dexwild} retains a recording only if the hand is lost on at most 25\% of its frames, and fills the gaps.
\item \textbf{Phantom}~\cite{lepert2025phantom} retains a hand only if at most 10\% of its keypoints lie within 5 pixels of the image edge, and drops both hands when the left hand appears to the right of the right hand.
\item \textbf{EgoMimic}~\cite{kareer2024egomimic} retains a frame if, over the next 10 action steps, the palm stays in the image and moves at most 100 pixels per step.
\item \textbf{Open-AoE}~\cite{li2026openaoe} fills gaps of up to 10 frames and retains segments of at least 2\,s.
\item \textbf{LingBot}~\cite{wu2026lingbot} retains a recording only if at least 20\% of its frames are valid.
\item \textbf{Masquerade}~\cite{lepert2025masquerade} keeps frames with at least one hand present.
\item \textbf{VITRA}~\cite{li2025vitra} keeps a frame if the hand is also present in the next frame.
\end{enumerate}
Thresholds come from each paper or its released code.
No filter checks where the hand is, so a continuous track in the wrong place passes. Filled gaps are linear interpolations, scored as such.

\paragraph{Correct labels.} An \emph{estimate} is a method's output and a \emph{label} is what a pipeline trains on, so an estimate the filter retains becomes a label. An \emph{annotated hand} is one hand in one frame with 3D ground-truth joints and at least one ground-truth joint inside the image. The estimate for it is a \emph{correct label} if it meets all five conditions:
\begin{itemize}
\setlength\itemsep{0pt}
\item[(i)] \emph{Retained:} the filter retains it, so it becomes a label.
\item[(ii)] \emph{On the correct hand:} its projected knuckle centroid falls near the ground-truth one, within a tolerance that scales with the hand's image size, so an estimate drawn on the wrong object or the other hand fails.
\item[(iii)] \emph{Accurate:} its RA-MPJPE is at most $\tau$ (20\,mm at the operating point).
\item[(iv)] \emph{Not frozen:} it fails if the ground-truth wrist moved more than 5\,mm since the previous annotated frame (150\,mm/s at 30 frames per second) while the estimated wrist moved less than 1\,mm.
\item[(v)] \emph{Not swapped:} with both hands annotated, its wrist is not nearer the other hand's ground-truth wrist.
\end{itemize}
At 20\,mm RA-MPJPE the hand and fingers are roughly in place. The reported average, $\overline{\text{\clr{}}}$, covers $\tau$ from 5 to 40\,mm by the trapezoidal rule.

\paragraph{Formulas.} With $\mathcal{A}$ the annotated hand instances, $k_h = 1$ if the filter retains the estimate of $h$,
$\ell_h = 1$ if it lies on the correct hand in the image, and $q_h$, $x_h$ flagging a frozen or swapped
estimate,
\eqCLR[.]
\clr{} factors as retention rate $R$ times \emph{label precision} $P(\tau)$, the share
of retained estimates that are correct labels:
\begin{equation}
  \mathrm{CLR}(\tau) = R \cdot P(\tau), \qquad
  R = \frac{1}{|\mathcal{A}|}\sum_{h\in\mathcal{A}} k_h, \qquad
P(\tau) = \frac{\sum_{h\in\mathcal{A}} k_h \ell_h \mathbf{1}[e_h \le \tau](1-q_h)(1-x_h)}
               {\sum_{h\in\mathcal{A}} k_h}.
\end{equation}
$P(\tau)$ counts only retained estimates of annotated hands, so it does not include false
positives on absent or unannotated hands. Figure~\ref{fig:filterbars} shows the counts per 100 annotated hands from which
label precision follows. We report the mean over $\tau$ from 5 to 40\,mm, $\overline{\text{\clr{}}}$, as average recall in object detection averages over intersection-over-union thresholds~\cite{hosang2016,lin2014coco} and the 3D percentage of correct keypoints (PCK) is summarized by its area under the curve~\cite{zimmermann2017}.

MINT cannot be scored under its own filter on the annotated benchmarks. It estimates 31-frame windows separately, so its tracks end at each window boundary and the filter's 60-frame (2\,s) rule removes all of them. HumanEgo's filter (its segment and gap rules) covers all nine methods. Each benchmark recording is scored in evaluation windows, short runs of consecutive frames, and every filter runs within one window, so for the other methods rules on spans longer than a window are shortened to it. On industrial video each one-minute recording is one continuous track, so MINT's filter applies to MINT there.

\begin{table}[!htb]
\centering
\tabwider
\input{generated/tt_tab_v10_acc_pa.tex}
\caption{\textbf{PA-MPJPE (mm) $\downarrow$} on the populations of Table~\ref{tab:acc}. Bold and rank as in Table~\ref{tab:acc}; conventions in Appendix~\ref{app:conventions}.}
\label{tab:acc-pa}
\end{table}

\begin{table}[!htb]
\centering
\tabwider
\input{generated/tt_tab_v10_camera.tex}
\caption{\textbf{Depth ratio (estimated / true) and camera-space difference to ACE-Ego-Hand} on hands all three reference methods detect; the camera-space values themselves are in Table~\ref{tab:camera-all}.}
\tabnote{Negative difference: \fpvh{} lower. Rank: \fpvh{}'s camera-space rank among the three. $^\ddagger$\mUmetrackJoints{} shared joints. $^a$No rank: the labels are larger than the hands (EgoDex paragraph below). Differences are computed before rounding.}
\label{tab:camera}
\end{table}

\begin{table}[!htb]
\centering
\tabwider
\input{generated/tt_tab_v10_camera_all.tex}
\caption{\textbf{Camera-space MPJPE (mm) $\downarrow$ for all nine methods,} each on the hands it and the three reference methods detect.}
\tabnote{\input{generated/tab_camera_all_note.tex}}
\label{tab:camera-all}
\end{table}

The depth ratio of Table~\ref{tab:camera} is the median, over the hands $\mathcal{H}$ that \fpvh{}, ACE-Ego-Hand and WiLoR all detect, of estimated over ground-truth root depth, with $z$ the depth along the optical axis:
\eqDepthRatio[.]

\paragraph{EgoDex.} Ground truth comes from the headset's own hand tracking, whose projected joints may not match the synthesized video~\cite{hoque2025egodex}; we measure the projected hand at about 1.2 times its image size. Even the most accurate methods have about 20\,mm RA-MPJPE there, so EgoDex is not pooled and Table~\ref{tab:camera} gives it no rank.

\paragraph{Published values.} Under its paper's protocol, our rerun of ACE-Ego-Hand on ARCTIC comes close to its published value (\rpAceSfOurs{} against \rpAceSfPub\,mm MPJPE). Published PA-MPJPE values for HaWoR, WiLoR and HaMeR on ARCTIC match neither of our two ways of charging a missed hand, and published H2O values use a different split.

\section{Evaluation protocol: details}
\label{app:protocol}

\paragraph{Pose metrics.} Each metric compares the estimated 3D joints of a hand with its ground-truth joints in the camera frame; they differ in what is aligned before the error is measured. A hand instance $h$ is one hand in one frame. $\mathbf{J}_{h,j}$ and $\hat{\mathbf{J}}_{h,j}$ are the ground-truth and estimated positions of joint $j$ in the camera frame, for $j$ in the set $\mathcal{J}$ of 21 joints. The root $r$ is the wrist, and $\mathbf{P}_{h,j} = \mathbf{J}_{h,j} - \mathbf{J}_{h,r}$, $\hat{\mathbf{P}}_{h,j} = \hat{\mathbf{J}}_{h,j} - \hat{\mathbf{J}}_{h,r}$ are root-aligned joints. $\mathcal{H}$ is the set of annotated hands that the scored method and three reference methods, \fpvh{}, ACE-Ego-Hand and WiLoR, all detect (see below), pooled per benchmark. UmeTrack is the one exception. Its landmarks differ from MANO's, so on UmeTrack every metric uses the \mUmetrackJoints{} joints the two share, with the centroid of the four finger knuckles as the root.
\begin{itemize}
\setlength\itemsep{0pt}
\item \textbf{Camera-space MPJPE} (mean per-joint position error) is the mean 3D distance in millimetres between estimated and ground-truth joints in the camera's coordinate frame,
\eqCam[.]
Nothing is projected to the image and no alignment is applied, so a hand at the wrong distance or in the wrong place is penalized. It is the strictest of the three pose metrics, because it asks whether a robot replaying the trajectory would put its hand in the correct place; translation errors can dominate it.
\item \textbf{RA-MPJPE}, the root-aligned error, aligns the wrists only:
\eqRA[.]
It measures how the hand and fingers are posed around the wrist. Orientation, scale and articulation affect it, and distance from the camera does not. It is our main pose metric, because the correctness test below needs a hand that is posed correctly wherever it is placed.
\item \textbf{PA-MPJPE}, the Procrustes-aligned error, applies the least-squares similarity transform $(s_h,\mathbf{R}_h,\mathbf{t}_h)$ from estimate to ground truth first:
\eqPA[.]
With translation, rotation and scale removed, it measures finger articulation only; a hand estimated too large, for example, is first scaled to the true size.
\item \textbf{Acceleration error}~\cite{kanazawa2019hmmr,kocabas2020vibe} compares the frame-to-frame acceleration (mm/frame$^2$) of each joint relative to the wrist with the true one,
\eqAccel[,]
over the hands and frames $\mathcal{T}$ for which frames $t-s$, $t$ and $t+s$ are all scored, with $s$ the annotation spacing (Appendix~\ref{app:protocol}). It penalizes an estimate that freezes as well as one that jitters.
\end{itemize}
We do not report world-aligned MPJPE, because it also scores an estimated camera trajectory and \fpvh{} outputs hands in the camera frame without estimating camera motion.

\paragraph{Which hands enter the pose error.} A method that skips difficult hands lowers its mean error, so each method is scored only on the hands that it and the three reference methods all detect. A hand \fpvh{} misses is scored for no method, and misses are charged separately, in the correct-label recall below.

\paragraph{Statistics.} Two methods are compared through a 95\% paired bootstrap interval of their difference. We resample the recordings with replacement, recompute the difference on each resample, and take the central 95\%. Resampling whole recordings keeps dependent frames together, and scoring both methods on the same resamples cancels most of the difference between easy and hard recordings. We call this the paired test. One method is \emph{better} if this interval lies entirely on one side of zero and the difference exceeds 1 percentage point for rates, 10\% for errors or 0.3\,mm for camera-space MPJPE; \emph{slightly better} if the interval excludes zero but the difference is within the margin; and otherwise the two are \emph{level}. All pose standings use this test.

\paragraph{Data.} Five benchmarks each contain a single participant, so their intervals describe variation across one person's recordings. The in-the-wild set has \itwMinutes{} one-minute recordings from \itwSites{} workplaces (wood carving, shoe making, panel assembly, metalwork and wiring-harness assembly). The presence-annotated set has \fcClips{} clips with \fcFrames{} hand-absent instances; its interval is over clips. Bootstrap intervals use 10,000 resamples.

\begin{table}[!htb]
\centering
\tabnat
\setlength{\tabcolsep}{4pt}
\begin{tabular}{@{}l l l l >{\raggedright\arraybackslash}p{0.29\linewidth}@{}}
\toprule
Method & Type & Fisheye input & Hand detector & Evaluated datasets in training \\
\midrule
\fpvh{} & video & frame + lens model & -- & HOT3D Quest and Aria, H2O, OakInk2, ARCTIC, Ego-Exo4D (not the participants, splits or recordings we score)$^a$ \\
EgoHand-v1 & per frame + smoothing & own crop, lens model & WiLoR's & not stated; excludes HOT3D, H2O and ARCTIC \\
ACE-Ego-Hand & video & rectified & none (whole frame) & HOT3D Aria$^b$, H2O, OakInk2, ARCTIC (not the participant we score) \\
HaWoR & video & rectified & own & HOT3D$^c$, ARCTIC \\
EgoForce & per frame & frame + lens model & own & HOT3D Aria, H2O, ARCTIC (not the participant we score) \\
MINT & video & rectified & own & EgoDex$^d$ \\
WiLoR & per image & rectified & own & HOT3D$^c$, ARCTIC \\
HaMeR & per image & rectified & WiLoR's & none of the evaluated datasets$^e$ \\
Hamba & per image & rectified & WiLoR's & none of the evaluated datasets$^e$ \\
\bottomrule
\end{tabular}
\caption{\textbf{Inputs to each method.} Rectified: reprojected to a pinhole image with the same focal length. Last column: as each method's paper reports.}
\tabnote{$^a$No recording of UmeTrack, EgoDex or the industrial workplaces (Section~\ref{sec:setup}). $^b$HOT3D Aria by its paper's counts. $^c$Headset not stated. $^d$Labels produced by HaWoR. $^e$Image datasets only (Method inputs, below).}
\label{tab:inputs}
\end{table}

\paragraph{Presence threshold.} Each method's presence threshold stays fixed when $\tau$ varies (0.859 for \fpvh{}, 0.5 for the others), so $\overline{\text{\clr{}}}$ is an average recall over $\tau$, and a missed, discarded, frozen or swapped hand fails at every threshold. Unlike PCK, which counts joints, \clr{} counts hand instances. The value 0.859 was chosen on four scored benchmarks, OakInk2, Ego-Exo4D, UmeTrack and HOT3D Aria, subject to a limit on missed half-visible hands on each; the Ego-Exo4D limit decides the value. The supplement gives the \clr{}, retention and false hands of \fpvh{} at both thresholds.

\paragraph{Method inputs.} In Table~\ref{tab:inputs}, ``WiLoR's'' means the method runs on WiLoR's hand boxes; the released demos of HaMeR and Hamba find hands through a full-body detector instead. For ACE-Ego-Hand, the recording counts and frame size given in its paper match HOT3D Aria, not HOT3D Quest. MINT's training labels are produced by HaWoR, which trained on HOT3D and ARCTIC. The papers of HaWoR and WiLoR do not state which HOT3D headset, so Table~\ref{tab:acc} marks both HOT3D headsets. HaMeR and Hamba trained on FreiHAND, HO3D, InterHand2.6M and other image datasets.

\input{sections/metrics_v11_app}

\begin{table}[!htb]
\centering
\tabwider
\input{generated/tt_tab_v69_jerk.tex}
\caption{\textbf{Wrist jitter (m/s$^3$) of the ground truth and of each method} on frames where all nine detect the hand (definition of Table~\ref{tab:itw}, no depth scaling).}
\tabnote{Closer to the ground truth is better. Capture noise adds jerk, so the ground truth likely overstates the real hand's. Below the ground truth (H2O, OakInk2), capture noise and an over-smooth track cannot be told apart. $^\ddagger$\mUmetrackJoints{} joints, knuckle-centre root. ARCTIC, Ego-Exo4D and EgoDex not shown.}
\label{tab:jerk}
\end{table}

\paragraph{Statistics.} Standings in Tables~\ref{tab:acc}, \ref{tab:accel} and~\ref{tab:acc-pa}, the nine-method camera-space places of Table~\ref{tab:camera-all} and Figure~\ref{fig:hero} use the paired test against \fpvh{}; Table~\ref{tab:camera} ranks three methods by value (ties within 0.5\,mm). Read by value with ties within 0.5\,mm instead, the RA-MPJPE places differ on UmeTrack (first outright) and on H2O and held-out ARCTIC (second). Verdicts of slightly better (interval excludes zero, difference within the margin): RA-MPJPE of \fpvh{} minus ACE-Ego-Hand on H2O, \vdAceHtwoO\,mm, and on held-out ARCTIC, \vdAceArctic\,mm; PA-MPJPE on \vdPaHiddenList\,mm.

\paragraph{Table conventions.}\label{app:conventions} $\downarrow$/$\uparrow$: lower/higher is better. In Tables~\ref{tab:acc}, \ref{tab:accel} and~\ref{tab:acc-pa} bold marks the lowest value of each row, whichever method has it (values that print the same are all bold), and the rank of \fpvh{} is one plus the number of methods better or slightly better than it under the paired test, with ``='' (tied) when some method is level with it or behind it only within the margin. In Table~\ref{tab:camera-all} bold marks values within 0.5\,mm of the lowest; elsewhere it marks the single best value. --: value not shown or not available; each table note says why. In Table~\ref{tab:accel} \fpvh{}'s own value varies by at most \acOursDev{} across pairings. $^\circ$The method reports training on this dataset. For \fpvh{}, and for ACE-Ego-Hand and EgoForce on ARCTIC, the training split excludes the participant or split we score, so the mark means training on other parts of the dataset; for \fpvh{} on Ego-Exo4D it means training on recordings other than the scored ones; the HOT3D splits of the other methods are by recording, so their HOT3D mark means the participant may have been seen. --: MINT trained on EgoDex, so its pose errors there are not shown; its acceleration error is (Table~\ref{tab:accel}). $^\ddagger$\mUmetrackJoints{} joints shared with MANO. $^a$Ego-Exo4D's three-frame acceleration is rescaled to one frame. We convert the crop camera of WiLoR, HaMeR and Hamba to the full image. For HaMeR and Hamba we apply the camera rotation their released code omits; for WiLoR we apply it on the benchmarks where a test of its residual rotation against the viewing ray shows it is missing (supplement). Camera space has no rank on EgoDex.

\paragraph{Pre-specified and post-hoc choices.} The correct-label definition, the 20\,mm threshold and MINT's filter were fixed before \clr{} was computed. The five-benchmark pool, the threshold average, the comparison by lowest value over benchmarks, the paired test for every standing (earlier versions read pose errors by value with ties within 0.5\,mm) and HumanEgo's filter as the second filter were chosen after the first results. So were the paired test's margins: 10\% for RA-MPJPE, PA-MPJPE and acceleration error, whose scale differs across benchmarks, and an absolute 0.3\,mm for camera-space MPJPE, whose values reach tens of millimetres, where 10\% would not separate differences of several millimetres.

\paragraph{Input sizes.}
ACE-Ego-Hand reads frames at 832$\times$480 on OakInk2 and EgoDex, \mAceHoInput{} on ARCTIC and H2O, 480$\times$640 on UmeTrack and width 480 on Ego-Exo4D; on H2O, width 832 as in its paper gave a higher RA-MPJPE (\ahRaEight{} against \ahRaSix\,mm). On HOT3D Quest the pose tables use a full-size run (RA-MPJPE \aqRa{} against \aqRaOld\,mm at width 480), and so do the \clr{} at 20\,mm of Table~\ref{tab:matrix}, its pools and Figure~\ref{fig:filterbars} (\aqClr\% under MINT's filter, against \aqClrOld\% at width 480). Only the 20\,mm point exists for that run, so its acceleration error, the \clr{} at other thresholds or averaged over them, the ten-filter comparison and the \clr{} leads with intervals keep the width-480 run. At full size its RA-MPJPE on Ego-Exo4D is 24.1\,mm, where \fpvh{} has 17.5\,mm, so no verdict of Table~\ref{tab:acc} changes. The camera-space rows use full-size runs or reruns of our standard rectified input (Appendix~\ref{app:acefov}) on Ego-Exo4D, HOT3D Quest and HOT3D Aria.

\paragraph{EgoHand-v1.} EgoHand-v1 outputs a SOMA hand mesh. Following its paper, we map it to MANO topology with the released mapping and fit MANO by Levenberg--Marquardt (its own fit is not released). The fit residual is \cbMedMin{} to \cbMedMax\,mm median per recording, at most \cbPLargest\,mm at any recording's 95th percentile, and below 10\,mm for all of about \cbHands{} hands.

\paragraph{Reference set.}
Each column also drops its own method's misses, so columns differ slightly. UmeTrack's wrist and fingertip landmarks differ from MANO's and it has no thumb-base landmark, which leaves \mUmetrackJoints{} comparable joints. WiLoR detects the fewest hands, which bounds the set at 68.9\%, 81.1\% and 84.2\% of annotated hands on HOT3D Quest, UmeTrack and HOT3D Aria. UmeTrack's MANO left-hand model has a known sign error in its shape blend shapes; rescoring with the corrected model changes no verdict.

\paragraph{Crop cameras of the per-image methods.}\label{app:crop} WiLoR, HaMeR and Hamba estimate each hand in a square crop around it, with their own virtual camera for the crop. We make two corrections to their released code. First, we convert the crop camera to the full image, on which their placement and \clr{} depend (supplement). Second, a crop around a hand away from the image centre is seen obliquely, along that hand's viewing ray rather than along the camera's optical axis, so the hand's orientation predicted in the crop must be rotated by the angle between the two to be correct in the camera frame. The released code of HaMeR and Hamba omits this rotation, which shows as a tilt error that grows with the hand's distance from the image centre; we apply it, and for WiLoR we apply it where a test of its residual rotation shows it missing.

\paragraph{Off-axis orientation of the per-image methods.} HaMeR and Hamba, run with their released code, show a pitch error equal to the angle between the hand's viewing ray and the optical axis, as their code applies no camera rotation to the predicted hand; rotating the same outputs toward each crop's ray, which is not a rerun, lowers their RA-MPJPE on every benchmark. For WiLoR, a test of its residual rotation against the viewing ray, fixed before its results were read, selected the rotated outputs on \wvRotNW{} of the nine benchmarks (HOT3D Quest, UmeTrack, H2O, OakInk2 and EgoDex) and the outputs as run on the other four (supplement). The chosen variant feeds every metric, except that WiLoR's acceleration error uses its outputs as run on every benchmark; the rotation, which turns the hand about its wrist, raises the camera-space MPJPE of HaMeR and Hamba on \rfFixRaisesHamerW{} of the nine. The other variants are in the supplement, as is 3D PCK, which keeps the released outputs.

\FloatBarrier
\section{Correct-label recall: details}
\label{app:usable}

\begin{table}[!htb]
\centering
\tabnat
\input{generated/tt_v10_tab_v3_matrix.tex}
\caption{\textbf{\clr{} (\%) by benchmark under both filters,} ACE-Ego-Hand on HOT3D Quest at full size.}
\tabnote{--: no MINT camera estimate. WiLoR, HaMeR, Hamba: our crop-camera conversion, rotation as in Appendix~\ref{app:conventions}.}
\label{tab:matrix}
\end{table}

\begin{figure}[!htb]
\centering
\includegraphics{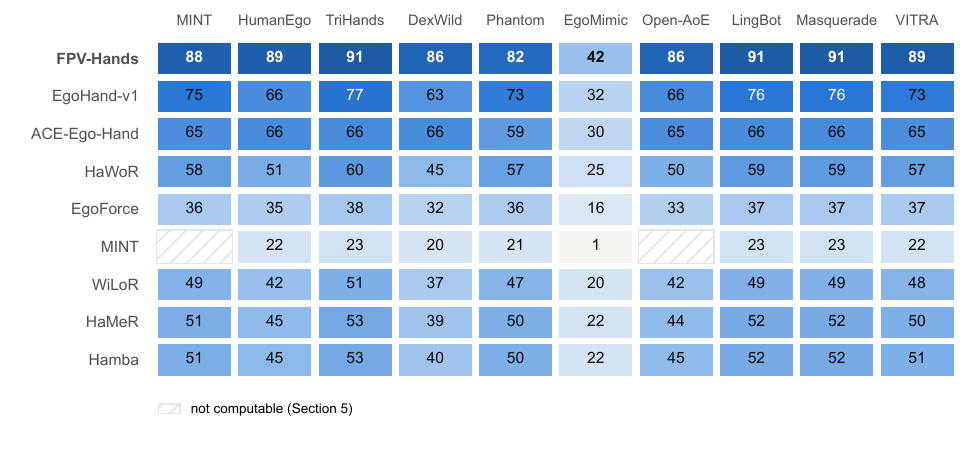}
\caption{\textbf{\clr{} (\%) under each of the ten filters,} five validation benchmarks pooled; ACE-Ego-Hand on HOT3D Quest at width 480. Hatched: MINT, not computable.}
\label{fig:filters}
\end{figure}

\begin{table}[!htb]
\centering
\tabnat
\begin{tabular}{@{}lr@{}}
\toprule
Method & $\overline{\text{\clr{}}}$ (\%) $\uparrow$ \\
\midrule
\fpvh{} & \textbf{\aucOurs} \\
EgoHand-v1 & \aucEgohandv \\
ACE-Ego-Hand (HOT3D Quest at width 480) & \aucAce \\
HaWoR & \aucHawor \\
EgoForce & \aucEgoforce \\
WiLoR & \aucWilor \\
HaMeR & \aucHamer \\
Hamba & \aucHamba \\
\bottomrule
\end{tabular}
\caption{\textbf{\clr{} averaged over $\tau$ from 5 to 40\,mm}, MINT's filter, five validation benchmarks.}
\label{tab:auc}
\end{table}
\paragraph{Averaged values.} Under MINT's filter, $\overline{\text{\clr{}}}$ ranges from \aucOurs\% for \fpvh{} to \aucMin\% for \aucMinName{} (Table~\ref{tab:auc}). \fpvh{} is highest at every threshold from 10 to 40\,mm; only at 5\,mm, where no method exceeds 12\%, is ACE-Ego-Hand ahead. At 20\,mm the first three reach \ntMintFOurs\%, \ntMintFEgohandv\% and \ntMintFAce\%; under HumanEgo's filter, MINT reaches \ntUcMint\%, against \ntUcOurs\% for \fpvh{}.

\paragraph{What the filters retain.} For \hrWorseNames{} alone of the \hrNScored{} methods MINT's filter applies to, most labels that reach training are wrong. Most wrong labels are drawn in the wrong part of the image (for WiLoR, HaMeR and Hamba, after our crop-camera conversion) or have joints more than 20\,mm off; frozen and swapped hands are at most \ntMinorMax\% of retained hands for any method under HumanEgo's filter. For every method but MINT, retained hands have a mean RA-MPJPE within \svMaxGap\,mm of all detected hands. As a check, when we shifted 60 frames of one HOT3D Aria trajectory by 10\,cm, nine of the ten filters retained every shifted frame, and when we froze them, every filter retained the frozen span; our correctness test rejected every shifted frame and 57 of the 60 frozen ones.

\paragraph{Lowest per-benchmark value.} On its weakest validation benchmark, HOT3D Quest, \fpvh{} reaches \mxLowOursMint\%, while every other method falls to \mxLowNextMint\% or lower on at least one. Under HumanEgo's filter it also has the smallest share of retained hands drawn in the wrong part of the image, 4.6\% compared with 6.1\% for EgoHand-v1, and the smallest share above 20\,mm RA-MPJPE, 5.7\% compared with 9.8\%.

\paragraph{EgoHand-v1.} EgoHand-v1 runs on WiLoR's boxes, so it misses the hands WiLoR misses. On the \adEgoN{} hands that all four methods detect, \fpvh{} reaches \adEgoOursMint\% under MINT's filter and \adEgoOursHe\% under HumanEgo's, and EgoHand-v1 reaches \adEgoEgoMint\% and \adEgoEgoHe\%. Even counting EgoHand-v1 as correct on every retained hand that fails only the 20\,mm threshold, an upper bound given its fit residual, \fpvh{} stays higher under \skLeadPosN{} of the ten filters, by at least \skLeadMinPos{} percentage points, and is level under Phantom.

\FloatBarrier
\section{In-the-wild industrial video: details}
\label{app:itw}

Jitter, jumps and near-still steps are scored on frames where the method and the three reference methods all detect the hand (for \fpvh{} in Table~\ref{tab:itw}: jitter where ACE-Ego-Hand and WiLoR detect it, jumps and near-still steps where HaMeR also does); track breaks and swaps use each method's own detections, and retained shares use all frames, two hand slots per frame. Over all 21 joints \fpvh{} still has the lowest jitter (\jtAllJointOurs{} compared with \jtAllJointAce{} for ACE-Ego-Hand). ACE-Ego-Hand's released code predicts on every fourth frame and linearly interpolates in between, so most of its jitter at 30\,fps arises at those frames. Sampled every fourth frame on ACE-Ego-Hand's prediction frames, \fpvh{} still has the lowest wrist jitter of the nine methods (10.7 compared with 17.5\,m/s$^3$ for ACE-Ego-Hand); sampled midway between them, where its values are interpolated, ACE-Ego-Hand is slightly lower (9.8 against 10.7). In wrist jumps per minute, paired over recordings on each method's own frames, \fpvh{} is lower than ACE-Ego-Hand at \siteAceLowerN{} workplaces and level at \siteAceLevelN{} (\siteAceLevelNames). Most of the gap to ACE-Ego-Hand is at the wiring-harness workplace (4.3 against 21.7 per minute).

\paragraph{Events.} A track switch, a depth error or a fast real movement can each produce a wrist jump, so the count is an upper bound on tracking errors. In a sample of \fpvh{} jumps from the seven recordings with the most jumps (a separate in-the-wild set), two automatic passes agreed on 77, of which 55 were real fast movements; the errors came from two recordings, mostly a bystander's hand or one skeleton spanning two hands. These labels are automatic (one of four spot-checked labels was wrong), and the recordings were chosen for their high counts, so the share of real movement elsewhere is not known. Smoothing reduces ACE-Ego-Hand's extra jumps without removing them. After filling gaps of up to 5 frames and a One-Euro filter~\cite{casiez2012oneeuro} (minimum cutoff 1\,Hz, $\beta = 0.007$), its jump events (consecutive frames merged) fall from \evAceRaw{} to \evAceLight{} per minute; \fpvh{} has \evOurs{}. Only at shoe making does the gap close. A heavy filter brings it to \evAceHeavy{} per minute at a cost of up to \filtCostMax\,mm RA-MPJPE.

\paragraph{False hands.} On 300 separately labelled reference frames, with 67 hand-absent instances, \fpvh{} reports a hand on 42 (62.7\%) at either presence threshold, ACE-Ego-Hand on 66 and WiLoR on 55. One wood-carving recording supplies 41 of these 67 instances. The larger set's presence labels come from two automatic passes, a third resolving disagreements; undecided frames (22\% of instances) are left out, and these are the hardest hand-absent frames, so its rates are likely biased low. On the reference frames, 99.8\% of decided labels agreed. At its \fcThresh{} threshold \fpvh{} reports a hand on \txFalseHandOurs\% of the \fcFrames{} hand-absent instances (95\% interval over clips \fcLo{} to \fcHi\%), and at 0.5 on 41 of them (10.8\%; 6.7 to 21.2\%).

\paragraph{Depth scale.}\label{app:stereo} The in-the-wild headsets are stereo, which allows a simple depth check. We estimate one scale per session from sparse stereo matching over the first 10\,s and apply it to the rest of the recording, on \ssRecN{} of the \itwMinutes{} recordings, two per workplace. Scaling lowers the median relative depth difference to stereo on held-out frames for all nine methods, and \fpvh{} ends with the smallest, \ssOursAfterB\% after scaling compared with \ssOursBeforeB\% before. The jitter and jump metrics multiply each baseline's 3D output by one constant factor over all \itwMinutes{} recordings: the inverse of its median depth ratio to stereo for ACE-Ego-Hand (0.73) and WiLoR (0.98), and for the others the factor that moves their depth onto WiLoR's corrected depth (MINT 0.72, the rest 0.97 to 1.02).

\paragraph{Larger workplace set.} The set is an internal benchmark of \fwSelected{} one-minute clips, ranked by the hardness score of Section~\ref{sec:res-itw} and tagged per clip with the hard conditions it was picked for (for example gloves, tool occlusion, other people's hands, blur and a covered camera); the tags come from models and quality-check rules and were not checked by a person. Of the \fwDelivered{} clips delivered, \fwViews{} were scored, each on one main camera view (\fwHours{} hours). They come from \fwSources{} sources and include blur, poor light, gloves, bystanders, and spans where the camera is covered or not worn. \fpvh{}, ACE-Ego-Hand and WiLoR read the same rectified pinhole video; EgoHand-v1 reads the raw fisheye frames through its own lens model where it has one, and the rectified video otherwise. The video is split at timestamp gaps, and each method is scored on its own hand detections over the same frames. A step is counted between consecutive frames where the method reports the hand in both, and step rates are pooled over all tracked hand time. Image steps are measured in the rectified image, from \fpvh{}'s 2D output and from the other methods' 3D wrist projected into that image; 3D steps use each method's camera-space output without depth scaling, so they also reflect each method's depth scale. Hand presence has no ground truth here, so a higher present share is not more recall. \fpvh{} reports a hand in fewer slots than ACE-Ego-Hand (\fwPresOurs{} against \fwPresAce{}); counted per minute of video instead of per minute of tracked hand time, it still has the fewest steps of both kinds (\fwPxClipOurs{} and \fwMmClipOurs{} per hand slot), overall and in each source. Swaps and changes in the number of reported hands are counted per minute of video; on both, ACE-Ego-Hand is slightly lower than \fpvh{} (\fwSwAce{} against \fwSwOurs{} swaps, \fwFlAce{} against \fwFlOurs{} count changes), and both are far below WiLoR and EgoHand-v1.

\begin{figure}[!htb]
\centering
\includegraphics{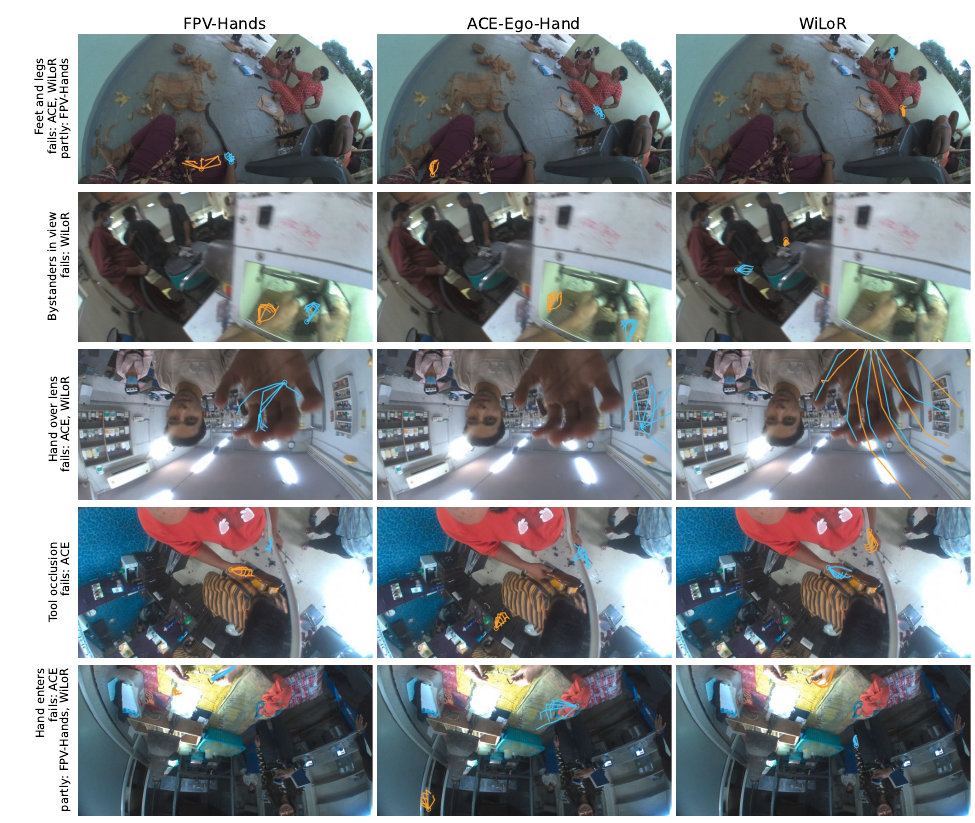}
\caption{\textbf{Hard workplace cases,} one frame per condition from the larger workplace set, chosen by a fixed rule; each method's left hand orange, right cyan, and row labels name the methods that fail. Row 3 is shown as recorded: by automatic tags, the camera is upside down for part of \hdInvClips{} of the \hdScored{} clips (\hdInvTime\% of their time). The supplement shows every condition, including frames where \fpvh{} fails.}
\label{fig:fail-m}
\end{figure}

\paragraph{Larger workplace set: steps.} On \fwViews{} harder one-minute clips (\fwHours{} hours) from \fwSources{} sources in India, China and Ghana, run for \fpvh{}, ACE-Ego-Hand, WiLoR and EgoHand-v1, \fpvh{} makes the fewest large wrist steps per minute of tracked hand, in the image (\fwPxOurs{} against \fwPxMin{} to \fwPxMax{}) and in 3D (\fwMmOurs{} against \fwMmMin{} to \fwMmMax{}), and the fewest in every source (Appendix~\ref{app:itw}). Figure~\ref{fig:fail-m} shows hard frames from this set.

\begin{table}[!htb]
\centering
\tabnat
\input{generated/tt_tab_v79_fourway.tex}
\caption{\textbf{Larger workplace set,} four methods, \fwHours{} hours.}
\tabnote{\textbf{Bold}: lowest step rate. Hand present: share of hand slots (two per frame) with a reported hand. Steps: per minute of tracked hand time; swaps and count changes: per minute of video.}
\label{tab:fourway}
\end{table}

\section{Qualitative examples}
\label{app:gallery}
\begin{figure}[!htb]
\centering
\includegraphics{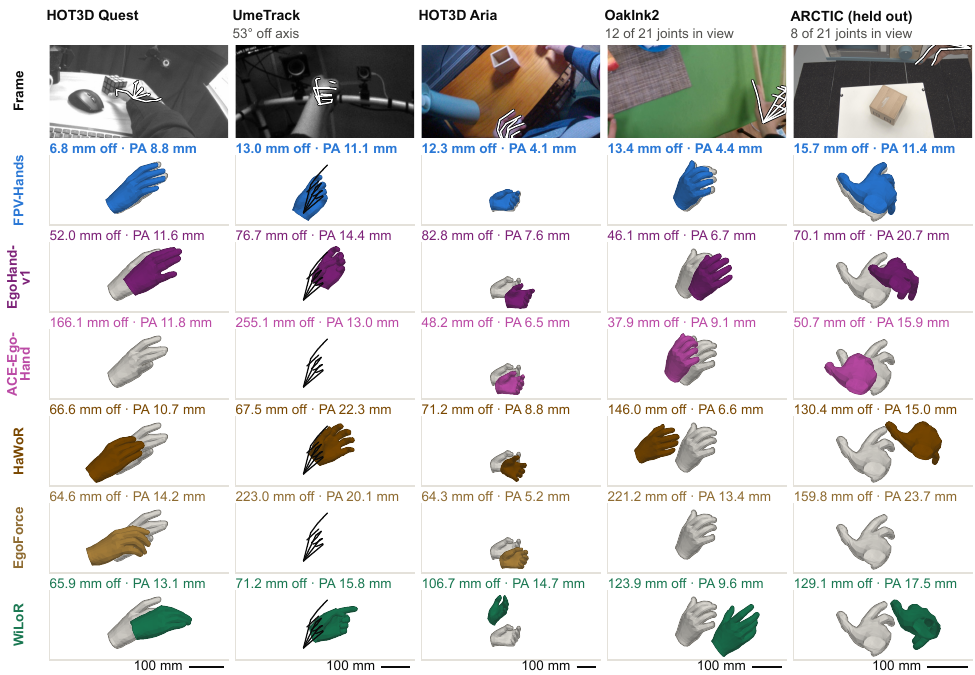}
\caption{\textbf{Where \fpvh{} places the hand clearly better:} one frame per benchmark, picked by a fixed rule (Appendix~\ref{app:gallery}) from 384, 100, 29, 9 and 9 qualifying hands on HOT3D Quest, UmeTrack, HOT3D Aria, OakInk2 and held-out ARCTIC; none qualifies on H2O or held-out HOT3D Aria, too few on Ego-Exo4D, and EgoDex's have no stored frames. Side view across the camera ray, ground truth light grey (UmeTrack: black skeleton), titles giving root error and PA-MPJPE in mm (a hand too far off to fit is left out of its panel), and a 100\,mm black bar; hard cases are in Figure~\ref{fig:qual-fail}.}
\label{fig:qual-bench}
\end{figure}

\begin{figure}[!htb]
\centering
\includegraphics{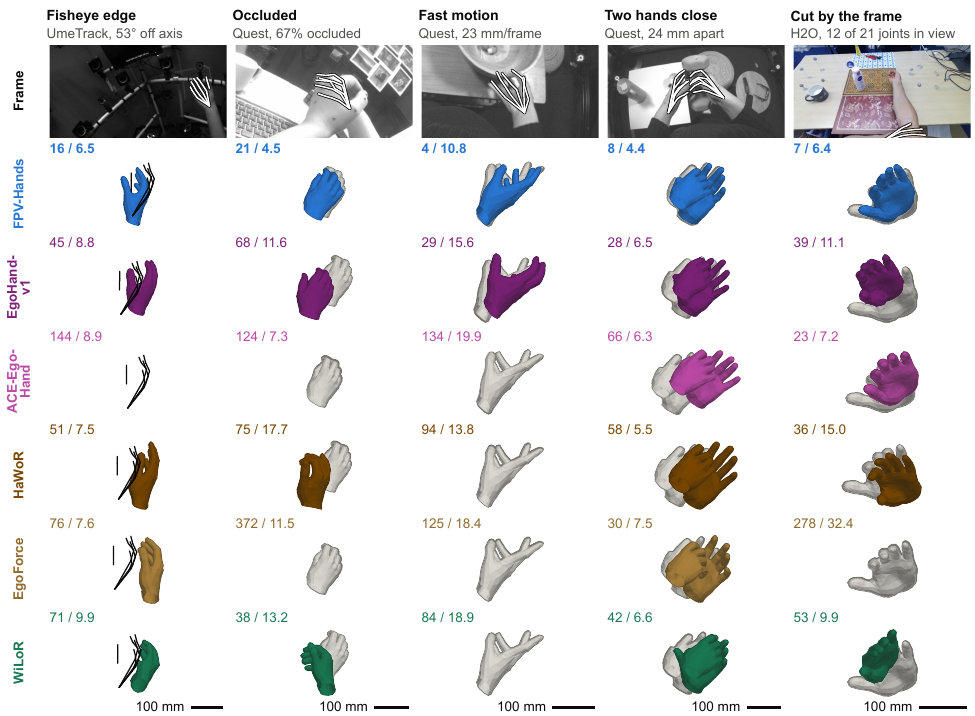}
\caption{\textbf{Selected cases where \fpvh{} has lower error than every method shown, one per challenge.} Numbers: root error / PA-MPJPE (mm) in this frame, in a side view across the camera ray with the ground truth light grey (UmeTrack: black skeleton); a hand too far off to fit is left out of its panel.}
\label{fig:qual-challenge}
\end{figure}

\begin{figure}[!htb]
\centering
\includegraphics{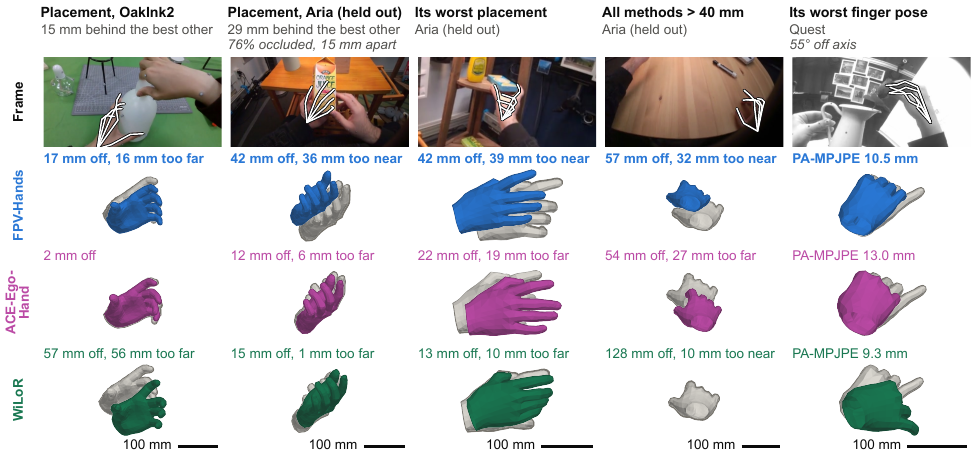}
\caption{\textbf{Hard cases for \fpvh{}}, chosen by a fixed rule (Appendix~\ref{app:gallery}). Each panel gives the root error and how far the hand is too far or too near, in mm (last column: PA-MPJPE), in a side view across the camera ray with the ground truth light grey; a hand too far off to fit is left out of its panel; black bar: 100\,mm.}
\label{fig:qual-fail}
\end{figure}

\paragraph{Qualitative examples.} Figure~\ref{fig:qual-bench} shows frames where \fpvh{} places the hand clearly better than every method shown. Such hands make up under 0.5\% of hands on every benchmark and are not typical. In these cases \fpvh{} gains mostly in where the hand is placed and less in finger pose (Appendix~\ref{app:gallery}). ACE-Ego-Hand's miss in the HOT3D Quest and UmeTrack panels matches its depth offset on the fisheye headsets over whole recordings (Appendix Table~\ref{tab:camera}). Appendix Figures~\ref{fig:qual-challenge} and~\ref{fig:qual-fail} add one case per challenge and hard cases chosen by a fixed rule.

\begin{figure}[t]
\centering
\includegraphics{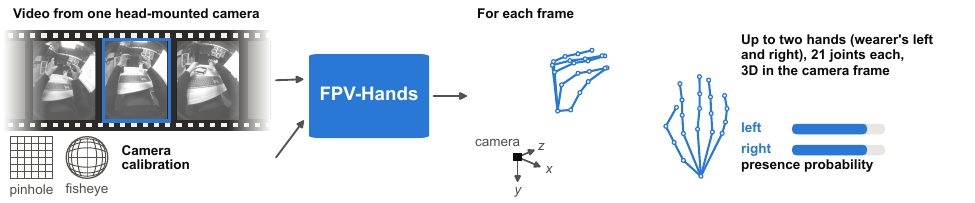}
\caption{\textbf{What \fpvh{} reads and writes,} on the middle frame of the median HOT3D Quest clip.}
\label{fig:io}
\end{figure}

\paragraph{Placement clips.} Figure~\ref{fig:hero} and the supplement's placement-clip figures draw on the recordings at the 25th, 50th and 75th percentiles of \fpvh{}'s root error on each benchmark, chosen by rule before viewing. Each hand is drawn as a MANO mesh that reproduces its scored joints to a median of at most 1\,mm (the mesh check); UmeTrack's ground truth is a black skeleton. Figures~\ref{fig:hero} and~\ref{fig:io} show the middle frame of the median HOT3D Quest clip, the first fisheye validation benchmark on which \fpvh{} is outright first and every drawn hand passes the mesh check; this rule was written after viewing prototypes.

\paragraph{Best cases.} A hand qualifies if all six methods shown report it and \fpvh{} is lower by more than 0.5\,mm in root error, camera-space MPJPE and PA-MPJPE than each. Figure~\ref{fig:qual-bench} searches all nine benchmarks and adds a clear-win rule against the best other method (root error at most half and 20\,mm lower, camera-space MPJPE at most 0.6 times and 15\,mm lower, PA-MPJPE 1.5\,mm or 20\% lower; set after counting qualifying hands). Its case is the 90th-percentile margin among qualifying hands with \fpvh{} root error at most 20\,mm, on each benchmark with at least five such hands and stored frames. This minimum was lowered from ten to five after counting, which admits the OakInk2 and ARCTIC cases (nine qualifying hands each). In the five cases the root of \fpvh{} is 6.8 to 15.7\,mm from the true one and that of every other method at least 37.9\,mm, while its PA-MPJPE is only 1.1 to 3.5\,mm below the best other method. Over whole recordings these cases are not typical. On three of the five recordings another method has the lower mean PA-MPJPE, on the ARCTIC recording another method has the lower mean root error, and over whole benchmarks ACE-Ego-Hand has the lower camera-space MPJPE on OakInk2 and ARCTIC (Appendix Table~\ref{tab:camera-all}). Figure~\ref{fig:qual-challenge} uses the base rule on the pooled validation benchmarks, taking the median of the top 10\% of margins per challenge: fisheye edge, half or more of the joints occluded, fast motion, two hands within 30\,mm, and a hand cut by the frame.

\paragraph{Failure cases.} Figure~\ref{fig:qual-fail} uses a rule fixed before any frame was rendered (amended once, before viewing): the medians of the top quartile of \fpvh{}'s root-error deficit against the better of ACE-Ego-Hand and WiLoR on OakInk2 and the held-out HOT3D Aria participant, of its worst decile of root error and of PA-MPJPE (UmeTrack excluded), and of frames where all three methods miss by more than 40\,mm.

\FloatBarrier
\section{Rectified fisheye input: an upper bound for ACE-Ego-Hand}
\label{app:camera}\label{app:acefov}

\paragraph{Upper bound.} Counting ACE-Ego-Hand as correct on every hand outside the rectified view gives an upper bound on what rectification costs it. Under MINT's filter, the bound reduces the \clr{} lead of \fpvh{} on HOT3D Quest from \afMeasSQuestAbs{} to \afUbSQuestAbs{} percentage points, on UmeTrack from \afMeasSUmeAbs{} to \afUbSUmeAbs{}, and over the five validation benchmarks from \afMeasSFiveAbs{} to \afUbSFiveAbs{}. On HOT3D Aria a lead of \afMeasSAriaAbs{} points becomes a deficit of \afUbSAriaAbs{}, which is level under the paired test. The bound does not cover a focal-length or pixel-scale mismatch inside the image.

\paragraph{Other inputs for ACE-Ego-Hand.} A larger rectified image with the same focal length, and so a wider view, lowers the \clr{} of ACE-Ego-Hand in all \afNArms{} paired runs, by \afDropQUMin{} to \afDropAriaMax{} percentage points (supplement). An input closer to its probable HOT3D training view (480$\times$480, 97\textdegree{} field of view) was expected, under a rule fixed in advance, to bring its wrist depth ratio within 1.10; measured on the hands of a rerun of our standard rectified input, the ratio instead rose, to \mfQariaDepth{} on HOT3D Quest and \mfUariaDepth{} on UmeTrack (from \mfQctlDepth{} and \mfUctlDepth{}), so this input did not reduce the offset. The rerun's control ratios differ slightly from the 1.31 and 1.27 of Table~\ref{tab:camera}, which are measured on a different set of hands.

\end{document}

%% file: generated/facts.tex
\newcommand{\adEgoEgoHe}{77.5}
\newcommand{\adEgoEgoMint}{83.7}

\newcommand{\adEgoN}{329{,}919}
\newcommand{\adEgoOursHe}{94.7}
\newcommand{\adEgoOursMint}{93.7}

\newcommand{\afDropAriaMax}{21.6}

\newcommand{\afDropQUMin}{16.4}

\newcommand{\afMeasSAriaAbs}{8.3}

\newcommand{\afMeasSFiveAbs}{23.2}

\newcommand{\afMeasSQuestAbs}{53.4}

\newcommand{\afMeasSUmeAbs}{31.9}

\newcommand{\afNArms}{5}

\newcommand{\afOutShareMax}{28}
\newcommand{\afOutShareMin}{12}

\newcommand{\afUbSAriaAbs}{2.1}

\newcommand{\afUbSFiveAbs}{15.7}

\newcommand{\afUbSQuestAbs}{37.5}

\newcommand{\afUbSUmeAbs}{24.6}

\newcommand{\cbHands}{735{,}000}

\newcommand{\cbMedMax}{3.24}
\newcommand{\cbMedMin}{2.88}
\newcommand{\cbPLargest}{4.74}

\newcommand{\evAceHeavy}{0.3}
\newcommand{\evAceLight}{4.8}
\newcommand{\evAceRaw}{9.4}

\newcommand{\evOurs}{3.1}

\newcommand{\fcClips}{13}
\newcommand{\fcFrames}{379}
\newcommand{\fcHi}{14.1}
\newcommand{\fcLo}{2.9}

\newcommand{\filtCostMax}{4.0}

\newcommand{\itwMinutes}{46}
\newcommand{\itwSites}{5}

\newcommand{\jumpCm}{5}

\newcommand{\mAceHoInput}{672$\times$480}

\newcommand{\mUmetrackJoints}{14}

\newcommand{\ntMinorMax}{2.0}
\newcommand{\ntMintFAce}{65.1}

\newcommand{\ntMintFEgohandv}{74.9}

\newcommand{\ntMintFOurs}{88.3}

\newcommand{\ntUcMint}{22.1}
\newcommand{\ntUcOurs}{89.0}

\newcommand{\restMoveOurs}{0.3\%}

\newcommand{\skLeadMinPos}{3.2}

\newcommand{\skLeadPosN}{9}

\newcommand{\svMaxGap}{1.7}

\newcommand{\txFalseHandOurs}{6.1}

%% file: generated/facts_v3.tex
\newcommand{\hrNScored}{eight}
\newcommand{\hrWorseNames}{EgoForce}

\newcommand{\mfShareMin}{42.2}
\newcommand{\mfShareMax}{91.7}
\newcommand{\mfShareMinName}{EgoForce}

\newcommand{\mxLowOursMint}{83.1}
\newcommand{\mxLowNextMint}{65.2}

\newcommand{\rpAceSfPub}{15.26}
\newcommand{\rpAceSfOurs}{15.76}

%% file: generated/facts_v33.tex
\newcommand{\mfQctlDepth}{1.33}
\newcommand{\mfQariaDepth}{1.42}

\newcommand{\mfUctlDepth}{1.24}
\newcommand{\mfUariaDepth}{1.34}

%% file: generated/facts_v36.tex
\newcommand{\siteAceLevelN}{two}
\newcommand{\siteAceLevelNames}{panel assembly and metalwork}
\newcommand{\siteAceLowerN}{three}

\newcommand{\ssOursAfterB}{3.9}
\newcommand{\ssOursBeforeB}{9.6}
\newcommand{\ssRecN}{ten}

%% file: generated/facts_v5.tex
\newcommand{\acOursDev}{0.03}

\newcommand{\jtOurs}{80}

\newcommand{\jtAce}{129}

\newcommand{\jtAllJointOurs}{85}
\newcommand{\jtAllJointAce}{143}
\newcommand{\fcThresh}{0.859}

%% file: generated/facts_v5_auc.tex
\newcommand{\aucOurs}{74.8}
\newcommand{\aucEgohandv}{60.3}
\newcommand{\aucAce}{58.5}
\newcommand{\aucHawor}{49.5}
\newcommand{\aucEgoforce}{34.9}
\newcommand{\aucWilor}{41.5}
\newcommand{\aucHamer}{43.2}
\newcommand{\aucHamba}{43.0}
\newcommand{\aucMin}{34.9}
\newcommand{\aucMinName}{EgoForce}

%% file: generated/facts_v79_fourway.tex
\newcommand{\fwSelected}{600}
\newcommand{\fwDelivered}{594}
\newcommand{\fwViews}{590}
\newcommand{\fwHours}{9.76}
\newcommand{\fwSources}{seven}
\newcommand{\fwPxOurs}{17.1}
\newcommand{\fwMmOurs}{13.9}
\newcommand{\fwPxMin}{70.6}
\newcommand{\fwPxMax}{182}
\newcommand{\fwMmMin}{76.6}
\newcommand{\fwMmMax}{145}
\newcommand{\fwPxClipOurs}{12.0}
\newcommand{\fwMmClipOurs}{9.81}
\newcommand{\fwPresOurs}{0.70}
\newcommand{\fwPresAce}{0.94}
\newcommand{\fwSwOurs}{0.007}
\newcommand{\fwSwAce}{0.003}
\newcommand{\fwFlOurs}{31}
\newcommand{\fwFlAce}{30}

%% file: generated/facts_v83.tex
\newcommand{\ahRaEight}{10.63}
\newcommand{\ahRaSix}{8.79}

\newcommand{\aqClr}{34.7}
\newcommand{\aqClrOld}{29.8}

\newcommand{\aqRa}{21.85}
\newcommand{\aqRaOld}{23.5}

\newcommand{\fxCamNA}{11.9}
\newcommand{\fxCamNQ}{14.5}
\newcommand{\fxCamNU}{26.8}
\newcommand{\fxCamRA}{25.3}
\newcommand{\fxCamRQ}{19.8}
\newcommand{\fxCamRU}{28.7}
\newcommand{\fxInLossA}{0.7}
\newcommand{\fxInLossQ}{1.8}
\newcommand{\fxInLossU}{5.0}

\newcommand{\fxKeptA}{71}
\newcommand{\fxKeptQ}{79}
\newcommand{\fxKeptU}{87}

\newcommand{\fxRaNA}{10.09}
\newcommand{\fxRaNQ}{11.07}
\newcommand{\fxRaNU}{13.36}
\newcommand{\fxRaRA}{10.83}
\newcommand{\fxRaRQ}{11.86}
\newcommand{\fxRaRU}{13.28}
\newcommand{\fxRetA}{8.9}
\newcommand{\fxRetQ}{10.8}
\newcommand{\fxRetU}{8.4}

\newcommand{\hdInvClips}{72}
\newcommand{\hdInvTime}{11.4}
\newcommand{\hdScored}{590}

\newcommand{\rfFixRaisesHamerW}{four}

\newcommand{\thFhHHi}{3.7}
\newcommand{\thFhHLo}{0.5}

\newcommand{\thGainMax}{0.7}

\newcommand{\vdAceArctic}{+0.64 [0.23, 1.05]}
\newcommand{\vdAceHtwoO}{+0.67 [0.45, 0.87]}

\newcommand{\vdPaHiddenList}{ARCTIC (held out) against WiLoR, +0.21 [0.04, 0.38]}

\newcommand{\wvRotNW}{five}

%% file: generated/facts_v11_contam.tex
\newcommand{\ctOursTot}{8.4}

\newcommand{\ctEgoTot}{15.2}

\newcommand{\ctMaxTot}{57.9}

%% file: generated/tablestyle.tex
\newcommand{\tabwide}{\scriptsize\setlength{\tabcolsep}{3pt}}   
\newcommand{\tabnat}{\scriptsize}   
\newcommand{\tabwider}{\scriptsize\setlength{\tabcolsep}{3pt}}   
\newcommand{\tabnote}[1]{\par\vspace{2pt}\noindent\begin{minipage}{\linewidth}\scriptsize #1\end{minipage}\par}

%% file: sections/metrics_v68.tex
\newcommand{\eqCam}[1][]{\[\text{Camera-space MPJPE} = \tfrac{1}{|\mathcal{H}|}\textstyle\sum_{h}\tfrac{1}{|\mathcal{J}|}\sum_{j} \lVert \hat{\mathbf{J}}_{h,j} - \mathbf{J}_{h,j} \rVert#1\]}
\newcommand{\eqRA}[1][]{\[\text{RA-MPJPE} = \tfrac{1}{|\mathcal{H}|}\textstyle\sum_{h} e_h, \qquad e_h = \tfrac{1}{|\mathcal{J}|}\sum_{j} \lVert \hat{\mathbf{P}}_{h,j} - \mathbf{P}_{h,j} \rVert#1\]}
\newcommand{\eqPA}[1][]{\[\text{PA-MPJPE} = \tfrac{1}{|\mathcal{H}|}\textstyle\sum_{h}\tfrac{1}{|\mathcal{J}|}\sum_{j} \lVert s_h\mathbf{R}_h\hat{\mathbf{P}}_{h,j} + \mathbf{t}_h - \mathbf{P}_{h,j} \rVert#1\]}
\newcommand{\eqAccel}[1][]{\[\tfrac{1}{|\mathcal{T}|}\textstyle\sum_{(h,t)\in\mathcal{T}} \tfrac{1}{|\mathcal{J}|}\sum_{j} \lVert \Delta^2\hat{\mathbf{P}}_{h,j}(t) - \Delta^2\mathbf{P}_{h,j}(t) \rVert, \qquad \Delta^2\mathbf{X}(t) = \big(\mathbf{X}(t+s) - 2\mathbf{X}(t) + \mathbf{X}(t-s)\big)/s^2#1\]}

\newcommand{\eqCLR}[1][]{\[\text{\clr{}}(\tau) = \tfrac{1}{|\mathcal{A}|}\textstyle\sum_{h\in\mathcal{A}} k_h\,\ell_h\,\mathbf{1}[e_h \le \tau]\,(1-q_h)(1-x_h), \qquad \overline{\text{\clr{}}} = \tfrac{1}{35\,\text{mm}}\textstyle\int_{5\,\text{mm}}^{40\,\text{mm}} \text{\clr{}}(\tau)\,d\tau#1\]}

\newcommand{\eqJitter}[1][]{\[\text{Wrist jitter} = f^3\, \operatorname{mean}_{(h,t)\in\mathcal{Q}} \lVert \mathbf{w}_{h}(t{+}3) - 3\mathbf{w}_{h}(t{+}2) + 3\mathbf{w}_{h}(t{+}1) - \mathbf{w}_{h}(t) \rVert#1\]}
\newcommand{\eqJumps}[1][]{\[\text{Jumps per minute} = \#\{(h,t)\in\mathcal{S} : \lVert \mathbf{w}_{h}(t{+}1) - \mathbf{w}_{h}(t) \rVert > \jumpCm\,\text{cm}\}#1\]}
\newcommand{\eqStill}[1][]{\[\text{Near-still share} = \tfrac{1}{|\mathcal{S}|}\,\#\{(h,t)\in\mathcal{S} : \lVert \hat{\mathbf{J}}_{h,r}(t{+}1) - \hat{\mathbf{J}}_{h,r}(t) \rVert < 1\,\text{mm}\}#1\]}

\newcommand{\eqDepthRatio}[1][]{\[\text{depth ratio} = \operatorname{median}_{h\in\mathcal{H}}\, \hat{z}_{h,r} / z_{h,r}#1\]}


%% file: sections/v11_method.tex
\section{Method}
\label{sec:method}

\fpvh{} reads a clip of video from one head-mounted camera, pinhole or fisheye, together with that camera's calibration. For every frame it outputs at most two hands, the wearer's left and right, each with 21 3D joints in the camera frame and a probability that the hand is present (Figure~\ref{fig:arch}; an example clip is in Appendix Figure~\ref{fig:io}). It is built from four ideas, each aimed at a property of egocentric video:
\begin{itemize}
\setlength\itemsep{0pt}
\item \emph{Features from a video world model.} A model trained to generate video has learned how hands move, how objects hide them and how they leave and re-enter the view. We read its features instead of learning them from scratch (Section~\ref{sec:m-features}).
\item \emph{Lens awareness.} Every image token is told the direction in which it looks, computed from the camera's own lens model, so a fisheye frame is used as recorded instead of being rectified to a pinhole image (Section~\ref{sec:m-features}).
\item \emph{Presence in three states.} Each hand is predicted as \emph{visible}, \emph{occluded} (in the frame but hidden, for example by a held object or the other hand) or \emph{out of frame}, so a hidden hand that is still moving is not confused with a hand that has left the view (Section~\ref{sec:m-presence}).
\item \emph{Placement and motion.} The network predicts the hand's pose relative to its wrist; the wrist's position in the camera frame is then found by solving a small linear system along the lens rays of the predicted joints (Section~\ref{sec:m-place}). Training compares the estimated hand velocity and acceleration with ground truth, so the output is smooth without a filter (Section~\ref{sec:m-loss}).
\end{itemize}

\begin{figure*}[t]
\centering
\includegraphics{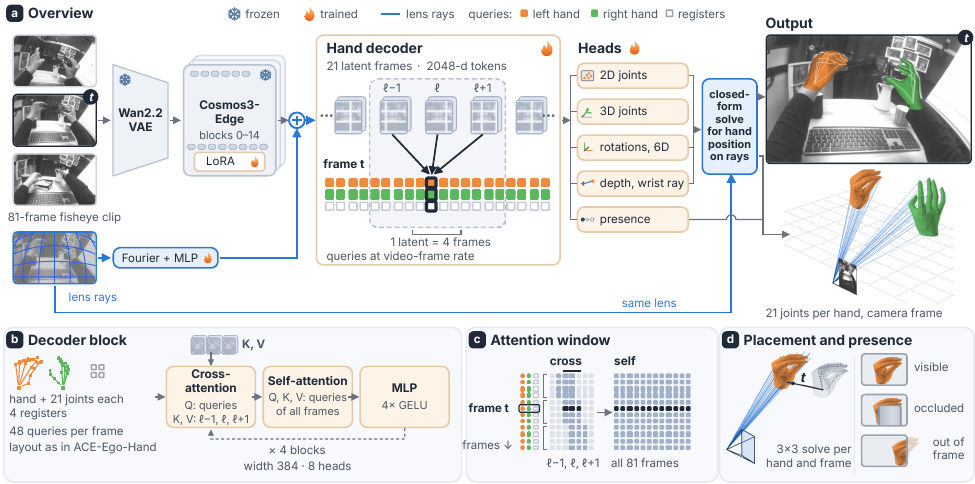}
\caption{\textbf{Architecture.} (a) A frozen video model (Wan2.2 VAE and Cosmos3-Edge, adapted with LoRA) turns an 81-frame clip into image tokens, and the lens ray of every pixel is encoded and added to them. A hand decoder reads these tokens with learned queries, one set per video frame; its heads predict the joints, rotations, depth and presence, and a closed-form solve along the lens rays finds each hand's position. (b) One of the four decoder blocks. (c) Which tokens each query reads: cross-attention to the three nearest latent frames, then self-attention over the whole clip. (d) Placement moves the wrist-relative hand onto the rays of its joints; each hand is visible, occluded or out of frame. Frames: the median HOT3D Quest clip, with \fpvh{}'s output.}
\label{fig:arch}
\end{figure*}

\subsection{Lens-aware video features}
\label{sec:m-features}
\paragraph{A video world model as feature extractor.} Video world models learn to generate realistic video, so they must capture, at least implicitly, where hands are, what pose they are in and how they move from frame to frame. A hand tracker needs the same information, and in egocentric video it needs it most where a single frame is ambiguous: when a hand is hidden, blurred or about to leave the view. We therefore reuse the features of Cosmos3-Edge~\cite{nvidia2026cosmos3edge,nvidia2025cosmos} and train only a light adapter with the patch embedding, a decoder and output heads to turn them into hand predictions. The generator is used as an encoder, not as a sampler: one forward pass at a clean latent, with no noise and no sampling steps, gives spatiotemporal features for the whole clip. Reading a frozen video generation model this way, through a LoRA~\cite{hu2022lora} adapter, follows ACE-Ego-Hand~\cite{liu2026ace}, which reads Wan2.2-Fun-5B; Section~\ref{sec:recipe} compares the two backbones under the same recipe.

In detail, a clip of 81 frames is encoded by the frozen Wan2.2 VAE~\cite{wan2025wan} (48 channels, $16\times$ spatial and $4\times$ temporal compression) and passed through the first 15 blocks of the generation tower of Cosmos3-Edge, after a fixed text prompt (``A first-person video of a person's hands.''). We take the 2048-dimensional tokens of the last of these blocks, one per $32\times32$ pixels per latent frame. Each block of the generation tower first mixes information between tokens with attention, which projects every token to a query, a key and a value (Q, K, V) and adds the attended result back through an output projection, and then processes each token separately with an MLP that projects it up to a wider dimension, applies a nonlinearity and projects it back down. LoRA leaves these weight matrices frozen and adds to each a trainable low-rank correction, here of rank 64; it adapts the six projections of the generation pathway (Q, K, V and output of the attention, and the up and down projections of the MLP). The patch embedding is also trained; the base weights, the VAE and the text pathway stay frozen. The adapter, decoder and heads are trained from random initialisation.

\paragraph{Lens rays.} To place hands in 3D, the network needs to know two things about each token: where it sits in the image and where it looks in the world. The first is not enough on its own, because the same pixel corresponds to different viewing directions on different cameras, most of all between pinhole and fisheye lenses. A common solution is to rectify every frame to a pinhole view, but a pinhole image cannot hold the wide field of a fisheye lens: it either stretches the periphery or crops it, and the periphery is where hands often are as the wearer works. On the three fisheye benchmarks we use, \afOutShareMin\% to \afOutShareMax\% of annotated hands have the wrist outside the pinhole image of the same focal length (Section~\ref{sec:measure}). We instead keep each frame in its native geometry and give the network the viewing direction of every token.

Every token receives two embeddings. A learned spatial embedding marks its position in the image. A ray embedding gives its viewing direction: we unproject the token centre through the camera's lens model to a unit ray, encode the ray's azimuth and elevation with sines and cosines at eight frequencies, as in positional encodings~\cite{vaswani2017attention}, and map the result to the token dimension with a two-layer MLP whose last layer starts at zero, so training begins from the backbone's unmodified features. We support four lens models: pinhole; OpenCV's rational model; Kannala--Brandt~\cite{kannala2006generic}; and Fisheye624, the lens model of the Aria and Quest headsets used by HOT3D~\cite{banerjee2025hot3d}, a fisheye model with six radial and two tangential distortion coefficients and four thin-prism coefficients. Tokens whose pixel has no valid inverse under the lens, such as the black corners of a fisheye image, receive no ray: these pixels are black not because the scene is dark but because, under the lens model, no light from the scene reaches them. The decoder therefore knows where each token looks in 3D on every calibrated camera, and the full fisheye image, periphery included, reaches the network.

\subsection{Hand decoder}
\label{sec:m-decoder}
The backbone describes image patches, whereas we need predictions for hands and joints. The decoder makes this conversion with learned queries, each assigned to one thing to predict. Output heads then read the queries to recover each hand's pose and its position relative to the camera.

\paragraph{Queries.} Every video frame has 48 queries. For each of the wearer's left and right hands, a hand query predicts properties of the whole hand, such as the wrist's position, and 21 joint queries predict one joint each. Each query always predicts the same thing: one query, for example, predicts the left wrist in every frame of every clip, so during training its output is compared directly with the ground-truth left wrist. Four register queries have no target of their own and give the model extra capacity to share information.

\paragraph{Attention.} Four transformer blocks (width 384, eight heads) alternate two kinds of attention. In cross-attention, the queries of a frame gather visual evidence from the image tokens of its own latent frame and the two neighbouring ones. In self-attention, all queries of all frames exchange information, with rotary position embeddings~\cite{su2024roformer} on the frame index. Information flows both forward and backward in time, so a hidden hand can be inferred from frames where it is visible. The query layout and this alternation follow ACE-Ego-Hand. We differ in temporal resolution: ACE-Ego-Hand keeps one set of queries per latent frame, which spans four video frames, whereas we keep one set per video frame, so each frame has its own estimate, with no interpolation from the latent rate. The same 48 queries per frame take part in both kinds of attention; what changes is what they read:
\begin{center}
\small
\begin{tabular}{@{}lll@{}}
\toprule
 & Q (what asks) & K, V (what is read) \\
\midrule
Cross-attention & the 48 queries of one frame & image tokens of latent frames $\ell-1$, $\ell$, $\ell+1$ \\
Self-attention & all $48 \times 81 = 3{,}888$ queries of the clip & the same 3{,}888 queries \\
\bottomrule
\end{tabular}
\end{center}

\paragraph{Heads.} The 2D joints are found in two steps. A coarse position comes from a soft-argmax of each joint query over the tokens of its frame, a probability-weighted average of token positions; one token covers $32\times32$ pixels, too coarse for a fingertip. An MLP then predicts a continuous correction from the joint query and the $3\times3$ patch of VAE latents around the coarse point, the local neighbourhood that shows where within the token the joint lies; the correction is bounded to one token cell. The 3D joints relative to the wrist come directly from the joint queries. A small transformer over 16 bone queries outputs the global and 15 finger rotations, which pose a MANO hand~\cite{romero2017mano}. Each rotation is predicted in the 6D representation~\cite{zhou2019rotation}: two 3-vectors, orthonormalised by Gram--Schmidt into the first two columns of the rotation matrix, whose third column is their cross product. Unlike axis-angle or quaternions, this representation is continuous, which makes it easier to regress. The hand query also gives the wrist's viewing ray and the hand's depth, predicted as a log-depth scaled by the camera's focal length so that it transfers across cameras. A visibility logit per joint weights the placement below. The decoder and heads have 17.2M parameters; every setting is in Appendix Table~\ref{tab:config}.

\subsection{Presence in three states}
\label{sec:m-presence}
Egocentric labels need to know not only where a hand is but whether it is there. A hand can be visible; occluded, that is in the frame but hidden by an object or the other hand; or out of the frame. These call for different actions downstream: an occluded hand still moves and should be tracked, while a hand out of the frame should produce no label. \fpvh{} predicts a distribution $p$ over these three states for each hand and frame.

Datasets do not all know the state exactly. Some datasets label occlusion per joint: for ARCTIC~\cite{fan2023arctic} and H2O~\cite{kwon2021h2o} we cast a ray from the camera to each in-image joint and test it against the object meshes, and our HOT3D~\cite{banerjee2025hot3d} labels carry the same per-joint flag. A hand with more than half of its in-image joints hidden is labelled occluded, and otherwise visible. Others, such as SHOW3D~\cite{show3d2026}, Ego-Exo4D~\cite{grauman2024egoexo4d} and FreiHAND~\cite{zimmermann2019freihand}, locate the hand but do not say whether it is hidden, so they only know that it is visible \emph{or} occluded. Separately, on any source, a hand covered by a pasted synthetic occluder (Section~\ref{sec:train}) is a known occlusion. A hand with no joint in the image is out of frame on every source. We therefore train on the set $S$ of states a label admits, with the loss $-\log \sum_{s\in S} p(s)$: a label that names one state supervises it fully, and a label that only knows ``visible or occluded'' teaches presence without forcing a guess about occlusion. At inference the presence probability is $p(\text{visible}) + p(\text{occluded})$.

\subsection{Placement along lens rays}
\label{sec:m-place}
The decoder gives the hand's pose, but not yet its final position. The guiding idea of placement is to trust each source of information where it is reliable. When joints are visible, their 2D positions determine where the hand is sideways. They say little about its distance, so depth comes from the decoder's prediction. When no joint is visible, the sideways position also falls back to the decoder's own estimate of the wrist, which it is trained to make from the frames before and after, where the video model's features carry the hand's motion.

Let $\mathbf{J}_i$ be the 3D position of joint $i$ relative to the wrist, taken from the posed MANO hand. Its axes are aligned with the camera, but its origin is the wrist. We look for the translation $\mathbf{t}$, the position of the wrist in the camera frame. Adding $\mathbf{t}$ to every joint moves the whole hand into place without changing its pose, so joint $i$ ends up at $\mathbf{t} + \mathbf{J}_i$.

\paragraph{Lining up with the image.} Seen from the camera, each placed joint should appear at its predicted 2D position. This holds exactly when the joint lies on the ray that starts at the camera and passes through that 2D position. We compute the ray's direction, a unit vector $\mathbf{b}_i$, from the lens model, and measure how far the placed joint is from the ray by
\begin{equation}
e_i(\mathbf{t}) = \bigl\lVert (\mathbf{I} - \mathbf{b}_i\mathbf{b}_i^{\top})(\mathbf{t} + \mathbf{J}_i) \bigr\rVert .
\label{eq:ray}
\end{equation}
Here $\mathbf{b}_i\mathbf{b}_i^{\top}$ projects the joint onto its ray, so $\mathbf{I} - \mathbf{b}_i\mathbf{b}_i^{\top}$ keeps only the perpendicular part. The distance is zero when the joint lies on its ray, however far along it.

\paragraph{Fixing the depth.} A single ray therefore says nothing about distance. All joints together do constrain depth, because the hand's size must match the spread of its rays, but only weakly: at typical distances the rays are nearly parallel, so moving the hand away from the camera changes the distances of Equation~\ref{eq:ray} only slightly. This constraint also relies on the predicted hand size, so an error in size becomes an error in depth. The decoder can draw on more evidence: it sees image context such as the forearm and nearby objects, it combines information across the clip, and it is trained with ground-truth depth. We therefore keep the wrist depth $t_z$, measured along the camera's forward axis, close to the predicted depth $d$.

\paragraph{Handling hidden hands.} When no joint is visible, there are no reliable rays, and depth alone leaves the sideways position undetermined. We therefore add a weak pull toward the decoder's own estimate of the wrist position, $\mathbf{t}_0 = d\,\mathbf{r}/r_z$, the point at depth $d$ on the predicted wrist ray $\mathbf{r}$. Here $\mathbf{r}$ is predicted directly as a 3D direction by the hand query, not computed from any visible joint, while $d$ fixes the depth of the point on that ray; together they fix a 3D wrist position even when the hand is fully hidden.

\paragraph{Combined objective.} The translation minimizes
\begin{equation}
\textstyle\sum_i w_i\, e_i(\mathbf{t})^2 + \lambda\,(t_z - d)^2 + \mu\,\lVert \mathbf{t} - \mathbf{t}_0 \rVert^2 ,
\label{eq:place}
\end{equation}
where $w_i$ is the predicted visibility of joint $i$, set to zero outside the image and where the lens has no inverse. The first term is the evidence from the image; the other two act as a prior on the wrist position. The weights follow from how well each term constrains the hand. Let $W = \max(\sum_i w_i, 1)$, where the sum over the 21 joints is about the number of visible joints. We set $\lambda = 10W$, large enough for the predicted depth to determine $t_z$, and $\mu = 10^{-3}W$, small enough to leave visible hands on their rays while still giving a unique solution when no joint is visible. The ray term grows with the number of visible joints, so scaling both weights by $W$ keeps the balance between the terms the same, and the lower bound of 1 keeps the prior active when no joint is visible.

\paragraph{Solution.} Equation~\ref{eq:place} is quadratic in $\mathbf{t}$, so its exact minimum comes from solving one linear system of three equations per hand and frame, with no iterations. Minimizing pixel reprojection error instead would generally need iterative optimisation, because projection is nonlinear. The camera enters only through its rays, so the same solve works for pinhole and fisheye lenses. The final 3D joints are $\mathbf{t} + \mathbf{J}_i$.

\subsection{Losses}
\label{sec:m-loss}
Training supervises each output against the labels a source can provide; a term runs only on clips whose source provides that kind of label, and missing labels are masked, never treated as negatives. The terms fall into four groups (Table~\ref{tab:losses}). \emph{Pose} terms supervise the hand's shape relative to its wrist, which every source labels. \emph{Placement} terms supervise where the hand is: its depth, its viewing ray, its 2D joints and the placed 3D joints, which tie the decoder's outputs to the solve of Section~\ref{sec:m-place}. \emph{Motion} terms compare the estimated velocity and acceleration of the camera-frame joints with those of the ground truth; they are the reason \fpvh{} needs no smoothing filter (Section~\ref{sec:recipe}). \emph{Presence} terms supervise the three states, the per-joint visibility and, through slot exclusivity, discourage the unlabelled hand slot from drawing a second skeleton on its partner's hand.

The motion weight of 15 was set experimentally: it was the largest of the weights tested on one training sequence early in development and lowered jitter the most (Section~\ref{sec:recipe}). Only some sources provide motion labels, so the weight is divided by the share of clips in the training mix that carry them, which keeps the effective weight at 15 whatever the mix. The share changes once, at step 15{,}000, when \emph{hand-free clips} enter the mix: windows of workplace video in which the wearer's hands are not in view, which teach the presence output to report no hand (Section~\ref{sec:train}). They carry no motion labels, so the share falls from 83.02\% to 74.72\% and the weight rises from $15/0.8302 = 18.07$ to $15/0.7472 = 20.07$.

\begin{table}[t]
\centering
\small
\begin{tabular}{@{}lllr@{}}
\toprule
Group & Term & What it compares & Weight \\
\midrule
Pose & Wrist-relative joints & MANO joints relative to the wrist (L1) & 10 \\
 & Direct joints & regressed joints relative to the wrist (L1) & 5 \\
 & Rotations & chordal distance, global and 15 finger rotations & 1 \\
\midrule
Placement & Camera-frame joints & placed joints (L1) & 5 \\
 & Depth, viewing ray & log-depth at the wrist; $1-\cos$ to the true wrist ray & 1, 1 \\
 & 2D joints & refined and coarse 2D, per image diagonal & 1, 0.5 \\
 & Reprojection & placed joints reprojected through the lens & 1 \\
\midrule
Motion & Velocity, acceleration & camera-frame joints against ground truth (L1) & $15/\text{share}$ \\
\midrule
Presence & Presence, visibility & set likelihood (Section~\ref{sec:m-presence}); per-joint BCE & 0.5, 0.25 \\
 & Slot exclusivity & unlabelled slot on its partner's hand & 0.25 \\
\bottomrule
\end{tabular}
\caption{\textbf{Training loss,} by what each group supervises. Motion weight: 15 divided by the share of motion-labelled clips, 18.07 before step 15{,}000 and 20.07 after.}
\label{tab:losses}
\end{table}

\paragraph{Relation to ACE-Ego-Hand.} \fpvh{} shares with ACE-Ego-Hand~\cite{liu2026ace} the reading of a frozen video generation model at a clean latent through LoRA, the frozen Wan2.2 VAE, and the layout of the decoder's hand, joint and register queries. It differs in the generation model (Cosmos3-Edge), in the lens rays and native fisheye input, in per-frame queries, in the three presence states, in the placement along lens rays, in supervising velocity and acceleration against ground truth, and in the training data and canonical hand size of Section~\ref{sec:train}. No weights of ACE-Ego-Hand are used.

%% file: sections/v11_training.tex
\section{Training and inference}
\label{sec:train}

\paragraph{Data.} No single dataset covers egocentric hands well: headset recordings have the right viewpoint and lenses but few subjects, multi-view captures have accurate 3D but fixed cameras, and image datasets add hand shapes and appearance but no motion. \fpvh{} therefore trains on twelve annotated sources and on hand-free clips from real work (Appendix Table~\ref{tab:mix}). Most of the mix is egocentric headset video, from SHOW3D~\cite{show3d2026}, both HOT3D headsets~\cite{banerjee2025hot3d}, OakInk2~\cite{zhan2024oakink2}, H2O~\cite{kwon2021h2o} and Ego-Exo4D~\cite{grauman2024egoexo4d}; multi-view captures (SHOW3D's rig views, DexYCB~\cite{chao2021dexycb}, HO-Cap~\cite{wang2024hocap}, ARCTIC~\cite{fan2023arctic}) and image or rendered datasets (FreiHAND~\cite{zimmermann2019freihand}, Re:InterHand~\cite{moon2023reinterhand}) add views, grasps and hand shapes. A source contributes only the labels it can be trusted for, and the loss terms that need other labels are masked on its clips (Section~\ref{sec:m-loss}). Every participant or split we evaluate on is held out (Section~\ref{sec:measure}).

\paragraph{Canonical hand size.} A single image cannot tell a large hand far away from a small hand nearby, and the sources disagree on hand size, as each fits its own hand model to its own subjects. Trained on these sizes, the network would have to guess a per-source scale to place hands in depth. We remove the ambiguity: the 3D labels of every source are rescaled about the camera centre so that each hand has the same size, the sum of the 20 bone lengths of the mean MANO hand (786.7\,mm). Rescaling about the camera centre leaves every label's projection in the image unchanged and preserves every joint angle, so it changes neither the 2D evidence nor the finger articulation the network learns; only absolute size and depth are shared. In the development experiments (Section~\ref{sec:recipe}) it lowered joint error by 3.4\% and wrist position error on unseen people by 7.5\% on ARCTIC and 31.9\% on HOT3D Aria, and turning it off raised PA-MPJPE, the joint error after aligning and scaling the hand (Section~\ref{sec:measure}), by 0.50 and 0.52\,mm on H2O and HOT3D Aria.

The trade-off is placement. Outputs are at the scale of an average hand, so a hand larger than average is placed slightly too near and its wrist-relative joints come out slightly too short; PA-MPJPE, which rescales the hand, does not count this, but the other joint errors do. The effect is largest on the held-out HOT3D Aria participant, whose hands are about 4\% larger than the canonical size, and where per-source sizes carry information, as on H2O (supplement). All evaluations compare with the unscaled ground truth.

\begin{figure}[t]
\centering
\includegraphics[width=\linewidth]{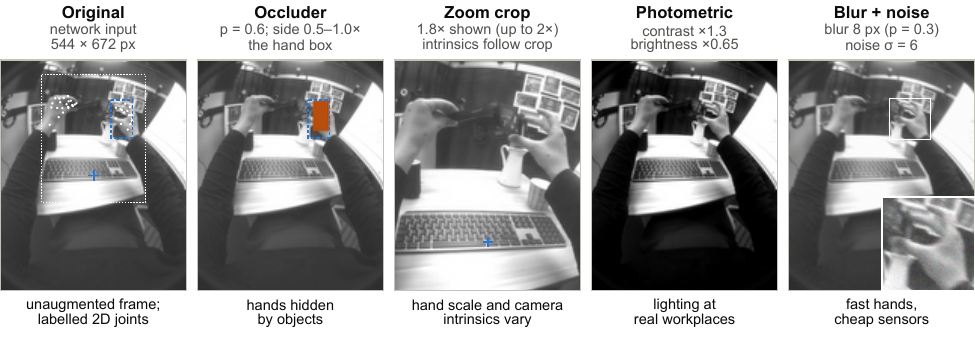}
\caption{\textbf{Augmentations,} each shown alone on one HOT3D Quest frame; in training they are combined. Dashed: the pasted occluder's hand box; dotted: the zoom crop.}
\label{fig:augment}
\end{figure}

\paragraph{Augmentation.} Each augmentation targets one way in which real egocentric video differs from the training captures (Figure~\ref{fig:augment}):
\begin{itemize}
\setlength\itemsep{0pt}
\item \emph{Occlusion.} At work, hands are hidden by tools, parts and the other hand. With probability 0.6 a synthetic occluder of 0.5 to 1.0 times the hand's bounding box is pasted over the hand, and the covered joints count as known occlusions, so the occluded presence state is supervised on every source.
\item \emph{Scale.} Hands appear at many image sizes as the wearer reaches and leans. Clips are zoomed by up to $2\times$, and the camera intrinsics follow the crop, so the lens rays stay correct.
\item \emph{Lighting.} Workplaces are lit unlike capture labs. Saturation, contrast and brightness are jittered (factors 0.6 to 1.4, 0.7 to 1.3 and 0.6 to 1.3).
\item \emph{Blur and sensor noise.} Fast hands blur, and headset cameras are noisy in poor light. Motion blur of 3 to 8 pixels (probability 0.3) and Gaussian noise of up to 6 grey levels are added.
\item \emph{Frames without the wearer's hands.} Annotated datasets nearly always show a hand, so a network trained on them alone rarely learns to report none. From step 15{,}000, three quarters of training (the experiment of Appendix Table~\ref{tab:recipe} added them at two thirds), 10\% of clips are 81-frame windows of workplace video in which frames labelled at one frame per second show no hand of the wearer. They train only the presence output, as out of frame. Seven recordings from one workplace provided such windows (1{,}311 labelled hand-free slot-frames). Added from the start of training they hurt; added late they lowered false hands in a one-seed test (Appendix Table~\ref{tab:recipe}).
\end{itemize}

\begin{figure}[tb]
\centering
\includegraphics[width=\linewidth]{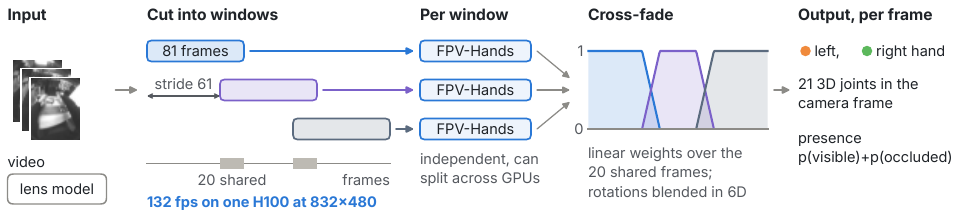}
\caption{\textbf{Inference on a long recording.} Overlapping 81-frame windows (stride 61) run independently; the 20 shared frames are cross-faded, giving per frame the left and right hand's 21 camera-frame joints and presence probability. The 132 frames per second on one H100 at $832\times480$ use two processes on the GPU.}
\label{fig:infer}
\end{figure}

\paragraph{Optimisation.} Training runs 20{,}000 steps from scratch on 8 H100 GPUs, with a batch of 64 clips of 81 frames, using AdamW; learning rates, schedule and clipping are in Appendix Table~\ref{tab:config}. We report the raw weights; an exponential moving average is within 0.006\,mm PA-MPJPE on every scored set. Training took 38 hours of wall clock including four restarts, about 250 H100-hours of step time.

\paragraph{Inference.} A recording of any length is processed in 81-frame windows with a stride of 61 frames (Figure~\ref{fig:infer}). The 20 frames shared by consecutive windows are cross-faded with linear weights, rotations in the 6D representation, so the output has no seams at window boundaries. Windows are independent, so a recording can be split across GPUs. At $832\times480$, \fpvh{} runs at 132 frames per second on one H100 with outputs identical to the reference pipeline, and at 61 on an A100. The H100 figure uses two processes on one GPU.

%% file: generated/tt_tab_v10_datasets_main.tex
\begin{tabular*}{\linewidth}{@{\extracolsep{\fill}}@{}l l l r@{}}
\toprule
Dataset & Camera & Role (measures it enters) & \shortstack{Annotated\\hands} \\
\midrule
HOT3D Quest~\cite{banerjee2025hot3d} & fisheye, monochrome & validation: all benchmark measures & 89{,}595 \\
UmeTrack~\cite{han2022umetrack} & fisheye, monochrome & validation: all benchmark measures & 144{,}472 \\
HOT3D Aria~\cite{banerjee2025hot3d} & fisheye, RGB & validation: all benchmark measures & 51{,}675 \\
H2O~\cite{kwon2021h2o} & pinhole, RGB & validation: all benchmark measures & 29{,}191 \\
OakInk2~\cite{zhan2024oakink2} & pinhole, RGB & validation: all benchmark measures & 90{,}117 \\
HOT3D Aria (held out)~\cite{banerjee2025hot3d} & fisheye, RGB & held out: all benchmark measures & 77{,}428 \\
ARCTIC (held out)~\cite{fan2023arctic} & pinhole, strong distortion, RGB & held out: all benchmark measures & 44{,}868 \\
Ego-Exo4D~\cite{grauman2024egoexo4d} & fisheye, RGB & pose and acceleration error only$^a$ & 7{,}202 \\
EgoDex~\cite{hoque2025egodex} & pinhole, RGB (synthesized) & pose and acceleration error only$^b$ & 224{,}256 \\
\midrule
Industrial, in the wild & head-mounted stereo fisheye & jitter, jumps, filter retention (no ground truth) & -- \\
Presence-annotated frames & head-mounted & false hands only$^c$ & -- \\
\bottomrule
\end{tabular*}

%% file: generated/tt_tab_v10_acc.tex
\begin{tabular*}{\linewidth}{@{\extracolsep{\fill}}@{}lrrrrrrrrr c@{}}
\toprule
\shortstack[l]{RA-MPJPE (mm) $\downarrow$\\Benchmark} & \shortstack{FPV-\\Hands} & \shortstack{EgoHand-\\v1} & \shortstack{ACE-\\Ego-Hand} & HaWoR & \shortstack{Ego\\Force} & MINT & WiLoR & HaMeR & Hamba & \shortstack{\fpvh{}\\rank} \\
\midrule
\multicolumn{11}{@{}l}{\emph{Validation}} \\
HOT3D Quest & \textbf{11.1}\rlap{$^{\circ}$} & 13.5 & 21.8 & 16.4\rlap{$^{\circ}$} & 32.3 & 30.2 & 16.6\rlap{$^{\circ}$} & 18.9 & 19.8 & 1 \\
UmeTrack$^\ddagger$ & \textbf{13.4} & 14.4 & 17.3 & 14.1 & 24.0 & 23.7 & 15.1 & 16.0 & 16.0 & =1 \\
HOT3D Aria & \textbf{10.1}\rlap{$^{\circ}$} & 13.2 & 10.7\rlap{$^{\circ}$} & \textbf{10.1}\rlap{$^{\circ}$} & 20.8\rlap{$^{\circ}$} & 19.0 & 16.3\rlap{$^{\circ}$} & 19.1 & 19.2 & =1 \\
H2O & 9.5\rlap{$^{\circ}$} & 15.7 & \textbf{8.8}\rlap{$^{\circ}$} & 14.9 & 14.3\rlap{$^{\circ}$} & 16.8 & 12.6 & 13.5 & 13.7 & 2 \\
OakInk2 & 8.4\rlap{$^{\circ}$} & 18.0 & \textbf{6.0}\rlap{$^{\circ}$} & 22.8 & 33.3 & 25.2 & 21.0 & 21.9 & 20.4 & 2 \\
\midrule
\multicolumn{11}{@{}l}{\emph{Held-out}} \\
HOT3D Aria (held out) & 12.0\rlap{$^{\circ}$} & 15.7 & \textbf{8.2}\rlap{$^{\circ}$} & 9.8\rlap{$^{\circ}$} & 8.7\rlap{$^{\circ}$} & 18.2 & 12.8\rlap{$^{\circ}$} & 18.2 & 18.7 & =4 \\
ARCTIC (held out) & 14.6\rlap{$^{\circ}$} & 15.6 & \textbf{14.0}\rlap{$^{\circ}$} & 26.8\rlap{$^{\circ}$} & 17.3\rlap{$^{\circ}$} & 26.6 & 16.4\rlap{$^{\circ}$} & 21.2 & 22.2 & =2 \\
\midrule
\multicolumn{11}{@{}l}{\emph{Pose and acceleration error only}} \\
Ego-Exo4D & \textbf{17.5}\rlap{$^{\circ}$} & 22.4 & 24.0 & 26.3 & 30.2 & 27.7 & 25.3 & 22.3 & 22.7 & 1 \\
EgoDex & \textbf{20.6} & 27.4 & 21.7 & 20.7 & 39.4 & -- & 24.2 & 24.1 & 24.7 & =1 \\
\bottomrule
\end{tabular*}

%% file: generated/tt_tab_v10_accel.tex
\begin{tabular*}{\linewidth}{@{\extracolsep{\fill}}@{}l rrrrrrrrr c@{}}
\toprule
\shortstack[l]{Accel.\ error $\downarrow$\\Benchmark} & \shortstack{FPV-\\Hands} & \shortstack{EgoHand-\\v1} & \shortstack{ACE-\\Ego-Hand} & HaWoR & \shortstack{Ego\\Force} & MINT & WiLoR & HaMeR & Hamba & \shortstack{\fpvh{}\\rank} \\
\midrule
\multicolumn{11}{@{}l}{\emph{Validation}} \\
HOT3D Quest & \textbf{1.04} & 2.31 & 1.93 & 2.87 & 19.0 & 3.81 & 6.29 & 7.26 & 7.35 & 1 \\
UmeTrack$^\ddagger$ & \textbf{1.14} & 1.93 & 1.53 & 2.02 & 13.8 & 2.67 & 5.27 & 5.73 & 5.66 & 1 \\
HOT3D Aria & \textbf{0.93} & 1.91 & 1.66 & 1.65 & 9.68 & 3.04 & 7.61 & 6.29 & 6.89 & 1 \\
H2O & \textbf{1.65} & 1.96 & 1.78 & 2.86 & 4.88 & 2.54 & 3.73 & 4.39 & 4.24 & =1 \\
OakInk2 & \textbf{0.72} & 1.81 & 0.88 & 2.17 & 12.3 & 1.85 & 4.73 & 5.45 & 5.33 & 1 \\
\midrule
\multicolumn{11}{@{}l}{\emph{Held-out}} \\
HOT3D Aria (held out) & \textbf{0.98} & 1.75 & 1.67 & 1.54 & 6.14 & 2.95 & 5.35 & 5.26 & 5.85 & 1 \\
ARCTIC (held out) & \textbf{1.54} & 2.72 & 2.17 & 3.01 & 8.34 & 3.22 & 6.19 & 6.69 & 7.16 & 1 \\
\midrule
\multicolumn{11}{@{}l}{\emph{Pose and acceleration error only}} \\
Ego-Exo4D$^a$ & \textbf{2.84}\rlap{$^{\circ}$} & 2.94 & 2.98 & 2.98 & 4.08 & 2.98 & 3.26 & 3.21 & 3.26 & =1 \\
EgoDex & \textbf{1.69} & 2.79 & 1.98 & 3.32 & 16.1 & 2.81 & 6.50 & 6.68 & 6.62 & 1 \\
\bottomrule
\end{tabular*}

%% file: generated/tt_tab_v11_contam.tex
\begin{tabular}{@{}l rrrr rrrr@{}}
\toprule
 & \multicolumn{4}{c}{MINT's filter} & \multicolumn{4}{c}{HumanEgo's filter} \\
\cmidrule(lr){2-5}\cmidrule(l){6-9}
Method & \clr{} $\uparrow$ & Wrong $\downarrow$ & False $\downarrow$ & Total $\downarrow$ & \clr{} $\uparrow$ & Wrong $\downarrow$ & False $\downarrow$ & Total $\downarrow$ \\
\midrule
\textbf{\fpvh{}} & 88.3 & 8.3 & 0.0 & 8.4 & 89.0 & 8.0 & 0.0 & 8.0 \\
EgoHand-v1 & 74.9 & 15.0 & 0.3 & 15.2 & 66.4 & 12.6 & 0.0 & 12.6 \\
ACE-Ego-Hand & 66.2 & 30.4 & 6.7 & 37.1 & 66.9 & 29.9 & 6.8 & 36.8 \\
HaWoR & 57.8 & 30.2 & 0.2 & 30.4 & 51.4 & 28.9 & 0.1 & 29.0 \\
EgoForce & 36.4 & 57.6 & 0.3 & 57.9 & 34.8 & 55.4 & 0.1 & 55.6 \\
MINT & -- & -- & -- & -- & 22.1 & 73.1 & 0.1 & 73.2 \\
WiLoR & 48.6 & 41.4 & 0.3 & 41.6 & 42.0 & 39.4 & 0.0 & 39.5 \\
HaMeR & 51.0 & 38.3 & 0.3 & 38.5 & 44.8 & 35.3 & 0.0 & 35.3 \\
Hamba & 51.1 & 38.2 & 0.3 & 38.5 & 45.4 & 34.5 & 0.0 & 34.6 \\
\bottomrule
\end{tabular}

%% file: generated/tt_tab_v5_itw.tex
\begin{tabular}{@{}l r r r r r r r@{}}
\toprule
 & \shortstack{Wrist jitter\\(m/s$^3$) $\downarrow$} & \shortstack{Wrist jumps\\$>$5\,cm, per min $\downarrow$} & \shortstack{Track breaks\\per min $\downarrow$} & \shortstack{Left/right swaps\\per min $\downarrow$} & \shortstack{Near-still steps\\$<$1\,mm (\%)\\(not ranked)} & \multicolumn{2}{c}{\shortstack{Retained (\%)\\(not ranked)}} \\
\cmidrule(lr){7-8}
Method & & & & & & MINT & HumanEgo \\
\midrule
\fpvh{} & \textbf{80} [74, 86] & \textbf{6.6} & \textbf{0.4} & \textbf{0.0} & 12.6 & 96.5 & 95.4 \\
EgoHand-v1$^a$ & 450 [334, 579] & 73.5 & 34.7 & 3.6 & 12.6 & 97.5 & 88.8 \\
ACE-Ego-Hand & 129 [118, 141] & 13.2 & 1.0 & \textbf{0.0} & 4.6 & 99.7 & 99.2 \\
HaWoR & 669 [586, 769] & 53.3 & 30.7 & 0.7 & 2.8 & 96.6 & 88.1 \\
EgoForce & 1989 [1843, 2154] & 430.9 & 24.5 & 0.3 & 3.0 & 93.1 & 80.3 \\
MINT & 456 [424, 491] & 27.3 & 1.8 & \textbf{0.0} & 7.6 & 97.3 & 96.3 \\
WiLoR & 1019 [748, 1330] & 80.9 & 34.7 & 4.0 & 6.0 & 96.9 & 88.8 \\
HaMeR$^a$ & 1076 [801, 1408] & 88.8 & 34.7 & 4.0 & 5.3 & 97.0 & 88.8 \\
Hamba$^a$ & 1070 [790, 1388] & 88.3 & 34.8 & 4.0 & 5.7 & 97.0 & 88.8 \\
\bottomrule
\end{tabular}

%% file: sections/v11_recipe.tex
\section{What matters most}
\label{sec:recipe}

We developed the model through controlled experiments, each changing one part of the recipe, or a small group of parts, against a fixed control (Appendix Table~\ref{tab:recipe}; protocol in Appendix~\ref{app:recipe}). Most used a single seed, so we count a change as real only if it exceeds the variation between repeated control runs. Three findings stand out:
\begin{itemize}
\setlength\itemsep{0pt}
\item \emph{Motion supervision reduces jitter.} Raising the weight of the velocity and acceleration terms from 0.5 to 15 lowered jitter, the mean frame-to-frame second difference of the joints as defined by ACE-Ego-Hand, from 12.7 to 2.7\,mm/frame$^2$ in a test on one training sequence, and the higher weight was kept after runs on held-out data. The final model applies no smoothing filter.
\item \emph{The backbone matters.} Under the same recipe, Cosmos3-Edge was better than Wan2.2-Fun-5B, the model ACE-Ego-Hand reads, by 10.5\,mm MPJPE on a held-out ARCTIC participant when trained on the full mix (one seed each; the two arms also differ in trainable parameter count). Trained on ARCTIC alone the gap was 1.2 to 1.3\,mm, just above the seed spread.
\item \emph{Placement gains came from data and geometry, not architecture.} The canonical hand size and a bundle of placement fixes together lowered the wrist position error on unseen people by up to half, while most single architectural changes were within noise.
\end{itemize}

%% file: sections/v11_release.tex
\section{Release}
\label{sec:release}

We release the weights of the model evaluated in this paper and the code to run it. The input is a video and the camera's calibration in any of the four lens models of Section~\ref{sec:m-features}; the output, per frame, is up to two hands, left and right, with 21 joints in the camera frame, a MANO pose, the presence probability and the presence state. One GPU suffices; the speeds of Section~\ref{sec:train} use the released pipeline.

%% file: sections/v9_config.tex
\section{Full configuration}
\label{app:config}
Table~\ref{tab:config} lists every setting of the final model that Sections~\ref{sec:method} and~\ref{sec:train} do not already give in full.

\begin{table}[h]
\centering
\small
\begin{tabular}{@{}p{0.2\linewidth}p{0.75\linewidth}@{}}
\toprule
Part & Setting \\
\midrule
Input & 81-frame clips (65 for DexYCB, 5 static frames for FreiHAND); frames in $[-1,1]$; $672\times480$ by default, $672\times672$ for HOT3D Aria and Ego-Exo4D, $544\times672$ for HOT3D Quest and the SHOW3D headset views, $832\times480$ for OakInk2 and hand-free clips, $640\times480$ for HO-Cap, $224\times224$ for FreiHAND \\
VAE & Wan2.2 VAE, frozen, bf16; 48 channels; $16\times$ spatial, $4\times$ temporal; 81 frames give 21 latent frames \\
Backbone & Cosmos3-Edge generation tower, blocks 0 to 14 run and later blocks removed; 2048-d tokens, one per $32\times32$ pixels; clean latent, no timestep, fixed text prompt; base weights and text pathway frozen \\
Adapter & LoRA rank 64, $\alpha=64$, on the generation pathway's added query, key, value and output projections and its MLP up and down projections; patch embedding trainable \\
Lens rays & one unit ray per token centre, computed in float64; azimuth and elevation, 8 octaves, sine and cosine (32 values); 2-layer MLP, last layer zero-initialised; plus a learned $16\times16$ spatial embedding, resized bilinearly; no ray where the lens round trip exceeds 0.1 pixel \\
Decoder & tokens projected 2048 to 384 with LayerNorm; 4 pre-norm blocks of cross-attention, self-attention and a $4\times$ GELU MLP; width 384, 8 heads; 48 queries per frame with a 4-way phase embedding for the frame's position in its latent frame; cross-attention to latent frames $l-1$, $l$, $l+1$ with a learned offset embedding; rotary position on the frame index \\
Heads & 2D soft-argmax, refined from a $3\times3$ patch of the 48 VAE channels, bounded to one token cell; direct 3D joints; 2-layer bone transformer over 16 bone queries, 6D output added to the mean training pose of each slot; 10 shape values per hand and clip (unsupervised); log-depth $\times$ focal length; wrist ray constrained in front of the camera; per-joint visibility; presence over 3 states \\
Placement & $\lambda = 10\max(\sum_i w_i, 1)$, $\mu = 10^{-3}\max(\sum_i w_i, 1)$; no temporal smoothing; MANO and the solve in fp32 \\
Precision & bf16 autocast; trainable backbone weights kept in fp32 \\
Optimiser & AdamW, weight decay 0.01, PyTorch default betas; learning rate $4\times10^{-4}$ for decoder and heads, $2\times10^{-4}$ for LoRA, $4\times10^{-5}$ for the patch embedding; linear warm-up over 20 steps for decoder and heads and 200 steps for the backbone parts, then cosine to zero \\
Schedule & 20{,}000 steps from random initialisation, seed 0; batch 64 clips (8 GPUs $\times$ 1 clip $\times$ 8 accumulation steps); gradients clipped at twice the median recent norm; an EMA with decay 0.999 is kept, and the reported model uses the raw weights \\
Augmentation & occluder with probability 0.6, side 0.5 to 1.0 of the hand box; zoom crop up to $2\times$ with the intrinsics following the crop; saturation $\times$0.6 to 1.4, contrast $\times$0.7 to 1.3, brightness $\times$0.6 to 1.3; motion blur with probability 0.3, 3 to 8 pixels; Gaussian noise up to $\sigma = 6$ grey levels \\
Inference & windows of 81 frames at stride 61; overlaps cross-faded with linear weights; rotations blended in 6D and re-orthonormalised \\
\bottomrule
\end{tabular}
\caption{\textbf{Configuration of the final model.}}
\label{tab:config}
\end{table}

%% file: sections/v11_recipe_app.tex
\section{Development experiments}
\label{app:recipe}

\paragraph{Protocol.} Early experiments trained on ARCTIC alone for 1{,}500 steps on one GPU and were scored by MPJPE on a held-out ARCTIC participant under ACE-Ego-Hand's protocol. Later experiments trained on the full mix for 3{,}000 to 9{,}000 steps on 2 to 16 GPUs and were scored on held-out participants of several benchmarks. Over three control seeds, results varied by 0.93\,mm MPJPE in the first setting and by 0.06 to 0.33\,mm PA-MPJPE in the 3{,}000-step setting. On ARCTIC alone, the advantage of Cosmos3-Edge was 1.2 to 1.3\,mm, just above this variation. Longer training was the only change that improved finger articulation by more than a few percent. Lens rays, the presence states and the placement solve were chosen by design and not ablated by retraining; the effect of the lens input at inference is measured in Section~\ref{sec:res-lens}.

\begin{table}[!htb]
\centering
\small
\setlength{\tabcolsep}{4pt}
\begin{tabular}{@{}p{0.17\linewidth}p{0.3\linewidth}p{0.33\linewidth}p{0.11\linewidth}@{}}
\toprule
Question & Arms & Result & Decision \\
\midrule
Motion supervision & velocity and acceleration weight 0.5, 5, 15 & jitter (lower is smoother) 12.7, 7.5, 2.7 on one training sequence; 8.4 at weight 5 on held-out data & 15 \\
Video backbone & Cosmos3-Edge vs Wan2.2-Fun-5B, same recipe & ARCTIC MPJPE 19.0 vs 20.3, 20.2\,mm; full mix 28.5 vs 39.1\,mm & Cosmos3-Edge \\
Single changes & reprojection loss, learning rate, occluder, latent 2D refinement; input size, 2D warm-up, shape weight, finger rotations by inverse kinematics, cross-window memory & first four together 20.3, 20.2 vs 21.1\,mm control, within the seed spread; the rest no gain or worse & first four kept as a bundle \\
Gradient clipping & fixed vs median-relative & 99.6\% vs 1.6\% of steps clipped & median \\
Mix & Ego-Exo4D, SHOW3D share, square Aria crop; FreiHAND share & $-3.2$\% MPJPE (seed noise 2\%); FreiHAND worse on 7 of 8 sets & kept; FreiHAND small \\
Scaled mix & reweighted twelve-source mix with SHOW3D rig views vs the earlier pilot mix & held-out pose $-2.2$, $-2.7$\%, wrist position $-11.8$, $-9.8$\% & kept \\
Canonical hand size & on vs off (two seeds) & MPJPE $-3.4$\%; wrist position on unseen people $-7.5$\% (ARCTIC), $-31.9$\% (HOT3D Aria) & kept \\
Placement fixes & canonical size per hand slot, crop handling, slot exclusivity & wrist position error lower on every held-out set ($-28.5$\% ARCTIC, $-47.8$\% HOT3D Aria) & kept \\
Training length & 3k, 4.5k, 9k steps & ARCTIC PA-MPJPE 10.45, 9.47, 7.95\,mm & train longer (20k) \\
Hand-free clips & from step 0; from two thirds of training & from 0 worse; late vs none: false hands 12 vs 24 of 80 and 25 vs 43 of 299 hand-absent instances, pose unchanged & late \\
Dropped at 3k & geodesic or balanced rotation loss, EMA, lower learning rate, zoom for scale, stride and shake augmentation & worse or no effect & dropped \\
\bottomrule
\end{tabular}
\caption{\textbf{Development experiments.} Errors in mm on held-out participants; percentages are relative to the control. One seed per arm unless noted.}
\label{tab:recipe}
\end{table}

%% file: sections/v11_mix_app.tex
\begin{table}[!htb]
\centering
\small
\setlength{\tabcolsep}{4pt}
\begin{tabular}{@{}lrr>{\raggedright\arraybackslash}p{0.25\linewidth}>{\raggedright\arraybackslash}p{0.26\linewidth}@{}}
\toprule
Source & Share (\%) & Records & Trusted for & Not used, and why \\
\midrule
SHOW3D, headset & 16.8 & 3{,}296 & all labels & -- \\
HOT3D Quest & 16.5 & 218 & all labels & -- \\
HOT3D Aria & 11.3 & 117 & all labels & -- \\
SHOW3D, rig views & 9.8 & 1{,}082 & all labels & -- \\
OakInk2 & 7.7 & 431 & all labels & -- \\
DexYCB & 6.5 & 5{,}600 & pose, placement, rotations & motion: not used \\
HO-Cap & 6.2 & 400 & all labels & -- \\
ARCTIC & 4.6 & 267 & all labels & -- \\
FreiHAND & 3.3 & images & pose, placement, rotations & motion: still images \\
Re:InterHand & 3.1 & 204 & pose, placement, rotations & motion: switched off for this source \\
Ego-Exo4D & 2.3 & 278 & 3D joints, 2D, placement & MANO rotations: none; motion: sparse annotation \\
H2O & 1.9 & 114 & all labels & -- \\
Hand-free workplace clips & 10.0 & 7 & presence (out of frame) & every pose term: no hand \\
\bottomrule
\end{tabular}
\caption{\textbf{Training mix: what each source is trusted for.} ``All labels'': wrist-relative 3D joints, 2D joints, placement in the camera frame, MANO rotations and motion. Hand shape is supervised on no source (canonical hand size, below). Shares from step 15{,}000; before it the hand-free clips are off and the other shares scale up by 1/0.9.}
\label{tab:mix}
\end{table}

%% file: generated/tt_tab_v10_acc_pa.tex
\begin{tabular*}{\linewidth}{@{\extracolsep{\fill}}@{}lrrrrrrrrr c@{}}
\toprule
\shortstack[l]{PA-MPJPE (mm) $\downarrow$\\Benchmark} & \shortstack{FPV-\\Hands} & \shortstack{EgoHand-\\v1} & \shortstack{ACE-\\Ego-Hand} & HaWoR & \shortstack{Ego\\Force} & MINT & WiLoR & HaMeR & Hamba & \shortstack{\fpvh{}\\rank} \\
\midrule
\multicolumn{11}{@{}l}{\emph{Validation}} \\
HOT3D Quest & \textbf{6.1}\rlap{$^{\circ}$} & 7.2 & 8.4 & 6.9\rlap{$^{\circ}$} & 7.5 & 9.0 & 7.9\rlap{$^{\circ}$} & 9.1 & 9.1 & 1 \\
UmeTrack$^\ddagger$ & \textbf{8.6} & 9.1 & 10.1 & 9.3 & 11.4 & 12.0 & 8.7 & 9.1 & 9.0 & =1 \\
HOT3D Aria & 5.5\rlap{$^{\circ}$} & 7.6 & 5.9\rlap{$^{\circ}$} & \textbf{4.4}\rlap{$^{\circ}$} & 7.0\rlap{$^{\circ}$} & 8.1 & 5.6\rlap{$^{\circ}$} & 9.5 & 9.1 & =2 \\
H2O & \textbf{4.8}\rlap{$^{\circ}$} & 6.8 & 4.9\rlap{$^{\circ}$} & 7.4 & 6.4\rlap{$^{\circ}$} & 7.4 & 6.2 & 6.7 & 6.7 & =1 \\
OakInk2 & 4.5\rlap{$^{\circ}$} & 8.0 & \textbf{3.7}\rlap{$^{\circ}$} & 8.3 & 9.0 & 8.1 & 7.3 & 7.9 & 7.7 & 2 \\
\midrule
\multicolumn{11}{@{}l}{\emph{Held-out}} \\
HOT3D Aria (held out) & 5.3\rlap{$^{\circ}$} & 7.2 & 4.5\rlap{$^{\circ}$} & 4.5\rlap{$^{\circ}$} & \textbf{4.3}\rlap{$^{\circ}$} & 7.7 & 5.2\rlap{$^{\circ}$} & 8.9 & 8.5 & =4 \\
ARCTIC (held out) & 7.1\rlap{$^{\circ}$} & 8.4 & 7.2\rlap{$^{\circ}$} & 8.4\rlap{$^{\circ}$} & 7.9\rlap{$^{\circ}$} & 9.3 & \textbf{6.9}\rlap{$^{\circ}$} & 9.5 & 9.6 & =2 \\
\midrule
\multicolumn{11}{@{}l}{\emph{Pose and acceleration error only}} \\
Ego-Exo4D & \textbf{9.3}\rlap{$^{\circ}$} & 10.2 & 11.2 & 10.5 & 10.6 & 10.6 & 9.6 & 10.4 & 10.3 & =1 \\
EgoDex & \textbf{10.1} & 12.1 & 11.0 & 10.5 & 11.7 & -- & 10.5 & 11.4 & 11.2 & =1 \\
\bottomrule
\end{tabular*}

%% file: generated/tt_tab_v10_camera.tex
\begin{tabular*}{\linewidth}{@{\extracolsep{\fill}}@{}l ccc r c@{}}
\toprule
 & \multicolumn{3}{c}{\shortstack{Median depth ratio\\(1 = exact)}} &  &  \\
\cmidrule(lr){2-4}
Benchmark & \shortstack{FPV-\\Hands} & \shortstack{ACE-\\Ego-Hand} & WiLoR & \shortstack{Camera-space MPJPE (mm),\\\fpvh{} $-$ ACE-Ego-Hand\\{}[95\% CI]} & \shortstack{Rank of\\three} \\
\midrule
\multicolumn{6}{@{}l}{\emph{Validation}} \\
HOT3D Quest & 1.00 & 1.31 & 1.06 & $-$128.2 [$-$141.3, $-$116.9] & 1 \\
UmeTrack$^\ddagger$ & 0.96 & 1.27 & 0.99 & $-$101.0 [$-$109.1, $-$93.2] & 1 \\
HOT3D Aria & 1.00 & 1.06 & 1.07 & $-$26.2 [$-$42.9, $-$13.2] & 1 \\
H2O & 0.97 & 0.96 & 1.01 & $-$5.5 [$-$8.2, $-$3.2] & 1 \\
OakInk2 & 1.01 & 1.00 & 1.11 & $+$4.6 [$+$2.9, $+$6.3] & 2 \\
\midrule
\multicolumn{6}{@{}l}{\emph{Held-out}} \\
HOT3D Aria (held out) & 0.93 & 1.04 & 1.05 & $+$14.3 [$+$10.8, $+$18.4] & 2 \\
ARCTIC (held out) & 1.05 & 0.98 & 0.98 & $+$20.8 [$+$18.7, $+$22.8] & =2 \\
\midrule
\multicolumn{6}{@{}l}{\emph{Pose and acceleration error only}} \\
Ego-Exo4D & 1.00 & 1.03 & 1.08 & $-$12.6 [$-$17.6, $-$7.3] & 1 \\
EgoDex$^a$ & 1.28 & 1.73 & 1.39 & $-$133.3 [$-$137.0, $-$129.7] & -- \\
\bottomrule
\end{tabular*}

%% file: generated/tt_tab_v10_camera_all.tex
\begin{tabular*}{\linewidth}{@{\extracolsep{\fill}}@{}lrrrrrrrrr c@{}}
\toprule
\shortstack[l]{Camera-space (mm) $\downarrow$\\Benchmark} & \shortstack{FPV-\\Hands} & \shortstack{EgoHand-\\v1} & \shortstack{ACE-\\Ego-Hand} & HaWoR & \shortstack{Ego\\Force} & MINT & WiLoR & HaMeR & Hamba & \shortstack{\fpvh{}\\rank} \\
\midrule
\multicolumn{11}{@{}l}{\emph{Validation}} \\
HOT3D Quest & \textbf{14.5} & 29.8 & 142.7 & 40.4 & 53.1 & 108.8 & 53.6 & 54.5 & 58.6 & 1 \\
UmeTrack$^\ddagger$ & 26.8 & \textbf{25.9}\rlap{$^{=}$} & 127.8 & 38.2 & 84.5 & 84.4 & 49.5 & 50.1 & 51.9 & =1 \\
HOT3D Aria & \textbf{11.9} & 23.2 & 38.2 & 24.0 & 56.3 & 60.0 & 53.8 & 62.3 & 63.6 & 1 \\
H2O & \textbf{17.3} & 18.4\rlap{$^{=}$} & 22.7 & 46.4 & 21.2 & 218.2 & 29.4 & 29.4 & 36.7 & =1 \\
OakInk2 & 14.5 & 83.0 & \textbf{9.9}\rlap{$^{\bullet}$} & 66.1 & 69.2 & 146.9 & 74.6 & 74.8 & 81.1 & 2 \\
\midrule
\multicolumn{11}{@{}l}{\emph{Held-out}} \\
HOT3D Aria (held out) & 32.8 & 22.6\rlap{$^{\bullet}$} & 18.5\rlap{$^{\bullet}$} & 20.0\rlap{$^{\bullet}$} & \textbf{14.7}\rlap{$^{\bullet}$} & 55.0 & 54.1 & 38.4 & 38.9 & 5 \\
ARCTIC (held out) & 39.2 & 61.4 & \textbf{18.4}\rlap{$^{\bullet}$} & 46.8 & 36.6\rlap{$^{=}$} & 98.4 & 39.0\rlap{$^{=}$} & 57.0 & 65.3 & =2 \\
\midrule
\multicolumn{11}{@{}l}{\emph{Pose and acceleration error only}} \\
Ego-Exo4D & \textbf{29.5} & 31.1\rlap{$^{=}$} & 42.1 & 62.1 & 62.9 & 70.8 & 52.8 & 50.6 & 52.5 & =1 \\
EgoDex$^a$ & 76.4 & 77.6\rlap{$^{=}$} & 209.7 & 122.9 & 112.4 & -- & 115.3 & 110.1 & 118.5 & -- \\
\bottomrule
\end{tabular*}

%% file: generated/tab_camera_all_note.tex
\textbf{Bold}: within 0.5\,mm of the row's lowest value. Paired with \fpvh{} on each method's own hands (paired test of Section~\ref{sec:measure}): $^{=}$ level, $^{\bullet}$ lower than \fpvh{}, unmarked: \fpvh{} lower; last column: 1 + the methods marked $^{\bullet}$ (=: a level method). WiLoR, HaMeR and Hamba give weak-perspective output, placed in the image by our conversion of their crop camera (supplement) and rotated as in Appendix~\ref{app:conventions} (other variants in the supplement). MINT uses its own camera. --: not shown (MINT trained on EgoDex) or not ranked (EgoDex$^a$). $^\ddagger$14 shared joints. $^a$Labels larger than the hands.

%% file: sections/metrics_v11_app.tex

\makeatletter\@ifundefined{eqJitter}{\input{sections/metrics_v68}}{}\makeatother 

\paragraph{Populations and pooling.}\label{mf:app}
A method detects an annotated hand when its presence probability exceeds 0.5 (ACE-Ego-Hand: its 3D existence score) and all its scored joints are finite. In the pose tables, \fpvh{}, ACE-Ego-Hand and WiLoR are scored on the hands all three detect, and each other method on the hands it and those three detect; each value is a sum over the hands of all recordings of a benchmark divided by their number, so recordings with more hands weigh more. Camera-space MPJPE and the depth ratio use the hands \fpvh{}, ACE-Ego-Hand and WiLoR all detect; the ratio is the median over those hands of estimated over ground-truth root depth. Acceleration error uses the same three-method population for \fpvh{}, ACE-Ego-Hand and WiLoR, and for each other method the hands it and \fpvh{} both detect; no frame is interpolated, and a triple that is missing a frame, or that spans the boundary between evaluation windows, is left out. An evaluation window is a contiguous scored clip of a recording; the annotation spacing $s$ is one frame, and three frames on Ego-Exo4D.

\paragraph{Wrist jitter and in-the-wild events.}
In the wild, $f$ is the recordings' frame rate (30\,Hz), $\mathbf{w}_h = c\,\hat{\mathbf{J}}_{h,r}$ is the estimated wrist in metres, $c$ is the method's constant depth factor ($c = 1$ for \fpvh{}; Appendix~\ref{app:stereo}), $\mathcal{Q}$ holds the starts of four consecutive frames and $\mathcal{S}$ the pairs of consecutive frames in which the method and the three reference methods all detect the hand, and jumps are counted per one-minute recording. For one recording,
\eqJitter[,]
\eqJumps[,]
\eqStill[.]
The jerk is the forward third difference $\Delta^3\mathbf{w}(t) = \mathbf{w}(t{+}3) - 3\mathbf{w}(t{+}2) + 3\mathbf{w}(t{+}1) - \mathbf{w}(t)$ of the camera-frame wrist position, in metres per frame$^3$, multiplied by $f^3$ to give m/s$^3$; it is not root-aligned and no smoothing is applied. For one recording, jitter is the mean of $f^3\lVert\Delta^3\mathbf{w}\rVert$ over both hands and all four-frame runs in which the four methods detect the hand (presence above 0.5 for every method); the reported value is the mean over recordings. The same holds for the jump count and the near-still share, with frame pairs in place of four-frame runs. The depth factor $c$ scales jitter and jumps; the near-still share uses unscaled steps. A track break is a gap of at most 5 frames in the method's own detections of one hand, and a left/right swap is either a frame pair in which both hands are detected and the swapped assignment moves the two projected wrists less than half as far as the kept one, or a single detected hand that changes slot while its projected wrist moves less than a fixed pixel distance. Both are counted on all frames of the recording from the method's own detections, then per minute. In the wild, the share retained by a filter is the number of retained hand slots divided by two slots per frame.

\paragraph{Correct-label conditions.}
For annotated hand $h$ in frame $t$, with $\pi$ the dataset's lens projection (fisheye models included), $\mathbf{m}$ the centroid of the four finger knuckles and $d_h$ the diagonal of the 2D box around the 21 projected ground-truth joints,
\[
\ell_h = \mathbf{1}\big[\lVert \pi(\hat{\mathbf{m}}_h) - \pi(\mathbf{m}_h) \rVert \le 0.1\,d_h\big],
\]
\[
q_h = \mathbf{1}\big[\lVert \mathbf{J}_{h,r}(t) - \mathbf{J}_{h,r}(t{-}1) \rVert > 5\,\text{mm} \;\wedge\; \lVert \hat{\mathbf{J}}_{h,r}(t) - \hat{\mathbf{J}}_{h,r}(t{-}1) \rVert < 1\,\text{mm}\big],
\]
\[
x_h = \mathbf{1}\big[\lVert \hat{\mathbf{J}}_{h,\text{wrist}}(t) - \mathbf{J}_{o,\text{wrist}}(t) \rVert < \lVert \hat{\mathbf{J}}_{h,\text{wrist}}(t) - \mathbf{J}_{h,\text{wrist}}(t) \rVert\big],
\]
where $q_h$ is evaluated only when frame $t-1$ is annotated for the same hand, $x_h$ only when the other hand $o$ is annotated in frame $t$, and both are zero otherwise. $e_h$ is the per-hand RA-MPJPE of Section~\ref{sec:measure}. For a frame that a filter fills, the estimate is the linear interpolation of the method's joints on either side within the evaluation window, and all five conditions are tested on it. \fpvh{} detects a hand above the 0.859 presence threshold here (Section~\ref{sec:setup}). Pooled \clr{} is a ratio of sums over the five validation benchmarks, $\sum_b \#\text{correct}_b / \sum_b |\mathcal{A}_b|$, and $\overline{\text{\clr{}}}$ applies the trapezoidal rule at $\tau \in \{5, 10, 15, 20, 25, 30, 40\}$\,mm. The retention rate, $\tfrac{1}{|\mathcal{A}|}\sum_{h\in\mathcal{A}} k_h$, and label precision factorize \clr{}.

\paragraph{Near-still check on annotated benchmarks.}
Among a method's steps between consecutive annotated frames of one hand in one evaluation window in which its root moves less than 1\,mm, the reported share is the fraction in which the ground-truth root moves more than 5\,mm (Section~\ref{sec:res-itw}).

%% file: generated/tt_tab_v69_jerk.tex
\begin{tabular*}{\linewidth}{@{\extracolsep{\fill}}@{}lrrrrrrrrrr@{}}
\toprule
Benchmark & \shortstack{Ground\\truth} & \shortstack{FPV-\\Hands} & \shortstack{EgoHand-\\v1} & \shortstack{ACE-\\Ego-Hand} & HaWoR & \shortstack{Ego\\Force} & MINT & WiLoR & HaMeR & Hamba \\
\midrule
HOT3D Quest & 47 & 58 & 138 & 167 & 455 & 669 & 557 & 401 & 544 & 517 \\
HOT3D Aria & 38 & 56 & 142 & 114 & 365 & 425 & 451 & 578 & 469 & 512 \\
UmeTrack$^\ddagger$ & 53 & 73 & 166 & 171 & 434 & 1536 & 538 & 480 & 550 & 549 \\
H2O & 76 & 32 & 55 & 34 & 416 & 202 & 434 & 258 & 354 & 340 \\
OakInk2 & 92 & 38 & 72 & 42 & 371 & 997 & 412 & 381 & 396 & 386 \\
HOT3D Aria (held out) & 37 & 53 & 103 & 108 & 306 & 254 & 410 & 345 & 363 & 397 \\
\bottomrule
\end{tabular*}

%% file: generated/tt_v10_tab_v3_matrix.tex
\begin{tabular}{@{}l rrr rr rr r@{}}
\toprule
\clr{} (\%) $\uparrow$ & \multicolumn{3}{c}{Fisheye} & \multicolumn{2}{c}{Pinhole} & \multicolumn{2}{c}{Held-out} & Lowest, \\
\cmidrule(lr){2-4}\cmidrule(lr){5-6}\cmidrule(lr){7-8}
Method & Quest & UmeTrack & Aria & H2O & OakInk2 & Aria (held out) & ARCTIC (held out) & cols.\ 1--5 \\
\midrule
\multicolumn{9}{@{}l}{\emph{MINT's quality filter (primary)}} \\
\fpvh{} & \textbf{83.1} & \textbf{89.0} & \textbf{88.7} & \textbf{94.3} & 90.4 & 88.1 & 74.6 & \textbf{83.1} \\
EgoHand-v1 & 71.4 & 83.0 & 73.4 & 78.1 & 65.2 & 74.9 & 63.0 & 65.2 \\
ACE-Ego-Hand & 34.7 & 57.1 & 80.4 & 93.3 & \textbf{95.4} & \textbf{90.6} & \textbf{81.3} & 34.7 \\
HaWoR & 48.4 & 67.4 & 64.0 & 82.5 & 40.0 & 74.4 & 15.8 & 40.0 \\
EgoForce & 15.2 & 42.9 & 46.4 & 80.2 & 27.5 & 82.9 & 57.8 & 15.2 \\
MINT & \multicolumn{8}{c}{not computable: evaluation windows shorter than the filter's 60-frame rule} \\
WiLoR & 47.8 & 59.6 & 7.1 & 85.2 & 43.8 & 9.2 & 53.9 & 7.1 \\
HaMeR & 42.2 & 59.9 & 35.9 & 82.9 & 43.9 & 35.8 & 43.4 & 35.9 \\
Hamba & 40.5 & 57.7 & 34.7 & 82.3 & 50.6 & 34.8 & 41.8 & 34.7 \\
\midrule
\multicolumn{9}{@{}l}{\emph{Filter of HumanEgo}} \\
\fpvh{} & \textbf{82.8} & \textbf{89.2} & \textbf{89.2} & \textbf{97.6} & 92.2 & 88.2 & 80.7 & \textbf{82.8} \\
EgoHand-v1 & 57.4 & 68.6 & 69.0 & 80.6 & 65.6 & 70.1 & 67.5 & 57.4 \\
ACE-Ego-Hand & 34.7 & 57.4 & 80.9 & 96.5 & \textbf{96.7} & \textbf{90.8} & \textbf{83.6} & 34.7 \\
HaWoR & 40.9 & 54.7 & 62.0 & 84.8 & 39.7 & 69.3 & 16.1 & 39.7 \\
EgoForce & 14.3 & 38.8 & 44.7 & 83.1 & 27.6 & 79.7 & 61.6 & 14.3 \\
MINT & 8.0 & 19.0 & 40.6 & 63.6 & 17.1 & -- & -- & 8.0 \\
WiLoR & 38.9 & 46.2 & 6.9 & 87.8 & 43.6 & 8.6 & 56.7 & 6.9 \\
HaMeR & 34.9 & 46.9 & 34.7 & 85.4 & 44.1 & 33.5 & 47.0 & 34.7 \\
Hamba & 34.1 & 45.1 & 33.6 & 85.0 & 50.9 & 33.0 & 45.0 & 33.6 \\
\bottomrule
\end{tabular}

%% file: generated/tt_tab_v79_fourway.tex
\begin{tabular}{lccccc}
\toprule
Method & Hand present & Steps $>$40\,px & Steps $>$50\,mm & Swaps & Count changes \\
 & (share of slots) & (per hand-minute) & (per hand-minute) & (per minute) & (per minute) \\
\midrule
\fpvh{} & 0.70 & \textbf{17.1} & \textbf{13.9} & 0.007 & 31 \\
ACE-Ego-Hand & 0.94 & 182 & 76.6 & 0.003 & 30 \\
WiLoR & 0.57 & 70.6 & 145 & 20 & 250 \\
EgoHand-v1 & 0.61 & 108 & 115 & 16 & 260 \\
\bottomrule
\end{tabular}

%% file: refs_fixed.bib
@misc{liu2026ace,
  title = {{ACE-Ego-Hand: Repurposing Video Diffusion Models for Occlusion-Robust Egocentric 3D Hand Motion Recovery}},
  author = {Yufei Liu and Xixi Wang and Hao Li and Ganlong Zhao and Kaitong Cai and Chengkai Jin and Chunxiao Liu and Jianbo Liu and Siyuan Huang and Xingang Pan and Hongsheng Li},
  year = {2026},
  eprint = {2608.20308},
  archivePrefix = {arXiv},
  url = {https://arxiv.org/abs/2608.20308}
}

@inproceedings{potamias2025wilor,
  title = {{WiLoR: End-to-end 3D Hand Localization and Reconstruction in-the-wild}},
  author = {Rolandos Alexandros Potamias and Jinglei Zhang and Jiankang Deng and Stefanos Zafeiriou},
  year = {2025},
  booktitle = {Proceedings of the IEEE/CVF Conference on Computer Vision and Pattern Recognition (CVPR)},
  eprint = {2409.12259},
  archivePrefix = {arXiv},
  url = {https://arxiv.org/abs/2409.12259}
}

@inproceedings{pavlakos2024hamer,
  title = {{Reconstructing Hands in 3D with Transformers}},
  author = {Georgios Pavlakos and Dandan Shan and Ilija Radosavovic and Angjoo Kanazawa and David Fouhey and Jitendra Malik},
  year = {2024},
  booktitle = {Proceedings of the IEEE/CVF Conference on Computer Vision and Pattern Recognition (CVPR)},
  pages = {9826--9836},
  eprint = {2312.05251},
  archivePrefix = {arXiv},
  url = {https://arxiv.org/abs/2312.05251}
}

@inproceedings{zhang2025hawor,
  title = {{HaWoR: World-Space Hand Motion Reconstruction from Egocentric Videos}},
  author = {Jinglei Zhang and Jiankang Deng and Chao Ma and Rolandos Alexandros Potamias},
  year = {2025},
  booktitle = {Proceedings of the IEEE/CVF Conference on Computer Vision and Pattern Recognition (CVPR)},
  pages = {1805--1815},
  eprint = {2501.02973},
  archivePrefix = {arXiv},
  url = {https://arxiv.org/abs/2501.02973}
}

@misc{moon2026rlhnd,
  title = {{RLHND: Video Foundation Models as Physically Grounded Hand Trackers for Robot Learning}},
  author = {Seungjun Moon and Subin Jeon and Sangwoo Kim and Hanbyul Joo and Jinwoo Shin},
  year = {2026},
  eprint = {2610.09455},
  archivePrefix = {arXiv},
  url = {https://arxiv.org/abs/2610.09455}
}

@misc{wang2026humanego,
  title = {{HumanEgo: Zero-Shot Robot Learning from Minutes of Human Egocentric Videos}},
  author = {Zhi Wang and Botao He and Kelin Yu and Seungjae Lee and Ruohan Gao and Furong Huang and Yiannis Aloimonos},
  year = {2026},
  eprint = {2605.24934},
  archivePrefix = {arXiv},
  url = {https://arxiv.org/abs/2605.24934}
}

@misc{li2026cotraining,
  title = {{What Matters When Cotraining Robot Manipulation Policies on Everyday Human Videos?}},
  author = {Richard Li and Aditya Prakash and Andrew Wen and Saurabh Gupta and Yilun Du and Pulkit Agrawal},
  year = {2026},
  eprint = {2606.06627},
  archivePrefix = {arXiv},
  url = {https://arxiv.org/abs/2606.06627}
}

@misc{li2025vitra,
  title = {{Scalable Vision-Language-Action Model Pretraining for Robotic Manipulation with Real-Life Human Activity Videos}},
  author = {Qixiu Li and Yu Deng and Yaobo Liang and Lin Luo and Lei Zhou and Chengtang Yao and Lingqi Zeng and Zhiyuan Feng and Huizhi Liang and Sicheng Xu and Yizhong Zhang and Xi Chen and Hao Chen and Lily Sun and Dong Chen and Jiaolong Yang and Baining Guo},
  year = {2025},
  eprint = {2510.21571},
  archivePrefix = {arXiv},
  url = {https://arxiv.org/abs/2510.21571}
}

@misc{zheng2026egoscale,
  title = {{EgoScale: Scaling Dexterous Manipulation with Diverse Egocentric Human Data}},
  author = {Ruijie Zheng and Dantong Niu and Yuqi Xie and Jing Wang and Mengda Xu and Yunfan Jiang and Fernando Castañeda and Fengyuan Hu and You Liang Tan and Letian Fu and Trevor Darrell and Furong Huang and Yuke Zhu and Danfei Xu and Linxi Fan},
  year = {2026},
  eprint = {2602.16710},
  archivePrefix = {arXiv},
  url = {https://arxiv.org/abs/2602.16710}
}

@misc{kareer2025humantorobot,
  title = {{Emergence of Human to Robot Transfer in Vision-Language-Action Models}},
  author = {Simar Kareer and Karl Pertsch and James Darpinian and Judy Hoffman and Danfei Xu and Sergey Levine and Chelsea Finn and Suraj Nair},
  year = {2025},
  eprint = {2512.22414},
  archivePrefix = {arXiv},
  url = {https://arxiv.org/abs/2512.22414}
}

@inproceedings{grauman2024egoexo4d,
  title = {{Ego-Exo4D: Understanding Skilled Human Activity from First- and Third-Person Perspectives}},
  author = {Kristen Grauman and Andrew Westbury and Lorenzo Torresani and others},
  booktitle = {Proceedings of the IEEE/CVF Conference on Computer Vision and Pattern Recognition (CVPR)},
  year = {2024},
  eprint = {2311.18259},
  archivePrefix = {arXiv},
  url = {https://arxiv.org/abs/2311.18259}
}

@inproceedings{banerjee2025hot3d,
  title = {{HOT3D: Hand and Object Tracking in 3D from Egocentric Multi-View Videos}},
  author = {Prithviraj Banerjee and Sindi Shkodrani and Pierre Moulon and Shreyas Hampali and Shangchen Han and Fan Zhang and Linguang Zhang and Jade Fountain and Edward Miller and Selen Basol and Richard Newcombe and Robert Wang and Jakob Julian Engel and Tomas Hodan},
  year = {2025},
  booktitle = {Proceedings of the IEEE/CVF Conference on Computer Vision and Pattern Recognition (CVPR)},
  pages = {7061--7071},
  eprint = {2411.19167},
  archivePrefix = {arXiv},
  url = {https://arxiv.org/abs/2411.19167}
}

@inproceedings{han2022umetrack,
  title = {{UmeTrack: Unified multi-view end-to-end hand tracking for VR}},
  author = {Shangchen Han and Po-chen Wu and Yubo Zhang and Beibei Liu and Linguang Zhang and Zheng Wang and Weiguang Si and Peizhao Zhang and Yujun Cai and Tomas Hodan and Randi Cabezas and Luan Tran and Muzaffer Akbay and Tsz-Ho Yu and Cem Keskin and Robert Wang},
  booktitle = {SIGGRAPH Asia 2022 Conference Papers},
  year = {2022},
  eprint = {2211.00099},
  archivePrefix = {arXiv},
  url = {https://arxiv.org/abs/2211.00099}
}

@inproceedings{kwon2021h2o,
  title = {{H2O: Two Hands Manipulating Objects for First Person Interaction Recognition}},
  author = {Taein Kwon and Bugra Tekin and Jan Stuhmer and Federica Bogo and Marc Pollefeys},
  booktitle = {Proceedings of the IEEE/CVF International Conference on Computer Vision (ICCV)},
  year = {2021},
  eprint = {2104.11181},
  archivePrefix = {arXiv},
  url = {https://arxiv.org/abs/2104.11181}
}

@inproceedings{zhan2024oakink2,
  title = {{OAKINK2: A Dataset of Bimanual Hands-Object Manipulation in Complex Task Completion}},
  author = {Xinyu Zhan and Lixin Yang and Yifei Zhao and Kangrui Mao and Hanlin Xu and Zenan Lin and Kailin Li and Cewu Lu},
  booktitle = {Proceedings of the IEEE/CVF Conference on Computer Vision and Pattern Recognition (CVPR)},
  year = {2024},
  eprint = {2403.19417},
  archivePrefix = {arXiv},
  url = {https://arxiv.org/abs/2403.19417}
}

@inproceedings{fan2023arctic,
  title = {{ARCTIC: A Dataset for Dexterous Bimanual Hand-Object Manipulation}},
  author = {Zicong Fan and Omid Taheri and Dimitrios Tzionas and Muhammed Kocabas and Manuel Kaufmann and Michael J. Black and Otmar Hilliges},
  year = {2023},
  booktitle = {Proceedings of the IEEE/CVF Conference on Computer Vision and Pattern Recognition (CVPR)},
  pages = {12943--12954},
  eprint = {2204.13662},
  archivePrefix = {arXiv},
  url = {https://arxiv.org/abs/2204.13662}
}

@inproceedings{hoque2025egodex,
  title = {{EgoDex: Learning Dexterous Manipulation from Large-Scale Egocentric Video}},
  author = {Ryan Hoque and Peide Huang and David J. Yoon and Mouli Sivapurapu and Jian Zhang},
  booktitle = {International Conference on Learning Representations (ICLR)},
  year = {2026},
  eprint = {2505.11709},
  archivePrefix = {arXiv},
  url = {https://arxiv.org/abs/2505.11709}
}

@article{romero2017mano,
  title = {{Embodied Hands: Modeling and Capturing Hands and Bodies Together}},
  author = {Romero, Javier and Tzionas, Dimitrios and Black, Michael J.},
  journal = {ACM Transactions on Graphics},
  volume = {36}, number = {6}, pages = {1--17}, year = {2017},
  doi = {10.1145/3130800.3130883}
}

@misc{li2026vjepahand,
  title = {{V-JEPA Hand: Simple, Accurate and Fast 3D Hand and Camera Trajectory Recovery from Egocentric Videos}},
  author = {Ruicheng Li and Qixiu Li and Yu Deng and Sicheng Xu and Jiaolong Yang and Baining Guo},
  year = {2026},
  eprint = {2610.26780},
  archivePrefix = {arXiv},
  url = {https://arxiv.org/abs/2610.26780}
}

@misc{zhu2026mint,
  title = {{MINT: A Unified Model for World-Space Camera and Hand Motion Estimation from Scalable Egocentric Pipeline Supervision}},
  author = {Zijie Zhu and Weiren Cai and Yizhou Wang and Zhenjie Yang and Yide Liu and Jiahao Chen and Guanqi He},
  year = {2026},
  eprint = {2609.04958},
  archivePrefix = {arXiv},
  url = {https://arxiv.org/abs/2609.04958}
}

@misc{dyna2026dyna2,
  title = {{Dyna-2: A 1-Million-Hour Scaling Law for World-Action Models}},
  author = {{Dyna Robotics}},
  year = {2026},
  month = aug,
  howpublished = {Blog post},
  url = {https://www.dyna.co/dyna-2},
  note = {Accessed 10 Nov 2026}
}

@misc{millerdurai2026egoforce,
      title={{EgoForce}: {Forearm-Guided} {Camera-Space} {3D} Hand Pose from a Monocular Egocentric Camera}, 
      author={Christen Millerdurai and Shaoxiang Wang and Yaxu Xie and Vladislav Golyanik and Didier Stricker and Alain Pagani},
      year={2026},
      eprint={2605.12498},
      archivePrefix={arXiv},
      primaryClass={cs.CV},
      url={https://arxiv.org/abs/2605.12498}, 
}

@inproceedings{fan2024hands23,
  title = {{Benchmarks and Challenges in Pose Estimation for Egocentric Hand Interactions with Objects}},
  author = {Zicong Fan and Takehiko Ohkawa and Linlin Yang and Nie Lin and Zhishan Zhou and Shihao Zhou and Jiajun Liang and Zhong Gao and Xuanyang Zhang and Xue Zhang and Fei Li and Zheng Liu and Feng Lu and Karim Knaebel and Bastian Leibe and Jeongwan On and Seungryul Baek and Aditya Prakash and Saurabh Gupta and Kun He and Yoichi Sato and Otmar Hilliges and Hyung Jin Chang and Angela Yao},
  booktitle = {European Conference on Computer Vision (ECCV)},
  year = {2024},
  eprint = {2403.16428},
  archivePrefix = {arXiv},
  url = {https://arxiv.org/abs/2403.16428}
}

@inproceedings{oh2023blurhand,
  title = {{Recovering 3D Hand Mesh Sequence from a Single Blurry Image: A New Dataset and Temporal Unfolding}},
  author = {Yeonguk Oh and JoonKyu Park and Jaeha Kim and Gyeongsik Moon and Kyoung Mu Lee},
  booktitle = {Proceedings of the IEEE/CVF Conference on Computer Vision and Pattern Recognition (CVPR)},
  year = {2023},
  eprint = {2303.15417},
  archivePrefix = {arXiv},
  url = {https://arxiv.org/abs/2303.15417}
}

@inproceedings{ohkawa2023assemblyhands,
  title = {{AssemblyHands: Towards Egocentric Activity Understanding via 3D Hand Pose Estimation}},
  author = {Takehiko Ohkawa and Kun He and Fadime Sener and Tomas Hodan and Luan Tran and Cem Keskin},
  booktitle = {Proceedings of the IEEE/CVF Conference on Computer Vision and Pattern Recognition (CVPR)},
  year = {2023},
  eprint = {2304.12301},
  archivePrefix = {arXiv},
  url = {https://arxiv.org/abs/2304.12301}
}

@misc{wang2026vidihand,
  title = {{The Surprising Effectiveness of Video Diffusion Models for Hand Motion Reconstruction}},
  author = {Yuxi Wang and Chengkai Jin and Yufei Liu and Wenqi Ouyang and Tianyi Wei and Zhiwei Zeng and Siyuan Huang and Zhiqi Shen and Xingang Pan},
  year = {2026},
  eprint = {2606.30308},
  archivePrefix = {arXiv},
  url = {https://arxiv.org/abs/2606.30308}
}

@inproceedings{casiez2012oneeuro, series={CHI '12}, title={1\,\texteuro{} filter: a simple speed-based low-pass filter for noisy input in interactive systems}, url={http://dx.doi.org/10.1145/2207676.2208639}, DOI={10.1145/2207676.2208639}, booktitle={Proceedings of the SIGCHI Conference on Human Factors in Computing Systems}, publisher={ACM}, author={Casiez, Géry and Roussel, Nicolas and Vogel, Daniel}, year={2012}, month=May, pages={2527--2530}, collection={CHI '12} }

@InProceedings{bambach2015egohands,
  author = {Bambach, Sven and Lee, Stefan and Crandall, David J. and Yu, Chen},
  title = {Lending A Hand: Detecting Hands and Recognizing Activities in Complex Egocentric Interactions},
  booktitle = {Proceedings of the IEEE International Conference on Computer Vision (ICCV)},
  month = {December},
  year = {2015}
}

@InProceedings{yu2025dynhamr,
    author    = {Yu, Zhengdi and Zafeiriou, Stefanos and Birdal, Tolga},
    title     = {{Dyn-HaMR}: Recovering {4D} Interacting Hand Motion from a Dynamic Camera},
    booktitle = {Proceedings of the IEEE/CVF Conference on Computer Vision and Pattern Recognition (CVPR)},
    month     = {June},
    year      = {2025},
    pages     = {27716-27726}
}

@inproceedings{dong2024hamba,
      title={Hamba: Single-view {3D} Hand Reconstruction with Graph-guided {Bi-Scanning} Mamba}, 
      author={Haoye Dong and Aviral Chharia and Wenbo Gou and Francisco Vicente Carrasco and Fernando De la Torre},
      year={2024},
      eprint={2407.09646},
      archivePrefix={arXiv},
      primaryClass={cs.CV},
      url={https://arxiv.org/abs/2407.09646},
  booktitle = {Advances in Neural Information Processing Systems (NeurIPS)}
}

@misc{chen2026egohand,
      title={{EgoHand}: Monocular {3D} Hand Reconstruction from Egocentric Video}, 
      author={Chao-Yeh Chen and Tiffany Chen and Lin Duan and Tianyi Hu and Yu-Hsiang Huang and Umar Iqbal and Jiefeng Li and Edy Lim and Yanchen Liu and Yihan Pang and Hang Qiu and Jun Saito and Shao Su and Qingsi Wang and Xiufeng Xie},
      year={2026},
      eprint={2610.30293},
      archivePrefix={arXiv},
      primaryClass={cs.CV},
      url={https://arxiv.org/abs/2610.30293}, 
}

@inproceedings{lepert2025phantom,
  title = {{Phantom: Training Robots Without Robots Using Only Human Videos}},
  author = {Marion Lepert and Jiaying Fang and Jeannette Bohg},
  booktitle = {Conference on Robot Learning (CoRL)},
  year = {2025},
  eprint = {2503.00779},
  archivePrefix = {arXiv},
  url = {https://arxiv.org/abs/2503.00779}
}

@misc{kareer2024egomimic,
  title = {{EgoMimic: Scaling Imitation Learning via Egocentric Video}},
  author = {Simar Kareer and Dhruv Patel and Ryan Punamiya and Pranay Mathur and Shuo Cheng and Chen Wang and Judy Hoffman and Danfei Xu},
  year = {2024},
  eprint = {2410.24221},
  archivePrefix = {arXiv},
  url = {https://arxiv.org/abs/2410.24221}
}

@inproceedings{tao2025dexwild,
  title = {{DexWild: Dexterous Human Interactions for In-the-Wild Robot Policies}},
  author = {Tony Tao and Mohan Kumar Srirama and Jason Jingzhou Liu and Kenneth Shaw and Deepak Pathak},
  booktitle = {Robotics: Science and Systems (RSS)},
  year = {2025},
  eprint = {2505.07813},
  archivePrefix = {arXiv},
  url = {https://arxiv.org/abs/2505.07813}
}

@misc{li2026openaoe,
  title = {{Open-AoE: An Open Egocentric Manipulation Dataset and Toolchain for Embodied Learning}},
  author = {Zishuo Li and Bowen Yang and Changtao Miao and Kai Zhu and Hao Chen and Qingze Guan and Zhengxing Wu and Wanke Zhan and Yang Sun and Zhiyi Huang and Zitong Shan and Zhenchao Jin and Jiadong Hong and Taowen Wang and Yushi Feng and You Liu and Yibo Wang and Yifan Yang and Zhaowen Zhou and Man Luo and Hao Cheng and Bo Zhang and Jianshu Li and Jiansheng Cai and Guocai Yao and Jize Zhang and Chenhao Lin and Renjing Xu and Lequan Yu and Chao Shen and Chunhua Shen and Zhe Li},
  year = {2026},
  eprint = {2607.14183},
  archivePrefix = {arXiv},
  url = {https://arxiv.org/abs/2607.14183}
}

@misc{wu2026lingbot,
  title = {{From Foundation to Application: Improving VLA Models in Practice}},
  author = {Wei Wu and Fangjing Wang and Fan Lu and He Sun and Shi Liu and Yunnan Wang and Yibin Yan and Yong Wang and Shuailei Ma and Xinyang Wang and Yibin Liu and Shuai Yang and Tianxiang Zhou and Kejia Zhang and Lei Zhou and Cheng Su and Nan Xue and Bin Tan and Han Zhang and Youchao Zhang and Fei Liao and Xing Zhu and Yujun Shen and Kecheng Zheng},
  year = {2026},
  eprint = {2607.06403},
  archivePrefix = {arXiv},
  url = {https://arxiv.org/abs/2607.06403}
}

@inproceedings{lepert2025masquerade,
  title = {{Masquerade: Learning from In-the-wild Human Videos using Data-Editing}},
  author = {Marion Lepert and Jiaying Fang and Jeannette Bohg},
  booktitle = {IEEE International Conference on Robotics and Automation (ICRA)},
  year = {2026},
  eprint = {2508.09976},
  archivePrefix = {arXiv},
  url = {https://arxiv.org/abs/2508.09976}
}

@inproceedings{kanazawa2019hmmr,
  title = {{Learning 3D Human Dynamics from Video}},
  author = {Angjoo Kanazawa and Jason Y. Zhang and Panna Felsen and Jitendra Malik},
  booktitle = {Proceedings of the IEEE/CVF Conference on Computer Vision and Pattern Recognition (CVPR)},
  year = {2019},
  eprint = {1812.01601},
  archivePrefix = {arXiv},
  url = {https://arxiv.org/abs/1812.01601}
}

@inproceedings{kocabas2020vibe,
  title = {{VIBE: Video Inference for Human Body Pose and Shape Estimation}},
  author = {Muhammed Kocabas and Nikos Athanasiou and Michael J. Black},
  booktitle = {Proceedings of the IEEE/CVF Conference on Computer Vision and Pattern Recognition (CVPR)},
  year = {2020},
  eprint = {1912.05656},
  archivePrefix = {arXiv},
  url = {https://arxiv.org/abs/1912.05656}
}

@article{hosang2016,
  title = {{What Makes for Effective Detection Proposals?}},
  author = {Jan Hosang and Rodrigo Benenson and Piotr Doll{\'a}r and Bernt Schiele},
  journal = {IEEE Transactions on Pattern Analysis and Machine Intelligence},
  volume = {38},
  number = {4},
  pages = {814--830},
  year = {2016},
  doi = {10.1109/TPAMI.2015.2465908}
}

@inproceedings{lin2014coco,
  title = {{Microsoft COCO: Common Objects in Context}},
  author = {Tsung-Yi Lin and Michael Maire and Serge Belongie and James Hays and Pietro Perona and Deva Ramanan and Piotr Doll{\'a}r and C. Lawrence Zitnick},
  booktitle = {European Conference on Computer Vision (ECCV)},
  pages = {740--755},
  year = {2014},
  doi = {10.1007/978-3-319-10602-1_48}
}

@inproceedings{zimmermann2017,
  title = {{Learning to Estimate 3D Hand Pose from Single RGB Images}},
  author = {Christian Zimmermann and Thomas Brox},
  booktitle = {IEEE International Conference on Computer Vision (ICCV)},
  pages = {4913--4921},
  year = {2017},
  doi = {10.1109/ICCV.2017.525}
}

@misc{ali2026robocap,
      title={{RoboCap: A New Platform for Egocentric Robot Learning}},
      author={Qasim Ali and Nikash Bhardwaj and Kheri Hughes and Sam Cho and Ethan Lee and Paul Luo and Shinn Chong and Sunny Yu and Owen Akhibi and Alex Proshkin and Haotian Zhan and Niresh Dravin and Vivek Sharma and Jonathan Victor and Amanda Young and Michael Cho and Ademi Adeniji and Vincent Liu},
      year={2026},
      eprint={2610.07217},
      archivePrefix={arXiv},
      primaryClass={cs.RO},
      url={https://arxiv.org/abs/2610.07217},
}

@misc{encord2026reach,
      title={{Hands at Work: Egocentric Hand Pose Tracking for Real World Scenes}},
      author={Martin Fisch},
      howpublished={Encord Data Labs, \url{https://encord.com/data-labs/hands-at-work-egocentric-hand-pose-tracking/}},
      year={2026},
      note={Updated 6 November 2026},
}

@misc{midcentury2026mcegohands,
      title={Introducing {MC-EgoHands}},
      author={{Midcentury}},
      howpublished={Post on X, \url{https://x.com/MidcenturyAI/status/2105704236998606940}},
      year={2026},
      note={Posted 1 October 2026},
}


%% file: refs_v10.bib
@misc{vaswani2017attention,
  doi = {10.48550/ARXIV.1706.03762},
  url = {https://arxiv.org/abs/1706.03762},
  author = {Vaswani, Ashish and Shazeer, Noam and Parmar, Niki and Uszkoreit, Jakob and Jones, Llion and Gomez, Aidan N. and Kaiser, Lukasz and Polosukhin, Illia},
  title = {Attention Is All You Need},
  publisher = {arXiv},
  year = {2017}
}


%% file: refs_v9.bib
@misc{hu2022lora,
      title={LoRA: Low-Rank Adaptation of Large Language Models}, 
      author={Edward J. Hu and Yelong Shen and Phillip Wallis and Zeyuan Allen-Zhu and Yuanzhi Li and Shean Wang and Lu Wang and Weizhu Chen},
      year={2021},
      eprint={2106.09685},
      archivePrefix={arXiv},
      primaryClass={cs.CL},
      url={https://arxiv.org/abs/2106.09685}, 
}

@misc{chao2021dexycb,
      title={DexYCB: A Benchmark for Capturing Hand Grasping of Objects}, 
      author={Yu-Wei Chao and Wei Yang and Yu Xiang and Pavlo Molchanov and Ankur Handa and Jonathan Tremblay and Yashraj S. Narang and Karl Van Wyk and Umar Iqbal and Stan Birchfield and Jan Kautz and Dieter Fox},
      year={2021},
      eprint={2104.04631},
      archivePrefix={arXiv},
      primaryClass={cs.CV},
      url={https://arxiv.org/abs/2104.04631}, 
}

@misc{wang2024hocap,
      title={HO-Cap: A Capture System and Dataset for 3D Reconstruction and Pose Tracking of Hand-Object Interaction}, 
      author={Jikai Wang and Qifan Zhang and Yu-Wei Chao and Bowen Wen and Xiaohu Guo and Yu Xiang},
      year={2025},
      eprint={2406.06843},
      archivePrefix={arXiv},
      primaryClass={cs.CV},
      url={https://arxiv.org/abs/2406.06843}, 
}

@misc{show3d2026,
      title={SHOW3D: Capturing Scenes of 3D Hands and Objects in the Wild}, 
      author={Patrick Rim and Kevin Harris and Braden Copple and Shangchen Han and Xu Xie and Ivan Shugurov and Sizhe An and He Wen and Alex Wong and Tomas Hodan and Kun He},
      year={2026},
      eprint={2603.28760},
      archivePrefix={arXiv},
      primaryClass={cs.CV},
      url={https://arxiv.org/abs/2603.28760}, 
}

@misc{zimmermann2019freihand,
      title={FreiHAND: A Dataset for Markerless Capture of Hand Pose and Shape from Single RGB Images}, 
      author={Christian Zimmermann and Duygu Ceylan and Jimei Yang and Bryan Russell and Max Argus and Thomas Brox},
      year={2019},
      eprint={1909.04349},
      archivePrefix={arXiv},
      primaryClass={cs.CV},
      url={https://arxiv.org/abs/1909.04349}, 
}

@misc{moon2023reinterhand,
      title={A Dataset of Relighted 3D Interacting Hands}, 
      author={Gyeongsik Moon and Shunsuke Saito and Weipeng Xu and Rohan Joshi and Julia Buffalini and Harley Bellan and Nicholas Rosen and Jesse Richardson and Mallorie Mize and Philippe de Bree and Tomas Simon and Bo Peng and Shubham Garg and Kevyn McPhail and Takaaki Shiratori},
      year={2023},
      eprint={2310.17768},
      archivePrefix={arXiv},
      primaryClass={cs.CV},
      url={https://arxiv.org/abs/2310.17768}, 
}

@misc{su2024roformer,
      title={RoFormer: Enhanced Transformer with Rotary Position Embedding}, 
      author={Jianlin Su and Yu Lu and Shengfeng Pan and Ahmed Murtadha and Bo Wen and Yunfeng Liu},
      year={2023},
      eprint={2104.09864},
      archivePrefix={arXiv},
      primaryClass={cs.CL},
      url={https://arxiv.org/abs/2104.09864}, 
}

@misc{zhou2019rotation,
      title={On the Continuity of Rotation Representations in Neural Networks}, 
      author={Yi Zhou and Connelly Barnes and Jingwan Lu and Jimei Yang and Hao Li},
      year={2020},
      eprint={1812.07035},
      archivePrefix={arXiv},
      primaryClass={cs.LG},
      url={https://arxiv.org/abs/1812.07035}, 
}

@misc{wan2025wan,
      title={Wan: Open and Advanced Large-Scale Video Generative Models}, 
      author={Team Wan and Ang Wang and Baole Ai and Bin Wen and Chaojie Mao and Chen-Wei Xie and Di Chen and Feiwu Yu and Haiming Zhao and Jianxiao Yang and Jianyuan Zeng and Jiayu Wang and Jingfeng Zhang and Jingren Zhou and Jinkai Wang and Jixuan Chen and Kai Zhu and Kang Zhao and Keyu Yan and Lianghua Huang and Mengyang Feng and Ningyi Zhang and Pandeng Li and Pingyu Wu and Ruihang Chu and Ruili Feng and Shiwei Zhang and Siyang Sun and Tao Fang and Tianxing Wang and Tianyi Gui and Tingyu Weng and Tong Shen and Wei Lin and Wei Wang and Wei Wang and Wenmeng Zhou and Wente Wang and Wenting Shen and Wenyuan Yu and Xianzhong Shi and Xiaoming Huang and Xin Xu and Yan Kou and Yangyu Lv and Yifei Li and Yijing Liu and Yiming Wang and Yingya Zhang and Yitong Huang and Yong Li and You Wu and Yu Liu and Yulin Pan and Yun Zheng and Yuntao Hong and Yupeng Shi and Yutong Feng and Zeyinzi Jiang and Zhen Han and Zhi-Fan Wu and Ziyu Liu},
      year={2025},
      eprint={2503.20314},
      archivePrefix={arXiv},
      primaryClass={cs.CV},
      url={https://arxiv.org/abs/2503.20314}, 
}

@misc{nvidia2025cosmos,
      title={Cosmos World Foundation Model Platform for Physical AI}, 
      author={NVIDIA and Niket Agarwal and Arslan Ali and Maciej Bala and Yogesh Balaji and Erik Barker and Tiffany Cai and Prithvijit Chattopadhyay and Yongxin Chen and Yin Cui and Yifan Ding and Daniel Dworakowski and Jiaojiao Fan and Michele Fenzi and Francesco Ferroni and Sanja Fidler and Dieter Fox and Songwei Ge and Yunhao Ge and Jinwei Gu and Siddharth Gururani and Ethan He and Jiahui Huang and Jacob Huffman and Pooya Jannaty and Jingyi Jin and Seung Wook Kim and Gergely Klár and Grace Lam and Shiyi Lan and Laura Leal-Taixe and Anqi Li and Zhaoshuo Li and Chen-Hsuan Lin and Tsung-Yi Lin and Huan Ling and Ming-Yu Liu and Xian Liu and Alice Luo and Qianli Ma and Hanzi Mao and Kaichun Mo and Arsalan Mousavian and Seungjun Nah and Sriharsha Niverty and David Page and Despoina Paschalidou and Zeeshan Patel and Lindsey Pavao and Morteza Ramezanali and Fitsum Reda and Xiaowei Ren and Vasanth Rao Naik Sabavat and Ed Schmerling and Stella Shi and Bartosz Stefaniak and Shitao Tang and Lyne Tchapmi and Przemek Tredak and Wei-Cheng Tseng and Jibin Varghese and Hao Wang and Haoxiang Wang and Heng Wang and Ting-Chun Wang and Fangyin Wei and Xinyue Wei and Jay Zhangjie Wu and Jiashu Xu and Wei Yang and Lin Yen-Chen and Xiaohui Zeng and Yu Zeng and Jing Zhang and Qinsheng Zhang and Yuxuan Zhang and Qingqing Zhao and Artur Zolkowski},
      year={2025},
      eprint={2501.03575},
      archivePrefix={arXiv},
      primaryClass={cs.CV},
      url={https://arxiv.org/abs/2501.03575}, 
}

@article{kannala2006generic, title={A generic camera model and calibration method for conventional, wide-angle, and fish-eye lenses}, volume={28}, ISSN={2160-9292}, url={http://dx.doi.org/10.1109/TPAMI.2006.153}, DOI={10.1109/tpami.2006.153}, number={8}, journal={IEEE Transactions on Pattern Analysis and Machine Intelligence}, publisher={Institute of Electrical and Electronics Engineers (IEEE)}, author={Kannala, J. and Brandt, S.S.}, year={2006}, month=Aug, pages={1335--1340} }

@misc{nvidia2026cosmos3edge,
  title={{Cosmos3-Edge}},
  author={{NVIDIA}},
  year={2026},
  howpublished={\url{https://huggingface.co/nvidia/Cosmos3-Edge}},
  note={Model card, accessed 21 December 2026}
}
